%% file: main.tex
\pdfoutput=1
\documentclass[10pt,twocolumn,letterpaper]{article}
\usepackage[pagenumbers]{cvpr}

\input{preamble}

\definecolor{cvprblue}{rgb}{0.21,0.49,0.74}
\usepackage[pagebackref,breaklinks,colorlinks,allcolors=cvprblue]{hyperref}
\usepackage[capitalize]{cleveref}
\crefname{section}{Sec.}{Secs.}
\Crefname{section}{Section}{Sections}
\crefname{table}{Tab.}{Tabs.}
\Crefname{table}{Table}{Tables}
\crefname{figure}{Fig.}{Figs.}
\Crefname{figure}{Figure}{Figures}
\input{supp/supp_preamble}

\def\confName{CVPR}
\def\confYear{2027}

\title{RoboCodeVerse: Scaling Sim-Verified Articulated Assets\\as Code for Robot Manipulation}

\author{%
Ziyao Zeng$^{1,*,\dagger}$ \quad Xinlei Yu$^{2,*}$ \quad Yipeng Gao$^{2,*}$ \quad Zeqing Wang$^{2}$ \quad Xiatao Sun$^{1}$ \\
Hao Wang$^{3}$ \quad Shenyuan Gao$^{4}$ \quad Ziyu Guo$^{3}$ \quad Yuan Tian$^{5}$ \quad Zihan Wang$^{6}$ \\
Fengyu Yang$^{1}$ \quad Renrui Zhang$^{7}$ \quad Yunhao Ge$^{2}$ \quad Heather Culbertson$^{2,\ddagger}$ \quad Daniel Rakita$^{1,\ddagger}$ \\[3pt]
{\normalsize $^{1}$Yale University \quad $^{2}$University of Southern California \quad $^{3}$Google DeepMind \quad $^{4}$NVIDIA} \\
{\normalsize $^{5}$Meta Reality Labs \quad $^{6}$2077AI \quad $^{7}$Independent Researcher} \\[2pt]
{\small $^{*}$Equal contribution \quad $^{\dagger}$Project lead \quad $^{\ddagger}$Equal advising} \\
{\small Project page: \url{https://adonis-galaxy.github.io/RoboCodeVerse/}}%
}

\begin{document}
\maketitle
\input{figures/teaser}
\input{sec/0_abstract}
\clearpage%
\input{sec/1_intro}

\input{sec/2_related}
\input{sec/3_method}
\input{sec/4_experiments}
\input{sec/5_conclusion}
\input{sec/6_llm_statement}
{
    \small
    \bibliographystyle{ieeenat_fullname}
    \bibliography{main}
}

\clearpage
\appendix
\raggedbottom
\setcounter{figure}{0}\setcounter{table}{0}
\renewcommand{\thetable}{S\arabic{table}}\renewcommand{\thefigure}{S\arabic{figure}}
\renewcommand{\theHtable}{S\arabic{table}}\renewcommand{\theHfigure}{S\arabic{figure}}
\twocolumn[{\centering\Large\textbf{Supplementary Material}\par\vspace{1.0em}}]
\input{supp/body}
\end{document}

%% file: preamble.tex
\usepackage{cuted}

\usepackage{currfile}

\usepackage{caption}

\usepackage[most]{tcolorbox}

\newif\ifrcvstatus \rcvstatusfalse

\usepackage{graphicx}
\usepackage{booktabs}
\usepackage{multirow}
\usepackage{amsmath,amssymb}
\usepackage[dvipsnames]{xcolor}
\usepackage{xspace}
\xspaceaddexceptions{\% ]}
\usepackage{microtype}
\newcommand{\method}{RoboCodeVerse\xspace}

\usepackage{colortbl}
\definecolor{oursrow}{HTML}{EDF2FC}
\definecolor{headrow}{HTML}{F1F3F6}
\definecolor{barours}{HTML}{1F5BD0}
\definecolor{barbase}{HTML}{8A919C}
\definecolor{gain}{HTML}{18805A}
\newlength{\rcvbarunit}
\newlength{\rcvbarlen}
\usepackage{fontawesome5}
\definecolor{headdark}{HTML}{263754}
\definecolor{stripe}{HTML}{F7F8FA}
\definecolor{grpdef}{HTML}{E4ECFB}
\definecolor{grpctl}{HTML}{EEF0F3}
\newcommand{\bandrow}[2]{\rowcolor{headdark}\multicolumn{#1}{@{\hspace{4pt}}l}{\color{white}\bfseries #2}\\}
\newcommand{\plangain}[1]{\ifdim\csname rcv@#1\endcsname pt>0pt{\color{gain}\bfseries +\csname #1\endcsname\unskip}\else{\color{black!35}$\cdot$}\fi}
\newcommand{\dbar}[2][barours]{%
  \setlength{\rcvbarlen}{\csname rcv@#2\endcsname\rcvbarunit}%
  \makebox[1.9em][r]{\csname #2\endcsname\unskip}\hspace{3pt}%
  {\color{#1}\rule[0.1ex]{\rcvbarlen}{1.05ex}}{\color{#1!16}\rule[0.1ex]{\dimexpr 100\rcvbarunit-\rcvbarlen\relax}{1.05ex}}}

\definecolor{ours}{HTML}{1F5BD0}
\input{numbers}

%% file: numbers.tex
\newcommand{\wPoolAssets}{9,955\xspace}
\newcommand{\wParams}{5.3\xspace}
\expandafter\def\csname rcv@wParams\endcsname{5.3}
\newcommand{\wParamsNarrow}{0.33\xspace}
\expandafter\def\csname rcv@wParamsNarrow\endcsname{0.33}
\newcommand{\ydGenericUsable}{269\xspace}
\expandafter\def\csname rcv@ydGenericUsable\endcsname{269}
\newcommand{\ydArticraftUsable}{244\xspace}
\expandafter\def\csname rcv@ydArticraftUsable\endcsname{244}
\newcommand{\ydPartnetNoJoint}{112\xspace}
\expandafter\def\csname rcv@ydPartnetNoJoint\endcsname{112}
\newcommand{\ydPartnetUsable}{159\xspace}
\expandafter\def\csname rcv@ydPartnetUsable\endcsname{159}
\newcommand{\ydNativeDrawn}{252\xspace}
\expandafter\def\csname rcv@ydNativeDrawn\endcsname{252}
\newcommand{\ydNativeUsable}{186\xspace}
\expandafter\def\csname rcv@ydNativeUsable\endcsname{186}
\newcommand{\ydOursUsableMin}{298\xspace}
\expandafter\def\csname rcv@ydOursUsableMin\endcsname{298}
\newcommand{\ydOursUsableMax}{300\xspace}
\expandafter\def\csname rcv@ydOursUsableMax\endcsname{300}
\newcommand{\articraftKitchenRecords}{1,157\xspace}
\newcommand{\articraftKitchenCats}{25\xspace}
\expandafter\def\csname rcv@articraftKitchenCats\endcsname{25}
\newcommand{\articraftRecords}{10,786\xspace}
\newcommand{\ydArtKitchenUsable}{260\xspace}
\expandafter\def\csname rcv@ydArtKitchenUsable\endcsname{260}
\newcommand{\ydPnKitchenUsable}{171\xspace}
\expandafter\def\csname rcv@ydPnKitchenUsable\endcsname{171}
\newcommand{\pnKitchenCats}{11\xspace}
\expandafter\def\csname rcv@pnKitchenCats\endcsname{11}
\newcommand{\pnKitchenModels}{771\xspace}
\expandafter\def\csname rcv@pnKitchenModels\endcsname{771}
\newcommand{\abDiff}{10.6\xspace}
\expandafter\def\csname rcv@abDiff\endcsname{10.6}
\newcommand{\abDiffPn}{11.3\xspace}
\expandafter\def\csname rcv@abDiffPn\endcsname{11.3}
\newcommand{\sameDelGoodGFour}{56.8\xspace}
\expandafter\def\csname rcv@sameDelGoodGFour\endcsname{56.8}
\newcommand{\sameDelGoodFlashEight}{35.2\xspace}
\expandafter\def\csname rcv@sameDelGoodFlashEight\endcsname{35.2}
\newcommand{\tasksAllTest}{453\xspace}
\expandafter\def\csname rcv@tasksAllTest\endcsname{453}
\newcommand{\selfOpeningTest}{53\xspace}
\expandafter\def\csname rcv@selfOpeningTest\endcsname{53}
\newcommand{\groupsTest}{10\xspace}
\expandafter\def\csname rcv@groupsTest\endcsname{10}
\newcommand{\tasksNval}{93\xspace}
\expandafter\def\csname rcv@tasksNval\endcsname{93}
\newcommand{\fixturesNval}{43\xspace}
\expandafter\def\csname rcv@fixturesNval\endcsname{43}
\newcommand{\tasksAllNval}{105\xspace}
\expandafter\def\csname rcv@tasksAllNval\endcsname{105}
\newcommand{\planPaired}{137\xspace}
\expandafter\def\csname rcv@planPaired\endcsname{137}
\newcommand{\eeLeapGFour}{62\xspace}
\expandafter\def\csname rcv@eeLeapGFour\endcsname{62}

\expandafter\def\csname rcv@mutRange\endcsname{100.0}
\newcommand{\mutRangeNoPlan}{20.0\xspace}
\expandafter\def\csname rcv@mutRangeNoPlan\endcsname{20.0}

\expandafter\def\csname rcv@mutRangePlanGain\endcsname{80.0}

\expandafter\def\csname rcv@mutAxis\endcsname{100.0}
\newcommand{\mutAxisNoPlan}{56.7\xspace}
\expandafter\def\csname rcv@mutAxisNoPlan\endcsname{56.7}

\expandafter\def\csname rcv@mutAxisPlanGain\endcsname{43.3}

\expandafter\def\csname rcv@mutHeavy\endcsname{100.0}
\newcommand{\mutHeavyNoPlan}{31.7\xspace}
\expandafter\def\csname rcv@mutHeavyNoPlan\endcsname{31.7}

\expandafter\def\csname rcv@mutHeavyPlanGain\endcsname{68.3}

\expandafter\def\csname rcv@mutBlocked\endcsname{100.0}

\expandafter\def\csname rcv@mutBlockedNoPlan\endcsname{100.0}

\expandafter\def\csname rcv@mutBlockedPlanGain\endcsname{0.0}

\expandafter\def\csname rcv@mutJam\endcsname{78.3}

\expandafter\def\csname rcv@mutJamNoPlan\endcsname{78.3}

\expandafter\def\csname rcv@mutJamPlanGain\endcsname{0.0}

\expandafter\def\csname rcv@mutDetached\endcsname{98.3}

\expandafter\def\csname rcv@mutDetachedNoPlan\endcsname{98.3}

\expandafter\def\csname rcv@mutDetachedPlanGain\endcsname{0.0}

\expandafter\def\csname rcv@mutGripRemoved\endcsname{60.6}

\expandafter\def\csname rcv@mutGripRemovedNoPlan\endcsname{60.6}

\expandafter\def\csname rcv@mutGripRemovedPlanGain\endcsname{0.0}

\expandafter\def\csname rcv@mutFused\endcsname{31.7}

\expandafter\def\csname rcv@mutFusedNoPlan\endcsname{31.7}

\expandafter\def\csname rcv@mutFusedPlanGain\endcsname{0.0}
\newcommand{\mutIdentity}{11.7\xspace}
\expandafter\def\csname rcv@mutIdentity\endcsname{11.7}

\expandafter\def\csname rcv@mutIdentityNoPlan\endcsname{11.7}

\expandafter\def\csname rcv@mutIdentityPlanGain\endcsname{0.0}
\newcommand{\mutMassSmall}{11.7\xspace}
\expandafter\def\csname rcv@mutMassSmall\endcsname{11.7}

\expandafter\def\csname rcv@mutMassSmallNoPlan\endcsname{11.7}

\expandafter\def\csname rcv@mutMassSmallPlanGain\endcsname{0.0}
\newcommand{\mutN}{60\xspace}
\expandafter\def\csname rcv@mutN\endcsname{60}
\newcommand{\gatesFail}{4,716\xspace}
\newcommand{\gatesOnlySim}{40.9\xspace}
\expandafter\def\csname rcv@gatesOnlySim\endcsname{40.9}
\newcommand{\gatesOnlySimLo}{37.7\xspace}
\expandafter\def\csname rcv@gatesOnlySimLo\endcsname{37.7}
\newcommand{\gatesOnlySimHi}{44.3\xspace}
\expandafter\def\csname rcv@gatesOnlySimHi\endcsname{44.3}
\newcommand{\simoffN}{200\xspace}
\expandafter\def\csname rcv@simoffN\endcsname{200}
\newcommand{\simoffGoodOn}{51.0\xspace}
\expandafter\def\csname rcv@simoffGoodOn\endcsname{51.0}
\newcommand{\simoffGoodOff}{7.5\xspace}
\expandafter\def\csname rcv@simoffGoodOff\endcsname{7.5}
\newcommand{\simoffGoodGain}{43.5\xspace}
\expandafter\def\csname rcv@simoffGoodGain\endcsname{43.5}
\newcommand{\simoffGoodGainLo}{36.5\xspace}
\expandafter\def\csname rcv@simoffGoodGainLo\endcsname{36.5}
\newcommand{\simoffGoodGainHi}{51.0\xspace}
\expandafter\def\csname rcv@simoffGoodGainHi\endcsname{51.0}
\newcommand{\simoffUsableOn}{56.5\xspace}
\expandafter\def\csname rcv@simoffUsableOn\endcsname{56.5}
\newcommand{\simoffUsableOff}{26.0\xspace}
\expandafter\def\csname rcv@simoffUsableOff\endcsname{26.0}
\newcommand{\simoffUsableGain}{30.5\xspace}
\expandafter\def\csname rcv@simoffUsableGain\endcsname{30.5}
\newcommand{\simoffUsableGainLo}{23.0\xspace}
\expandafter\def\csname rcv@simoffUsableGainLo\endcsname{23.0}
\newcommand{\simoffUsableGainHi}{38.0\xspace}
\expandafter\def\csname rcv@simoffUsableGainHi\endcsname{38.0}
\newcommand{\simoffRealOn}{81.0\xspace}
\expandafter\def\csname rcv@simoffRealOn\endcsname{81.0}
\newcommand{\simoffRealOff}{23.5\xspace}
\expandafter\def\csname rcv@simoffRealOff\endcsname{23.5}
\newcommand{\simoffRealGain}{57.5\xspace}
\expandafter\def\csname rcv@simoffRealGain\endcsname{57.5}
\newcommand{\simoffRealGainLo}{50.0\xspace}
\expandafter\def\csname rcv@simoffRealGainLo\endcsname{50.0}
\newcommand{\simoffRealGainHi}{65.0\xspace}
\expandafter\def\csname rcv@simoffRealGainHi\endcsname{65.0}
\newcommand{\simoffRZeroOn}{50.0\xspace}
\expandafter\def\csname rcv@simoffRZeroOn\endcsname{50.0}
\newcommand{\simoffRZeroOff}{29.5\xspace}
\expandafter\def\csname rcv@simoffRZeroOff\endcsname{29.5}
\newcommand{\simoffRZeroGain}{20.5\xspace}
\expandafter\def\csname rcv@simoffRZeroGain\endcsname{20.5}
\newcommand{\simoffRZeroGainLo}{13.0\xspace}
\expandafter\def\csname rcv@simoffRZeroGainLo\endcsname{13.0}
\newcommand{\simoffRZeroGainHi}{28.5\xspace}
\expandafter\def\csname rcv@simoffRZeroGainHi\endcsname{28.5}
\newcommand{\simoffAnyOn}{61.5\xspace}
\expandafter\def\csname rcv@simoffAnyOn\endcsname{61.5}
\newcommand{\simoffAnyOff}{31.0\xspace}
\expandafter\def\csname rcv@simoffAnyOff\endcsname{31.0}
\newcommand{\simoffAnyGain}{30.5\xspace}
\expandafter\def\csname rcv@simoffAnyGain\endcsname{30.5}
\newcommand{\simoffAnyGainLo}{23.0\xspace}
\expandafter\def\csname rcv@simoffAnyGainLo\endcsname{23.0}
\newcommand{\simoffAnyGainHi}{38.5\xspace}
\expandafter\def\csname rcv@simoffAnyGainHi\endcsname{38.5}
\newcommand{\simoffUsdOn}{5.33\xspace}
\expandafter\def\csname rcv@simoffUsdOn\endcsname{5.33}
\newcommand{\simoffUsdOff}{5.75\xspace}
\expandafter\def\csname rcv@simoffUsdOff\endcsname{5.75}
\newcommand{\simoffUsdGoodOn}{10.45\xspace}
\expandafter\def\csname rcv@simoffUsdGoodOn\endcsname{10.45}
\newcommand{\simoffUsdGoodOff}{76.61\xspace}
\expandafter\def\csname rcv@simoffUsdGoodOff\endcsname{76.61}
\newcommand{\simoffLoopGainOn}{11.5\xspace}
\expandafter\def\csname rcv@simoffLoopGainOn\endcsname{11.5}
\newcommand{\simoffLoopGainOff}{1.5\xspace}
\expandafter\def\csname rcv@simoffLoopGainOff\endcsname{1.5}
\newcommand{\mcDropMax}{0.3\xspace}
\expandafter\def\csname rcv@mcDropMax\endcsname{0.3}
\newcommand{\realOkClick}{20\xspace}
\expandafter\def\csname rcv@realOkClick\endcsname{20}
\newcommand{\realNClick}{20\xspace}
\expandafter\def\csname rcv@realNClick\endcsname{20}
\newcommand{\realAngleClick}{57\xspace}
\expandafter\def\csname rcv@realAngleClick\endcsname{57}
\newcommand{\realOkNoClick}{18\xspace}
\expandafter\def\csname rcv@realOkNoClick\endcsname{18}
\newcommand{\realNNoClick}{20\xspace}
\expandafter\def\csname rcv@realNNoClick\endcsname{20}
\newcommand{\realAngleNoClick}{62\xspace}
\expandafter\def\csname rcv@realAngleNoClick\endcsname{62}
\newcommand{\realFisherP}{0.49\xspace}
\expandafter\def\csname rcv@realFisherP\endcsname{0.49}
\newcommand{\realBlindN}{10\xspace}
\expandafter\def\csname rcv@realBlindN\endcsname{10}
\newcommand{\realBlindOursBig}{9\xspace}
\expandafter\def\csname rcv@realBlindOursBig\endcsname{9}
\newcommand{\realBlindOursSmall}{6\xspace}
\expandafter\def\csname rcv@realBlindOursSmall\endcsname{6}
\newcommand{\realBlindArtKitchen}{5\xspace}
\expandafter\def\csname rcv@realBlindArtKitchen\endcsname{5}
\newcommand{\realBlindArt}{0\xspace}
\expandafter\def\csname rcv@realBlindArt\endcsname{0}
\newcommand{\realBlindPn}{0\xspace}
\expandafter\def\csname rcv@realBlindPn\endcsname{0}
\newcommand{\realBlindP}{0.011\xspace}
\expandafter\def\csname rcv@realBlindP\endcsname{0.011}
\newcommand{\gTasks}{120\xspace}
\expandafter\def\csname rcv@gTasks\endcsname{120}
\newcommand{\gFixtures}{73\xspace}
\expandafter\def\csname rcv@gFixtures\endcsname{73}
\newcommand{\gTasksAll}{531\xspace}
\expandafter\def\csname rcv@gTasksAll\endcsname{531}
\newcommand{\gTableTasks}{88\xspace}
\expandafter\def\csname rcv@gTableTasks\endcsname{88}
\newcommand{\gTen}{3.1\xspace}
\expandafter\def\csname rcv@gTen\endcsname{3.1}
\newcommand{\gThreeHundred}{39.4\xspace}
\expandafter\def\csname rcv@gThreeHundred\endcsname{39.4}
\newcommand{\gSdThreeHundred}{2.1\xspace}
\expandafter\def\csname rcv@gSdThreeHundred\endcsname{2.1}
\newcommand{\gTenThousand}{50.6\xspace}
\expandafter\def\csname rcv@gTenThousand\endcsname{50.6}
\newcommand{\gArtTest}{38.9\xspace}
\expandafter\def\csname rcv@gArtTest\endcsname{38.9}
\newcommand{\gSdArtTest}{2.1\xspace}
\expandafter\def\csname rcv@gSdArtTest\endcsname{2.1}
\newcommand{\gArtAll}{43.1\xspace}
\expandafter\def\csname rcv@gArtAll\endcsname{43.1}
\newcommand{\gSdArtAll}{2.5\xspace}
\expandafter\def\csname rcv@gSdArtAll\endcsname{2.5}
\newcommand{\gPartnet}{21.1\xspace}
\expandafter\def\csname rcv@gPartnet\endcsname{21.1}
\newcommand{\gSdPartnet}{4.6\xspace}
\expandafter\def\csname rcv@gSdPartnet\endcsname{4.6}
\newcommand{\gArtAllCat}{31.1\xspace}
\expandafter\def\csname rcv@gArtAllCat\endcsname{31.1}
\newcommand{\gSdArtAllCat}{2.4\xspace}
\expandafter\def\csname rcv@gSdArtAllCat\endcsname{2.4}
\newcommand{\gGeneric}{14.4\xspace}
\expandafter\def\csname rcv@gGeneric\endcsname{14.4}
\newcommand{\gSdGeneric}{2.5\xspace}
\expandafter\def\csname rcv@gSdGeneric\endcsname{2.5}
\newcommand{\gKitchenThreeHundred}{32.8\xspace}
\expandafter\def\csname rcv@gKitchenThreeHundred\endcsname{32.8}
\newcommand{\gSdKitchenThreeHundred}{2.9\xspace}
\expandafter\def\csname rcv@gSdKitchenThreeHundred\endcsname{2.9}
\newcommand{\gDTenKThreeHundred}{+11.1\xspace}
\newcommand{\gDTenKThreeHundredLo}{+3.7\xspace}
\newcommand{\gDTenKThreeHundredHi}{+18.2\xspace}
\newcommand{\gDThreeHundredArtTest}{+0.6\xspace}
\newcommand{\gDThreeHundredArtTestLo}{$-$4.5\xspace}
\newcommand{\gDThreeHundredArtTestHi}{+5.8\xspace}
\newcommand{\gDThreeHundredPartnet}{+18.3\xspace}
\newcommand{\gDThreeHundredPartnetLo}{+9.2\xspace}
\newcommand{\gDThreeHundredPartnetHi}{+26.7\xspace}
\newcommand{\gDTenThousandArtAll}{+7.5\xspace}
\newcommand{\gDTenThousandArtAllLo}{+0.6\xspace}
\newcommand{\gDTenThousandArtAllHi}{+14.6\xspace}
\newcommand{\gDThreeHundredGeneric}{+25.0\xspace}
\newcommand{\gDThreeHundredGenericLo}{+16.5\xspace}
\newcommand{\gDThreeHundredGenericHi}{+33.6\xspace}
\newcommand{\gDStepHundred}{+24.7\xspace}
\newcommand{\gDStepHundredLo}{+17.3\xspace}
\newcommand{\gDStepHundredHi}{+32.8\xspace}
\newcommand{\gDStepThreeHundred}{+11.7\xspace}
\newcommand{\gDStepThreeHundredLo}{+3.6\xspace}
\newcommand{\gDStepThreeHundredHi}{+19.0\xspace}
\newcommand{\gDStepThousand}{+5.0\xspace}
\newcommand{\gDStepThreeThousand}{+2.8\xspace}
\newcommand{\gDStepTenThousand}{+3.3\xspace}
\newcommand{\gArtAllUsable}{680\xspace}
\expandafter\def\csname rcv@gArtAllUsable\endcsname{680}
\newcommand{\gArtAllRecords}{805\xspace}
\expandafter\def\csname rcv@gArtAllRecords\endcsname{805}
\newcommand{\gUsableThreeHundred}{249\xspace}
\expandafter\def\csname rcv@gUsableThreeHundred\endcsname{249}
\newcommand{\gUsableArtTest}{223\xspace}
\expandafter\def\csname rcv@gUsableArtTest\endcsname{223}
\newcommand{\kTasks}{279\xspace}
\expandafter\def\csname rcv@kTasks\endcsname{279}
\newcommand{\kFixtures}{152\xspace}
\expandafter\def\csname rcv@kFixtures\endcsname{152}
\newcommand{\kTasksAll}{400\xspace}
\expandafter\def\csname rcv@kTasksAll\endcsname{400}
\newcommand{\kTen}{20.5\xspace}
\expandafter\def\csname rcv@kTen\endcsname{20.5}
\newcommand{\kThreeHundred}{51.6\xspace}
\expandafter\def\csname rcv@kThreeHundred\endcsname{51.6}
\newcommand{\kSdThreeHundred}{2.2\xspace}
\expandafter\def\csname rcv@kSdThreeHundred\endcsname{2.2}
\newcommand{\kTenThousand}{58.1\xspace}
\expandafter\def\csname rcv@kTenThousand\endcsname{58.1}
\newcommand{\kArtKitchen}{41.7\xspace}
\expandafter\def\csname rcv@kArtKitchen\endcsname{41.7}
\newcommand{\kSdArtKitchen}{2.6\xspace}
\expandafter\def\csname rcv@kSdArtKitchen\endcsname{2.6}
\newcommand{\kArtAll}{41.0\xspace}
\expandafter\def\csname rcv@kArtAll\endcsname{41.0}
\newcommand{\kSdArtAll}{0.9\xspace}
\expandafter\def\csname rcv@kSdArtAll\endcsname{0.9}
\newcommand{\kPnKitchen}{34.6\xspace}
\expandafter\def\csname rcv@kPnKitchen\endcsname{34.6}
\newcommand{\kSdPnKitchen}{0.5\xspace}
\expandafter\def\csname rcv@kSdPnKitchen\endcsname{0.5}
\newcommand{\kPnAll}{28.0\xspace}
\expandafter\def\csname rcv@kPnAll\endcsname{28.0}
\newcommand{\kSdPnAll}{2.2\xspace}
\expandafter\def\csname rcv@kSdPnAll\endcsname{2.2}
\newcommand{\kGeneric}{29.2\xspace}
\expandafter\def\csname rcv@kGeneric\endcsname{29.2}
\newcommand{\kSdGeneric}{1.4\xspace}
\expandafter\def\csname rcv@kSdGeneric\endcsname{1.4}
\newcommand{\kNative}{48.1\xspace}
\expandafter\def\csname rcv@kNative\endcsname{48.1}
\newcommand{\kSdNative}{1.5\xspace}
\expandafter\def\csname rcv@kSdNative\endcsname{1.5}
\newcommand{\kDArtKitchen}{+9.9\xspace}
\newcommand{\kDArtKitchenLo}{+6.1\xspace}
\newcommand{\kDArtKitchenHi}{+13.6\xspace}
\newcommand{\kDPnKitchen}{+17.0\xspace}
\newcommand{\kDPnKitchenLo}{+12.9\xspace}
\newcommand{\kDPnKitchenHi}{+21.1\xspace}
\newcommand{\kDGenericAbs}{22.5\xspace}
\expandafter\def\csname rcv@kDGenericAbs\endcsname{22.5}
\newcommand{\kDGeneric}{+22.5\xspace}
\newcommand{\kDGenericLo}{+17.3\xspace}
\newcommand{\kDGenericHi}{+27.5\xspace}
\newcommand{\kDTenKThreeHundred}{+6.5\xspace}
\newcommand{\kDTenKThreeHundredLo}{+3.4\xspace}
\newcommand{\kDTenKThreeHundredHi}{+9.5\xspace}
\newcommand{\kDStepThirty}{+12.4\xspace}
\newcommand{\kDStepThirtyLo}{+9.5\xspace}
\newcommand{\kDStepThirtyHi}{+15.6\xspace}
\newcommand{\kDStepHundred}{+11.0\xspace}
\newcommand{\kDStepHundredLo}{+7.2\xspace}
\newcommand{\kDStepHundredHi}{+14.7\xspace}
\newcommand{\kDStepThreeHundred}{+7.6\xspace}
\newcommand{\kDStepThreeHundredLo}{+4.3\xspace}
\newcommand{\kDStepThreeHundredHi}{+11.0\xspace}
\newcommand{\kDStepThousand}{+3.5\xspace}
\newcommand{\kDStepThousandLo}{+0.5\xspace}
\newcommand{\kDStepThousandHi}{+6.5\xspace}
\newcommand{\kDStepThreeThousand}{$-$2.5\xspace}
\newcommand{\kDStepThreeThousandLo}{$-$5.7\xspace}
\newcommand{\kDStepThreeThousandHi}{+0.7\xspace}
\newcommand{\kDStepTenThousand}{+5.5\xspace}
\newcommand{\kDStepTenThousandLo}{+2.5\xspace}
\newcommand{\kDStepTenThousandHi}{+8.5\xspace}
\newcommand{\kDNative}{+3.5\xspace}
\newcommand{\kDNativeLo}{$-$0.4\xspace}
\newcommand{\kDNativeHi}{+7.3\xspace}
\newcommand{\kDTenKNative}{+9.9\xspace}
\newcommand{\kDTenKNativeLo}{+5.6\xspace}
\newcommand{\kDTenKNativeHi}{+14.4\xspace}
\newcommand{\kDPnFilter}{+6.7\xspace}
\newcommand{\kDPnFilterLo}{+2.7\xspace}
\newcommand{\kDPnFilterHi}{+10.7\xspace}
\newcommand{\kDArtFilter}{+0.7\xspace}
\newcommand{\kDArtFilterLo}{$-$3.1\xspace}
\newcommand{\kDArtFilterHi}{+4.5\xspace}
\newcommand{\aTasks}{399\xspace}
\expandafter\def\csname rcv@aTasks\endcsname{399}
\newcommand{\aTen}{15.3\xspace}
\expandafter\def\csname rcv@aTen\endcsname{15.3}
\newcommand{\aTenThousand}{55.8\xspace}
\expandafter\def\csname rcv@aTenThousand\endcsname{55.8}
\newcommand{\aDTenThousandThreeHundred}{+7.9\xspace}
\newcommand{\aDTenThousandThreeHundredLo}{+4.7\xspace}
\newcommand{\aDTenThousandThreeHundredHi}{+10.9\xspace}
\newcommand{\aDTenThousandTen}{+40.5\xspace}
\newcommand{\aDTenThousandTenLo}{+36.5\xspace}
\newcommand{\aDTenThousandTenHi}{+44.4\xspace}
\newcommand{\vlaTasks}{8\xspace}
\expandafter\def\csname rcv@vlaTasks\endcsname{8}
\newcommand{\vlaTestAssets}{56\xspace}
\expandafter\def\csname rcv@vlaTestAssets\endcsname{56}
\newcommand{\vlaEpisodes}{50\xspace}
\expandafter\def\csname rcv@vlaEpisodes\endcsname{50}
\newcommand{\vlaZeroShot}{0.3\xspace}
\expandafter\def\csname rcv@vlaZeroShot\endcsname{0.3}
\newcommand{\vlaOursTen}{15.6\xspace}
\expandafter\def\csname rcv@vlaOursTen\endcsname{15.6}
\newcommand{\vlaOursThirty}{26.5\xspace}
\expandafter\def\csname rcv@vlaOursThirty\endcsname{26.5}
\newcommand{\vlaOursMG}{37.2\xspace}
\expandafter\def\csname rcv@vlaOursMG\endcsname{37.2}
\newcommand{\vlaNative}{63.4\xspace}
\expandafter\def\csname rcv@vlaNative\endcsname{63.4}
\newcommand{\vlaOursTenEp}{15.8\xspace}
\expandafter\def\csname rcv@vlaOursTenEp\endcsname{15.8}
\newcommand{\vlaOursMGEp}{45.4\xspace}
\expandafter\def\csname rcv@vlaOursMGEp\endcsname{45.4}
\newcommand{\vlaDThirtyTen}{+10.9\xspace}
\newcommand{\vlaDThirtyTenLo}{+6.8\xspace}
\newcommand{\vlaDThirtyTenHi}{+15.3\xspace}
\newcommand{\vlaDHundredThirty}{+10.7\xspace}
\newcommand{\vlaDHundredThirtyLo}{+7.0\xspace}
\newcommand{\vlaDHundredThirtyHi}{+14.6\xspace}
\newcommand{\vlaDHundredTen}{+21.6\xspace}
\newcommand{\vlaDHundredTenLo}{+16.7\xspace}
\newcommand{\vlaDHundredTenHi}{+26.6\xspace}
\newcommand{\vlaDEpThirtyTen}{+10.7\xspace}
\newcommand{\vlaDEpThirtyTenLo}{+6.8\xspace}
\newcommand{\vlaDEpThirtyTenHi}{+14.7\xspace}
\newcommand{\vlaDEpHundredThirty}{+18.9\xspace}
\newcommand{\vlaDEpHundredThirtyLo}{+15.9\xspace}
\newcommand{\vlaDEpHundredThirtyHi}{+22.1\xspace}
\newcommand{\vlaDEpHundredTen}{+29.6\xspace}
\newcommand{\vlaDEpHundredTenLo}{+25.3\xspace}
\newcommand{\vlaDEpHundredTenHi}{+33.6\xspace}
\newcommand{\vlaDSameTen}{+0.2\xspace}
\newcommand{\vlaDSameTenLo}{$-$2.0\xspace}
\newcommand{\vlaDSameTenHi}{+2.5\xspace}
\newcommand{\vlaDSameHundred}{+8.2\xspace}
\newcommand{\vlaDSameHundredLo}{+5.2\xspace}
\newcommand{\vlaDSameHundredHi}{+11.2\xspace}
\newcommand{\vlaAssetsTen}{23\xspace}
\expandafter\def\csname rcv@vlaAssetsTen\endcsname{23}
\newcommand{\vlaAssetsThirty}{68\xspace}
\expandafter\def\csname rcv@vlaAssetsThirty\endcsname{68}
\newcommand{\vlaArtTen}{11.3\xspace}
\expandafter\def\csname rcv@vlaArtTen\endcsname{11.3}
\newcommand{\vlaArtTenAssets}{40\xspace}
\expandafter\def\csname rcv@vlaArtTenAssets\endcsname{40}
\newcommand{\vlaArtTenTasks}{5\xspace}
\expandafter\def\csname rcv@vlaArtTenTasks\endcsname{5}
\newcommand{\vlaArtAll}{10.8\xspace}
\expandafter\def\csname rcv@vlaArtAll\endcsname{10.8}
\newcommand{\vlaArtAllLo}{8.0\xspace}
\expandafter\def\csname rcv@vlaArtAllLo\endcsname{8.0}
\newcommand{\vlaArtAllHi}{13.5\xspace}
\expandafter\def\csname rcv@vlaArtAllHi\endcsname{13.5}
\newcommand{\vlaArtAllAssets}{52\xspace}
\expandafter\def\csname rcv@vlaArtAllAssets\endcsname{52}
\newcommand{\vlaArtAllTasks}{5\xspace}
\expandafter\def\csname rcv@vlaArtAllTasks\endcsname{5}
\newcommand{\vlaStepsEpArtAll}{22{,}000\xspace}
\newcommand{\vlaDArtTen}{+4.6\xspace}
\newcommand{\vlaDArtTenLo}{+2.1\xspace}
\newcommand{\vlaDArtTenHi}{+7.2\xspace}
\newcommand{\vlaDArtTenCov}{+4.8\xspace}
\newcommand{\vlaDArtTenCovLo}{+0.7\xspace}
\newcommand{\vlaDArtTenCovHi}{+8.6\xspace}
\newcommand{\vlaDArtAllHundred}{+34.7\xspace}
\newcommand{\vlaDArtAllHundredLo}{+30.4\xspace}
\newcommand{\vlaDArtAllHundredHi}{+39.0\xspace}
\newcommand{\vlaDArtAllThirty}{+15.7\xspace}
\newcommand{\vlaDArtAllThirtyLo}{+11.5\xspace}
\newcommand{\vlaDArtAllThirtyHi}{+20.0\xspace}
\newcommand{\vlaDArtAllThirtyCov}{+12.1\xspace}
\newcommand{\vlaDArtAllThirtyCovLo}{+7.4\xspace}
\newcommand{\vlaDArtAllThirtyCovHi}{+16.7\xspace}

%% file: supp/supp_preamble.tex
\input{supp/supp_numbers}
\input{supp/gen/lib_numbers}
\input{supp/gen/a3_numbers}
\input{supp/gen/base5_numbers}
\input{supp/gen/p3_numbers}
\input{supp/gen/b5_numbers}
\input{supp/gen/coder_numbers}
\input{supp/gen/rel_numbers}
\input{supp/gen/vla_numbers}
\xspaceaddexceptions{\,}
\usepackage{enumitem}
\usepackage{placeins}


\providecommand{\mainref}[1]{\cref{#1}}
\providecommand{\Mainref}[1]{\Cref{#1}}
\providecommand{\ofmain}{\xspace}
\crefname{appendix}{App.}{Apps.}\Crefname{appendix}{Appendix}{Appendices}
\crefname{subappendix}{App.}{Apps.}\Crefname{subappendix}{Appendix}{Appendices}
\crefname{subsubappendix}{App.}{Apps.}\Crefname{subsubappendix}{Appendix}{Appendices}

%% file: supp/supp_numbers.tex
\newcommand{\sSuccessPct}{80\xspace}
\newcommand{\sPullN}{100\xspace}
\newcommand{\sTwistNm}{3\xspace}
\newcommand{\sMinEes}{2\xspace}
\newcommand{\sRounds}{6\xspace}
\newcommand{\sMinutes}{180\xspace}
\newcommand{\sPickMargin}{0.1\xspace}
\newcommand{\sNoChangeRetries}{2\xspace}
\newcommand{\sPrompts}{10,000\xspace}
\newcommand{\sProducts}{80\xspace}
\newcommand{\sCategories}{4\xspace}
\newcommand{\sLoopMedianMinGFour}{176\xspace}
\newcommand{\sLoopStopPassGFour}{46.4\xspace}
\newcommand{\sLoopMedianMinFlashEight}{158\xspace}
\newcommand{\sLoopStopPassFlashEight}{24.3\xspace}
\newcommand{\sIsaacN}{543\xspace}
\newcommand{\sIsaacAgree}{515\xspace}
\newcommand{\sIsaacPassFail}{26\xspace}
\newcommand{\sIsaacNear}{6\xspace}
\newcommand{\sIsaacStill}{13\xspace}
\newcommand{\sIsaacTwistNm}{10\xspace}
\newcommand{\sMutGripN}{33\xspace}
\newcommand{\sMutBases}{60\xspace}
\newcommand{\sPoints}{2,048\xspace}
\newcommand{\sKnn}{20\xspace}
\newcommand{\sLabelCm}{4\xspace}
\newcommand{\sClickCm}{5\xspace}
\newcommand{\sPosWMax}{200\xspace}
\newcommand{\sTrainSteps}{156,300\xspace}
\newcommand{\sPerJoint}{24\xspace}
\newcommand{\sBatch}{16\xspace}
\newcommand{\sLr}{$10^{-3}$\xspace}
\newcommand{\sExecSteps}{50\xspace}
\newcommand{\sExecStepCm}{2\xspace}
\newcommand{\sExecKp}{2000\xspace}
\newcommand{\sExecKd}{60\xspace}
\newcommand{\sExecMaxN}{100\xspace}
\newcommand{\sExecSuccessPct}{50\xspace}
\newcommand{\sTrainHours}{6.2\xspace}
\newcommand{\sTrainJobs}{3\xspace}
\newcommand{\sFixturesAllTest}{208\xspace}
\newcommand{\sFixturesAllNval}{49\xspace}
\newcommand{\sPlanEtoE}{150\xspace}
\newcommand{\sPlanGoodDiff}{+0.7\xspace}
\newcommand{\sPlanGoodLo}{$-$8.8\xspace}
\newcommand{\sPlanGoodHi}{+9.5\xspace}
\newcommand{\sEeTasksGFour}{3,217\xspace}
\newcommand{\sEeTasksFlashEight}{3,011\xspace}
\newcommand{\sLeapHook}{68\xspace}
\newcommand{\sLeapWrap}{16\xspace}
\newcommand{\sLeapPinch}{15\xspace}
\newcommand{\sCabNoHold}{88.9\xspace}
\newcommand{\sCabTasks}{1,014\xspace}
\newcommand{\sCabDoors}{456\xspace}
\newcommand{\sCabDrawers}{558\xspace}
\newcommand{\sCabModels}{420\xspace}
\newcommand{\sCabOracleDoors}{76.5\xspace}
\newcommand{\sCabOracleSliders}{62.0\xspace}
\newcommand{\sCostPerGoodGFour}{9.49\xspace}
\newcommand{\sCostPerGoodFlashEight}{15.05\xspace}
\newcommand{\sCostPairedN}{1,000\xspace}
\newcommand{\sCostPairedDiff}{0.00\xspace}
\newcommand{\sCostGFourCheaper}{499\xspace}
\newcommand{\sGatesAssets}{3,141\xspace}
\newcommand{\sGatesThoughts}{1,772\xspace}
\newcommand{\sGatesNoAccessPct}{78\xspace}
\newcommand{\sGatesOnlySimDeliv}{44.4\xspace}
\newcommand{\sGatesGeoDeliv}{34.5\xspace}
\newcommand{\sGatesOnlySimRoundZero}{36.6\xspace}
\newcommand{\sGatesGeoRoundZero}{43.8\xspace}
\newcommand{\sGatesSlipsVlm}{18.2\xspace}
\newcommand{\sGatesBlockedVlm}{57.7\xspace}
\newcommand{\sGatesBlockedGeo}{53.6\xspace}
\newcommand{\sSimoffN}{200\xspace}
\newcommand{\sSimoffEeAnyOn}{86.9\xspace}
\newcommand{\sSimoffEeAnyOff}{68.9\xspace}
\newcommand{\sSimoffEeAnyDiff}{$-$18.0 [$-$22.8, $-$13.6]\xspace}
\newcommand{\sSimoffEeJawOn}{75.4\xspace}
\newcommand{\sSimoffEeJawOff}{37.6\xspace}
\newcommand{\sSimoffEeJawDiff}{$-$37.7 [$-$43.5, $-$31.9]\xspace}
\newcommand{\sSimoffEeSuctionOn}{64.8\xspace}
\newcommand{\sSimoffEeSuctionOff}{49.6\xspace}
\newcommand{\sSimoffEeSuctionDiff}{$-$15.2 [$-$20.6, $-$9.7]\xspace}
\newcommand{\sSimoffEeHandOn}{61.4\xspace}
\newcommand{\sSimoffEeHandOff}{38.0\xspace}
\newcommand{\sSimoffEeHandDiff}{$-$23.4 [$-$28.8, $-$18.2]\xspace}
\newcommand{\sSimoffEeTasksOn}{642\xspace}
\newcommand{\sSimoffEeTasksOff}{611\xspace}
\newcommand{\sMcDeepMm}{5\xspace}
\newcommand{\sMcExtentMm}{50\xspace}
\newcommand{\sMcShallowMm}{2\xspace}
\newcommand{\sMcN}{1,975\xspace}
\newcommand{\sMcDeep}{300\xspace}
\newcommand{\sMcDeepGateErr}{291\xspace}
\newcommand{\sMcDeepMount}{109\xspace}
\newcommand{\sMcDeepGood}{6\xspace}
\newcommand{\sGalleryTypes}{36\xspace}
\newcommand{\sNoPlanGFour}{13\xspace}
\newcommand{\sRunsGFour}{987\xspace}
\newcommand{\sVerOfAllGFour}{56.1\xspace}
\newcommand{\sNoPlanFlashEight}{12\xspace}
\newcommand{\sRunsFlashEight}{988\xspace}
\newcommand{\sVerOfAllFlashEight}{34.8\xspace}
\newcommand{\sMutRepBases}{7\xspace}
\newcommand{\sMutRepAsset}{4\xspace}
\newcommand{\sMutRepFloat}{2\xspace}
\newcommand{\sMutRepTask}{1\xspace}
\newcommand{\sMutTaskSame}{59\xspace}
\newcommand{\sMutBasesAll}{60\xspace}

%% file: supp/gen/lib_numbers.tex
\newcommand{\sLOursLost}{3\xspace}
\newcommand{\sLOursDrawnAll}{900\xspace}
\newcommand{\sLPnKitchenNoJoint}{80\xspace}
\newcommand{\sLPnKitchenSelf}{47\xspace}
\newcommand{\sLNativeSelf}{24\xspace}
\newcommand{\sLArtPool}{345\xspace}
\newcommand{\sLArtPoolOneCats}{16\xspace}
\newcommand{\sLArtPoolOneMax}{10\xspace}
\newcommand{\sLArtPoolTwoCats}{64\xspace}
\newcommand{\sLArtPoolTwoPer}{3\xspace}
\newcommand{\sLArtDrawCats}{80\xspace}
\newcommand{\sLArtDrawKitchen}{96\xspace}
\newcommand{\sLArtDrawKitchenUsable}{77\xspace}
\newcommand{\sLPnPool}{672\xspace}
\newcommand{\sLPnDrawCats}{46\xspace}
\newcommand{\sLPnPer}{15\xspace}
\newcommand{\sLPnDrawKitchen}{64\xspace}
\newcommand{\sLPnDrawKitchenUsable}{41\xspace}
\newcommand{\sLGenTypes}{64\xspace}
\newcommand{\sLGenFamilies}{8\xspace}
\newcommand{\sLGenKitchenTypes}{12\xspace}
\newcommand{\sLGenDrawKitchen}{57\xspace}
\newcommand{\sLGenFlashEight}{154\xspace}
\newcommand{\sLGenFlashSeven}{146\xspace}
\newcommand{\sLNativeGroups}{14\xspace}
\newcommand{\sLNativeTestGroups}{10\xspace}
\newcommand{\sLNativeOtherGroups}{4\xspace}
\newcommand{\sLAbObjects}{50\xspace}
\newcommand{\sLAbDemos}{20\xspace}
\newcommand{\sLAbMinDemos}{10\xspace}
\newcommand{\sLAbTries}{30\xspace}
\newcommand{\sLAbExamSample}{80\xspace}
\newcommand{\sLAbHorizon}{35\xspace}
\newcommand{\sLAbExamTasks}{71\xspace}
\newcommand{\sLAbExamTrials}{139\xspace}
\newcommand{\sLAbSuccPartnet}{13.7\xspace}
\newcommand{\sLAbSuccArticraft}{14.4\xspace}
\newcommand{\sLAbDrawnArticraft}{78\xspace}
\newcommand{\sLAbSuccKitchen}{24.5\xspace}
\newcommand{\sLAbDrawnKitchen}{64\xspace}
\newcommand{\sLAbSuccReleased}{22.3\xspace}
\newcommand{\sLAbReleasedObjects}{200\xspace}
\newcommand{\sLAbArtPn}{+0.7\xspace}
\newcommand{\sLAbArtPnLo}{$-$5.6\xspace}
\newcommand{\sLAbArtPnHi}{+7.0\xspace}
\newcommand{\sLTrainSteps}{156,300\xspace}
\newcommand{\sLDefDensity}{700\xspace}
\newcommand{\sLHingeDamp}{0.05\xspace}
\newcommand{\sLHingeFric}{0.02\xspace}
\newcommand{\sLSlideDamp}{1.0\xspace}
\newcommand{\sLSlideFric}{0.2\xspace}
\newcommand{\sLMassClampLo}{0.05\xspace}
\newcommand{\sLMassClampHi}{40\xspace}
\newcommand{\sLGeomFric}{0.8\xspace}
\newcommand{\sLRrClickLo}{84\xspace}
\newcommand{\sLRrClickHi}{100\xspace}
\newcommand{\sLRrClickLatch}{20\xspace}
\newcommand{\sLRrClickAngMin}{38\xspace}
\newcommand{\sLRrClickAngMax}{78\xspace}
\newcommand{\sLRrClickFirst}{18\xspace}
\newcommand{\sLRrClickSlipS}{11.8\xspace}
\newcommand{\sLRrNoClickLo}{70\xspace}
\newcommand{\sLRrNoClickHi}{97\xspace}
\newcommand{\sLRrNoClickLatch}{19\xspace}
\newcommand{\sLRrNoClickAngMin}{41\xspace}
\newcommand{\sLRrNoClickAngMax}{88\xspace}
\newcommand{\sLRrNoClickSlip}{17\xspace}
\newcommand{\sLRrNoClickSteps}{3\xspace}
\newcommand{\sLRrNoClickFirst}{19\xspace}
\newcommand{\sLRrLatchMinN}{25\xspace}
\newcommand{\sLRrLatchMaxN}{35\xspace}
\newcommand{\sLRrFailOneAng}{0\xspace}
\newcommand{\sLRrFailTwoAng}{9.7\xspace}
\newcommand{\sLRrContactN}{8\xspace}
\newcommand{\sLRrPullK}{1000\xspace}
\newcommand{\sLRrStepCm}{2\xspace}
\newcommand{\sLRrStepS}{0.25\xspace}
\newcommand{\sLRrSteps}{50\xspace}
\newcommand{\sLRrRampLo}{20\xspace}
\newcommand{\sLRrRampStep}{5\xspace}
\newcommand{\sLRrRampHi}{40\xspace}
\newcommand{\sLRrSlipMm}{3\xspace}
\newcommand{\sLRrSlipPct}{50\xspace}
\newcommand{\sLRrElLo}{5\xspace}
\newcommand{\sLRrElHi}{55\xspace}
\newcommand{\sLRrDistLo}{2.2\xspace}
\newcommand{\sLRrDistHi}{5.0\xspace}
\newcommand{\sLRrTrainSteps}{156,300\xspace}
\newcommand{\sLRrRampMoveCm}{3\xspace}
\newcommand{\sLRrRampStallMm}{2\xspace}
\newcommand{\sLRrSuccDeg}{10\xspace}
\newcommand{\sLRrSuccS}{0.5\xspace}
\newcommand{\sLRrLatchDeg}{3\xspace}
\newcommand{\sLRrDepthScale}{1.5\xspace}
\newcommand{\sLExecRegrasps}{2\xspace}
\newcommand{\sLExecPlanK}{6\xspace}
\newcommand{\sLExecFlowMin}{0.15\xspace}
\newcommand{\sLExecSepCm}{3\xspace}
\newcommand{\sLCamAz}{70\xspace}
\newcommand{\sLCamElLo}{5\xspace}
\newcommand{\sLCamElHi}{40\xspace}
\newcommand{\sLCamDistLo}{2.2\xspace}
\newcommand{\sLCamDistHi}{3.0\xspace}
\newcommand{\sLCamFov}{40\xspace}
\newcommand{\sLCamTestAz}{19\xspace}
\newcommand{\sLCamTestEl}{14\xspace}
\newcommand{\sLCamTestDist}{2.2\xspace}
\newcommand{\sLClickSigmaCm}{5\xspace}
\newcommand{\sLPadFric}{1.5\xspace}
\newcommand{\sLPadSolref}{2\xspace}
\newcommand{\sLStepMs}{1\xspace}
\newcommand{\sLMaxPullN}{100\xspace}
\newcommand{\sLIsaacDtMs}{2\xspace}
\newcommand{\sLIsaacPadFric}{1.5\xspace}
\newcommand{\sLIsaacPosIter}{32\xspace}
\newcommand{\sLIsaacVelIter}{4\xspace}
\newcommand{\sLIsaacContactMm}{2\xspace}
\newcommand{\sLPoolTypes}{80\xspace}

%% file: supp/gen/a3_numbers.tex
\newcommand{\aTPrompts}{10,000\xspace}
\newcommand{\aTTypes}{80\xspace}
\newcommand{\aTTestModels}{208\xspace}
\newcommand{\aTTestGroups}{eleven\xspace}
\newcommand{\aTHitsRoboCasa}{zero\xspace}
\newcommand{\aTHitsModels}{zero\xspace}
\newcommand{\aTMatchedTypes}{39\xspace}
\newcommand{\aTTypesPerGroupMin}{one\xspace}
\newcommand{\aTTypesPerGroupMax}{nine\xspace}
\newcommand{\aTPoolN}{10,000\xspace}
\newcommand{\aTPoolTypes}{80\xspace}
\newcommand{\aTPoolPerTypeMin}{112\xspace}
\newcommand{\aTPoolPerTypeMed}{124\xspace}
\newcommand{\aTPoolPerTypeMax}{138\xspace}
\newcommand{\aTPoolSigs}{9,619\xspace}
\newcommand{\aTPoolSigShare}{96.2\xspace}
\newcommand{\aTSigBinPct}{25\xspace}
\newcommand{\aTSelfMed}{2.4\xspace}
\newcommand{\aTRefineTop}{32\xspace}
\newcommand{\aTNearStrict}{1.1\xspace}
\newcommand{\aTNearKin}{1.25\xspace}
\newcommand{\aTTestPoolMed}{3.1\xspace}
\newcommand{\aTTestPoolNearKin}{two\xspace}
\newcommand{\aTTestPoolNearStrict}{two\xspace}
\newcommand{\aTPoolPoolMed}{2.9\xspace}
\newcommand{\aTNNTypeMatch}{51\xspace}
\newcommand{\aTOursMed}{3.3\xspace}
\newcommand{\aTArtKitchenMed}{3.4\xspace}
\newcommand{\aTPnMed}{3.5\xspace}
\newcommand{\aTTestNativeNear}{19\xspace}
\newcommand{\aTTestTestNear}{19\xspace}
\newcommand{\aTTestCloserThanPoolMedian}{24\xspace}
\newcommand{\aTMutIdentityLo}{5.8\xspace}
\newcommand{\aTMutIdentityHi}{22.2\xspace}
\newcommand{\aTMutFusedLo}{21.3\xspace}
\newcommand{\aTMutFusedHi}{44.2\xspace}
\newcommand{\aTMutFused}{31.7\xspace}
\newcommand{\aTMutGripLo}{43.7\xspace}
\newcommand{\aTMutGripHi}{75.3\xspace}
\newcommand{\aTMutGrip}{60.6\xspace}
\newcommand{\aTMutBlockedLo}{94.0\xspace}
\newcommand{\aTIsaacAssets}{130\xspace}
\newcommand{\aTIsaacAgree}{94.8\xspace}
\newcommand{\aTIsaacPassPass}{95.1\xspace}
\newcommand{\aTIsaacPassLo}{92.9\xspace}
\newcommand{\aTIsaacPassHi}{96.6\xspace}
\newcommand{\aTIsaacFailLo}{62.1\xspace}
\newcommand{\aTIsaacFailHi}{96.3\xspace}
\newcommand{\aTIsaacFailN}{15\xspace}
\newcommand{\aTIsaacFailK}{13\xspace}
\newcommand{\aTIsaacPassN}{528\xspace}
\newcommand{\aTGuardFlagPctGFour}{40.8\xspace}
\newcommand{\aTGuardRunsPctGFour}{64.4\xspace}
\newcommand{\aTGuardAgreeGFour}{95.1\xspace}
\newcommand{\aTGuardKappaGFour}{0.90\xspace}
\newcommand{\aTGuardFlagPctFlashEight}{54.9\xspace}
\newcommand{\aTGuardRunsPctFlashEight}{74.7\xspace}
\newcommand{\aTGuardAgreeFlashEight}{94.1\xspace}
\newcommand{\aTGuardKappaFlashEight}{0.88\xspace}
\newcommand{\aTSelDelivGFour}{56.8\xspace}
\newcommand{\aTSelFirstGFour}{62.7\xspace}
\newcommand{\aTSelFirstDiffGFour}{+5.9\xspace}
\newcommand{\aTSelFirstLoGFour}{+4.1\xspace}
\newcommand{\aTSelFirstHiGFour}{+7.8\xspace}
\newcommand{\aTSelRunsGFour}{987\xspace}
\newcommand{\aTSelDelivFlashEight}{35.2\xspace}
\newcommand{\aTSelFirstDiffFlashEight}{+1.3\xspace}
\newcommand{\aTSelFirstLoFlashEight}{$-$0.2\xspace}
\newcommand{\aTSelFirstHiFlashEight}{+2.8\xspace}
\newcommand{\aTSelRunsFlashEight}{988\xspace}

%% file: supp/gen/base5_numbers.tex
\newcommand{\sBN}{10\xspace}
\newcommand{\sBTotal}{50\xspace}
\newcommand{\sBBlocks}{10\xspace}
\newcommand{\sBBlockSize}{5\xspace}
\newcommand{\sBRunIdxLo}{24.5\xspace}
\newcommand{\sBRunIdxMax}{49\xspace}
\newcommand{\sBSessOneN}{4\xspace}
\newcommand{\sBOpenDeg}{10\xspace}
\newcommand{\sBOpenS}{0.5\xspace}
\newcommand{\sBLatchDeg}{3\xspace}
\newcommand{\sBNoHoldMm}{4\xspace}
\newcommand{\sBShortMm}{26\xspace}
\newcommand{\sBPullSteps}{50\xspace}
\newcommand{\sBTopDownDeg}{30\xspace}
\newcommand{\sBShowDeg}{30\xspace}
\newcommand{\sBOkOursBig}{9\xspace}
\newcommand{\sBAngMedOursBig}{65\xspace}
\newcommand{\sBSlipSOursBig}{13.1\xspace}
\newcommand{\sBHoldWOursBig}{14\xspace}
\newcommand{\sBOkOursSmall}{6\xspace}
\newcommand{\sBTopDownOursSmall}{1\xspace}
\newcommand{\sBOkArtKitchen}{5\xspace}
\newcommand{\sBTopDownArt}{10\xspace}
\newcommand{\sBTopDownPn}{10\xspace}
\newcommand{\sBTrainSteps}{156,300\xspace}
\newcommand{\sBPOursSmallArt}{0.011\xspace}
\newcommand{\sBOffMax}{27\xspace}
\newcommand{\sBTurnMax}{10.8\xspace}
\newcommand{\sBOffMeanLo}{12\xspace}
\newcommand{\sBOffMeanHi}{14\xspace}
\newcommand{\sBTurnMeanLo}{6.2\xspace}
\newcommand{\sBTurnMeanHi}{7.3\xspace}
\newcommand{\sBPatTopNothing}{17\xspace}
\newcommand{\sBPatTopSlip}{2\xspace}
\newcommand{\sBPatSelfcoll}{2\xspace}
\newcommand{\sBPatHandleUpper}{5\xspace}
\newcommand{\sBPatHandleUpperOursBig}{1\xspace}
\newcommand{\sBPatHandleUpperArtKitchen}{4\xspace}
\newcommand{\sBPatHandleFellback}{3\xspace}
\newcommand{\sBFails}{30\xspace}
\newcommand{\sBTopShort}{8\xspace}
\newcommand{\sBTopClosed}{9\xspace}
\newcommand{\sBUpperShort}{3\xspace}
\newcommand{\sBUpperSlip}{2\xspace}
\newcommand{\sBUpperSlipSteps}{2\xspace}
\newcommand{\sBGoalOkLo}{10\xspace}
\newcommand{\sBGoalOkHi}{15\xspace}
\newcommand{\sBGoalUpLo}{17\xspace}
\newcommand{\sBGoalUpHi}{19\xspace}
\newcommand{\sBTopDownAll}{21\xspace}
\newcommand{\sBSimTrials}{510\xspace}
\newcommand{\sBOfflOursSmall}{20\xspace}
\newcommand{\sBOfflArt}{10\xspace}
\newcommand{\sBOfflPn}{12\xspace}
\newcommand{\sBOfflN}{20\xspace}

%% file: supp/gen/p3_numbers.tex
\newcommand{\sPtSeeds}{3\xspace}
\newcommand{\sPtAssetsOn}{196\xspace}
\newcommand{\sPtAssetsOff}{195\xspace}

%% file: supp/gen/b5_numbers.tex
\newcommand{\sBfN}{200\xspace}
\newcommand{\sBfOn}{51.0\xspace}
\newcommand{\sBfRerun}{46.0\xspace}
\newcommand{\sBfRerunOp}{52.0\xspace}
\newcommand{\sBfRerunReal}{72.0\xspace}
\newcommand{\sBfRerunJoint}{78.0\xspace}
\newcommand{\sBfRerunNoDl}{12\xspace}
\newcommand{\sBfBinaryOp}{34.5\xspace}
\newcommand{\sBfBinaryJoint}{62.5\xspace}
\newcommand{\sBfBinaryNoDl}{12\xspace}
\newcommand{\sBfNogripOp}{33.5\xspace}
\newcommand{\sBfNogripJoint}{78.0\xspace}
\newcommand{\sBfNogripNoDl}{13\xspace}
\newcommand{\sBfNoguardOp}{52.5\xspace}
\newcommand{\sBfNoguardReal}{42.5\xspace}
\newcommand{\sBfNoguardNoDl}{12\xspace}
\newcommand{\sBfDropMin}{14.5\xspace}
\newcommand{\sBfDropMax}{23.5\xspace}
\newcommand{\sBfRerunEvalN}{188\xspace}
\newcommand{\sBfRerunEvalPct}{48.9\xspace}

%% file: supp/gen/coder_numbers.tex
\newcommand{\sCodN}{200\xspace}
\newcommand{\sCodArgon}{51.0\xspace}
\newcommand{\sCodRerun}{46.0\xspace}
\newcommand{\sCodHydrogen}{50.0\xspace}
\newcommand{\sCodNeon}{35.0\xspace}
\newcommand{\sCodCarbon}{33.5\xspace}
\newcommand{\sCodOff}{7.5\xspace}
\newcommand{\sCodDHydrogen}{$-$1.0\xspace}
\newcommand{\sCodDHydrogenLo}{$-$8.0\xspace}
\newcommand{\sCodDHydrogenHi}{+6.0\xspace}
\newcommand{\sCodDNeon}{16.0\xspace}
\newcommand{\sCodDCarbon}{17.5\xspace}
\newcommand{\sCodMin}{33.5\xspace}
\newcommand{\sCodMax}{51.0\xspace}
\newcommand{\sCodOffDMin}{26.0\xspace}
\newcommand{\sCodOffDMinLo}{19.0\xspace}
\newcommand{\sCodOffDMinHi}{33.0\xspace}
\newcommand{\sCodHydrogenResumed}{11\xspace}
\newcommand{\sCodNeonResumed}{17\xspace}
\newcommand{\sCodCarbonResumed}{97\xspace}

%% file: supp/gen/rel_numbers.tex
\newcommand{\sRKDoors}{187\xspace}
\newcommand{\sRKSliders}{92\xspace}
\newcommand{\sRGDoors}{43\xspace}
\newcommand{\sRGSliders}{77\xspace}
\newcommand{\sRKGroups}{10\xspace}
\newcommand{\sRGCatsAll}{14\xspace}
\newcommand{\sRGTableTasks}{88\xspace}
\newcommand{\sRGTableSliders}{72\xspace}
\newcommand{\sRGTablePct}{73.3\xspace}
\newcommand{\sRGWindowTasks}{2\xspace}
\newcommand{\sRGWindowTasksAll}{108\xspace}
\newcommand{\sRGLaptopTasks}{1\xspace}
\newcommand{\sRGLaptopTasksAll}{42\xspace}
\newcommand{\sRGEmptyCats}{5\xspace}
\newcommand{\sRKDoorTen}{29.9\xspace}
\newcommand{\sRKSliderTen}{1.4\xspace}
\newcommand{\sRKDoorTenK}{62.4\xspace}
\newcommand{\sRKSliderTenK}{49.3\xspace}
\newcommand{\sRGroupFixMin}{1\xspace}
\newcommand{\sRGroupFixMax}{25\xspace}
\newcommand{\sRBigGainMinTasks}{10\xspace}
\newcommand{\sRBigGainGroups}{microwaves, ovens, stoves, toaster ovens and dishwashers\xspace}
\newcommand{\sRKettleTasks}{1\xspace}
\newcommand{\sRMixerTasks}{4\xspace}
\newcommand{\sRLowGroups}{stand mixers and sinks\xspace}
\newcommand{\sRNoGraspTen}{59.1\xspace}
\newcommand{\sRNoGraspTenK}{24.3\xspace}
\newcommand{\sRGNoGraspTen}{67.2\xspace}
\newcommand{\sRGNoGraspTenK}{30.3\xspace}
\newcommand{\sRSlipMin}{11.0\xspace}
\newcommand{\sRSlipMax}{16.0\xspace}
\newcommand{\sROraclePolicyTenK}{58.4\xspace}
\newcommand{\sROraclePlannerTenK}{80.6\xspace}
\newcommand{\sROracleFlowTenK}{69.5\xspace}
\newcommand{\sROursSdSeeds}{2.2\xspace}
\newcommand{\sRDCtrl}{+0.5\xspace}
\newcommand{\sRDCtrlLo}{$-$2.4\xspace}
\newcommand{\sRDCtrlHi}{+3.3\xspace}
\newcommand{\sRCtrl}{52.1\xspace}
\newcommand{\sRDCtrlArtKitchen}{+10.4\xspace}
\newcommand{\sRDCtrlArtKitchenLo}{+6.5\xspace}
\newcommand{\sRDCtrlArtKitchenHi}{+14.2\xspace}
\newcommand{\sRDCtrlPnKitchen}{+17.4\xspace}
\newcommand{\sRDCtrlPnKitchenLo}{+13.2\xspace}
\newcommand{\sRDCtrlPnKitchenHi}{+21.7\xspace}
\newcommand{\sRCoderDiffTen}{+15.3\xspace}
\newcommand{\sRCoderDiffTenK}{+4.3\xspace}
\newcommand{\sRCoderDiffHundredAbs}{7.2\xspace}
\newcommand{\sRAllTasks}{195\xspace}
\newcommand{\sRAllFixtures}{127\xspace}
\newcommand{\sRAllWindowTasks}{41\xspace}
\newcommand{\sRAllTableTasks}{95\xspace}
\newcommand{\sRAllCats}{12\xspace}
\newcommand{\sRAllDArtTest}{+8.9\xspace}
\newcommand{\sRAllDArtTestLo}{+3.7\xspace}
\newcommand{\sRAllDArtTestHi}{+14.6\xspace}
\newcommand{\sRAllDTenKArtAll}{+8.2\xspace}
\newcommand{\sRAllDTenKArtAllLo}{+2.9\xspace}
\newcommand{\sRAllDTenKArtAllHi}{+13.9\xspace}
\newcommand{\sRAllDTenKThreeHundred}{+3.4\xspace}
\newcommand{\sRAllDTenKThreeHundredLo}{$-$2.5\xspace}
\newcommand{\sRAllDTenKThreeHundredHi}{+9.2\xspace}
\newcommand{\sRPtOn}{51.9\xspace}
\newcommand{\sRPtOff}{47.6\xspace}
\newcommand{\sRPtDiff}{+4.3\xspace}
\newcommand{\sRPtDiffLo}{+0.2\xspace}
\newcommand{\sRPtDiffHi}{+8.5\xspace}

%% file: supp/gen/vla_numbers.tex
\newcommand{\sVlaTasks}{8\xspace}
\newcommand{\sVlaTestFixtures}{56\xspace}
\newcommand{\sVlaNatCand}{10\xspace}
\newcommand{\sVlaNatCandAll}{80\xspace}
\newcommand{\sVlaLayout}{4\xspace}
\newcommand{\sVlaStyle}{4\xspace}
\newcommand{\sVlaDemos}{50\xspace}
\newcommand{\sVlaQual}{50\xspace}
\newcommand{\sVlaCap}{3{,}000\xspace}
\newcommand{\sVlaSteps}{30{,}000\xspace}
\newcommand{\sVlaBatch}{64\xspace}
\newcommand{\sVlaWarmup}{1{,}000\xspace}
\newcommand{\sVlaPeakLr}{5\times10^{-5}\xspace}
\newcommand{\sVlaEndLr}{5\times10^{-6}\xspace}
\newcommand{\sVlaBetaA}{0.9\xspace}
\newcommand{\sVlaBetaB}{0.95\xspace}
\newcommand{\sVlaWd}{10^{-10}\xspace}
\newcommand{\sVlaClip}{1\xspace}
\newcommand{\sVlaPerTask}{100\xspace}
\newcommand{\sVlaRankVlm}{16\xspace}
\newcommand{\sVlaRankAct}{32\xspace}
\newcommand{\sVlaMixAlpha}{0.4\xspace}
\newcommand{\sVlaEpisodes}{50\xspace}
\newcommand{\sVlaZsEpisodes}{5\xspace}
\newcommand{\sVlaReplan}{5\xspace}
\newcommand{\sVlaRes}{224\xspace}
\newcommand{\sVlaBoot}{2{,}000\xspace}
\newcommand{\sVlaOursAssets}{186\xspace}
\newcommand{\sVlaOursDemosAll}{8{,}962\xspace}
\newcommand{\sVlaOursFrames}{1{,}419{,}112\xspace}
\newcommand{\sVlaNatAssets}{76\xspace}
\newcommand{\sVlaNatDemosAll}{3{,}800\xspace}
\newcommand{\sVlaNatFrames}{596{,}356\xspace}
\newcommand{\sVlaAssetsTen}{23\xspace}
\newcommand{\sVlaFramesTen}{173{,}457\xspace}
\newcommand{\sVlaAssetsThirty}{68\xspace}
\newcommand{\sVlaFramesThirty}{511{,}949\xspace}
\newcommand{\sVlaPnModels}{42\xspace}
\newcommand{\sVlaPnConverted}{4\xspace}
\newcommand{\sVlaPnChecked}{3\xspace}
\newcommand{\sVlaStepsEpTen}{9{,}000\xspace}
\newcommand{\sVlaStepsEpHundred}{71{,}000\xspace}
\newcommand{\sVlaStepsEpThirtyRule}{26{,}000\xspace}
\newcommand{\sVlaStepsCap}{100{,}000\xspace}
\newcommand{\sVlaStepsEpArtTen}{18{,}000\xspace}
\newcommand{\sVlaArtRecords}{423\xspace}
\newcommand{\sVlaArtConverted}{201\xspace}
\newcommand{\sVlaArtChecked}{144\xspace}
\newcommand{\sVlaArtQualified}{52\xspace}
\newcommand{\sVlaArtQualList}{14 for the stand-mixer head, 7 for the toaster-oven door, 9 for the dishwasher rack, 4 for the oven rack, and 18 for the stove\xspace}
\newcommand{\sVlaArtNoneList}{kettle lid, fridge drawer, and sink spout\xspace}

%% file: figures/teaser.tex
\begin{strip}
\centering
\vspace{-1.6em}
\includegraphics[width=\textwidth]{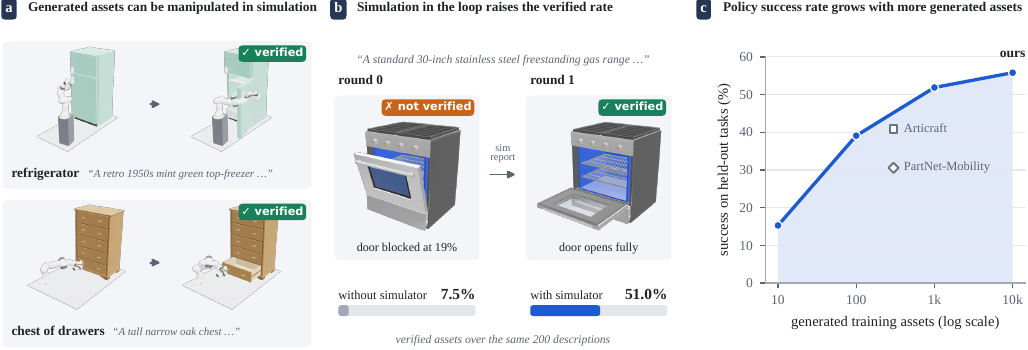}
\captionsetup{hypcap=false}
\captionof{figure}{\textbf{\method generates sim-verified articulated assets as code, and policy success improves with more generated assets.}
(a)~Generated assets manipulated by a simulated gripper (the arm is shown for illustration).
(b)~An oven door blocked in round~0 opens fully in round~1 with simulator feedback; below, we compare the asset verification rates with and without the simulator in the loop.
(c)~Policy success rate on \aTasks held-out RoboCasa and PartNet-Mobility tasks improves with more generated training assets.
All policies use the same training budget, with 300 assets each for the Articraft and PartNet-Mobility baselines.
See \cref{tab:s:curvefull} for the full curve.}
\captionsetup{hypcap=true}
\label{fig:teaser}
\vspace{-0.6em}
\end{strip}

%% file: sec/0_abstract.tex
\begin{abstract}
Robots can learn manipulation in simulation, but
articulated assets suitable for robotic interaction
remain scarce.
We present \method, which generates simulation-ready
articulated assets through 3D coding.
A coding model writes each asset as a program, while
a physics simulator verifies its operability and
provides quantitative feedback for iterative refinement.
Removing the simulator from the generation loop reduces
the asset verification rate from \simoffGoodOn\% to
\simoffGoodOff\%.
Because each asset is a program with known parts and
joints, it also provides supervision for robot learning.
First, we train point-cloud manipulation policies
using simulator-labeled grasps and part motions.
As the asset library scales from 10 to 10,000 objects,
success rates increase from \kTen\% to \kTenThousand\%
on held-out RoboCasa fixtures and from \gTen\% to
\gTenThousand\% on PartNet-Mobility objects.
Under matched training budgets, policies trained on
our assets match or outperform those trained on existing asset
libraries and transfer zero-shot to a real robot.
Second, we use the program-defined articulation and
task regions to generate demonstrations with MimicGen
for fine-tuning the vision-language-action model
$\pi_{0.5}$.
Its success rate increases from \vlaOursTenEp\% to
\vlaOursMGEp\% as the number of generated assets per
task grows from 10 to 100.
Across both settings, scaling the number of
simulation-verified assets improves robot manipulation.
\end{abstract}

%% file: sec/1_intro.tex
\section{Introduction}
\label{sec:intro}

Scaling robot learning requires not only more demonstrations, but also
more diverse objects to interact with.
A robot may learn from thousands of demonstrations of opening the same
refrigerator, yet struggle with an unseen refrigerator whose geometry,
handle, and articulation differ from those encountered during training.
Simulation provides an opportunity to scale such interaction experience,
but object diversity remains constrained by the availability of
simulation-ready assets.
This is particularly challenging for articulated objects, such as doors,
drawers, lids, and knobs, which require not only realistic geometry but
also functional joints, collision geometry, and physical properties.
Existing sources, including curated libraries such as
PartNet-Mobility~\cite{xiang2020sapien} and artist-made environments such
as RoboCasa~\cite{nasiriany2024robocasa}, contain hundreds to a few
thousand objects, limiting the scale at which object diversity can be
studied in robot learning.

Generative approaches provide a promising alternative to manually
constructing these assets.
Recent efforts include procedural generation~\cite{joshi2025infinigensim},
reconstruction from visual observations~\cite{chen2024urdformer,mandi2025real2code},
and agentic systems that generate articulation or entire 3D assets as
executable programs~\cite{le2025articulateanything,zhou2026articraft}.
However, an object that looks like a refrigerator does not necessarily
work like one.
A visually plausible refrigerator may have a door that collides with
its frame or a handle that a robot cannot grasp.
Such failures can remain undetected in static renderings and geometric
checks, becoming apparent only when an end-effector physically
interacts with the asset.
We refer to this discrepancy between visual plausibility and physical
operability as the \emph{operability gap}
(\cref{sec:method:loop}).
Bridging this gap is essential if generated assets are to become a reliable foundation for training and evaluating robot manipulation policies.

We argue that code provides a natural representation for addressing
this challenge.
An articulated asset represented as a program is not only a description
of its appearance, but also an executable specification of its geometry,
kinematic structure, and physical properties.
Its explicit parameters allow a coding model to diagnose and revise
individual components, while its execution in a physics simulator allows
the resulting object to be tested through physical interaction.
Moreover, its programmatic structure provides access to part identities,
joint parameters, and task-relevant regions that can be used to construct
supervision for robot learning.
This representation allows us to formulate articulated asset generation
as an iterative process of writing, testing, and debugging 3D programs,
where a physics simulator provides execution feedback.

Building on this insight, we introduce \method, a framework for scaling
articulated assets through 3D coding with physics simulation in the
generation loop (\cref{fig:method}).
Given a text description, a coding model writes an executable program
that constructs the object's geometry in Blender and specifies its
articulation in URDF.
A physics simulator, MuJoCo~\cite{todorov2012mujoco}, then tests whether
the resulting asset is physically consistent and can be operated by a
simulated end-effector.
Rather than returning only a success or failure signal, the simulator
provides structured, quantitative diagnostics that allow the coding
model to identify and revise problematic components. A single simulator suffices in practice: when the same interactions are replayed in Isaac Sim~\cite{nvidia2025isaacsim}, \aTIsaacPassPass\% of the tasks that pass in MuJoCo also pass (\cref{sec:exp:assets}).
To prevent the coding model from passing physics tests through
unrealistic modifications, we introduce a structure guard that
rejects edits such as removing essential parts of an object.
A separate evaluator assesses the operability and structural
plausibility of the delivered assets independently of the generation
loop.

With the ability to generate interactive objects at scale, we ask:
\emph{How does robot manipulation performance scale with the number
of generated articulated objects?}
Unlike scaling demonstrations on a fixed set of objects, we focus on
scaling the object library itself.
We train a FlowBot3D-style~\cite{eisner2022flowbot3d} point-cloud
manipulation policy exclusively on generated assets, using articulation flow derived from joint kinematics and
grasp locations and poses obtained through simulated interactions
(\cref{sec:method:policy}).
By varying the number of training assets from 10 to 10,000 while keeping
the optimization budget fixed, we study how object-level data scaling
affects manipulation performance on held-out RoboCasa fixtures and
PartNet-Mobility objects (\cref{fig:teaser}c).
Beyond point-cloud policies, we use the same generated assets to
train vision-language-action (VLA) policies.
Specifically, MimicGen~\cite{mandlekar2023mimicgen} leverages
the program-defined joints and task regions to adapt human
demonstrations to generated objects for VLA fine-tuning
(\cref{sec:method:vla}).

Our experiments demonstrate that automatically generated articulated
assets can serve as a scalable resource for robot learning.
Specifically, our contributions are as follows.

\begin{itemize}[leftmargin=*,itemsep=1pt,topsep=2pt,parsep=0pt]

\item \textbf{Physics-in-the-loop 3D coding.}
We introduce \method, which generates articulated assets as code
with a physics simulator in the loop. Placing the simulator in the loop raises the asset verification rate from \simoffGoodOff\% to \simoffGoodOn\%.

\item \textbf{Object-level data scaling and quality.}
Scaling from 10 to 10,000 generated assets improves manipulation
performance under a fixed training budget. At equal asset counts, our assets match or outperform Articraft and
PartNet-Mobility on both held-out tests, and with 10,000 assets they
outperform every library source.

\item \textbf{Scalable learning for robot policies.}
Our assets provide supervision for point-cloud policies and
demonstrations for vision-language-action policies, improving
generalization to unseen objects and supporting zero-shot
sim-to-real transfer for point-cloud policies.

\end{itemize}

%% file: sec/2_related.tex
\section{Related Work}
\label{sec:related}

\paragraph{Articulated asset generation.}
Curated datasets annotate the parts and joints of modeled or scanned objects~\cite{mo2019partnet,xiang2020sapien,wang2019shape2motion,liu2022akb48,geng2023gapartnet}, and simulation frameworks ship artist-made articulated scenes~\cite{nasiriany2024robocasa,nasiriany2026robocasa365,jin2026artvip}.
They are accurate but limited in number and type.
Other methods recover articulated models from observations~\cite{chen2024urdformer,mandi2025real2code,le2025articulateanything,qiu2025articulateanymesh,zhang2026simart}, generate them with learned priors~\cite{lei2023nap,liu2024cage,liu2025singapo}, or synthesize them procedurally~\cite{lian2025infinitemobility,joshi2025infinigensim}.
Closest to us are agentic systems that write articulated assets as programs.
Articraft~\cite{zhou2026articraft} releases a library generated this way, and concurrent work scales procedural generation to hundreds of thousands of assets~\cite{lyu2026rfwa}.
Artisan~\cite{cai2026artisan}, also concurrent, adds MuJoCo feedback on collisions and gravity stability to the generation loop.
We add contact-level gripper tests and an evaluator independent of the generator.
We also run a controlled study of how a downstream policy scales with the number of assets (\cref{sec:exp:assets,sec:exp:scale}).

\paragraph{3D coding and physics feedback.}
Language models write 3D content as programs: Blender scripts~\cite{sun2025threedgpt,hu2024scenecraft,huang2024blenderalchemy,lu2025ll3m}, layout and environment specifications~\cite{feng2023layoutgpt,yang2024holodeck}, procedural generators~\cite{raistrick2023infinigen}, and parametric CAD~\cite{rukhovich2025cadrecode,khan2024text2cad,alrashedy2025cadcodeverify}.
Our harness builds on the executable 3D code and coding agents of 3DCodeVerse~\cite{gao2026threedcodeverse}.
Execution feedback repairs programs from test results~\cite{chen2024selfdebug} and refines reward code from training outcomes~\cite{ma2024eureka}.
Language models also write robot controllers~\cite{liang2023codeaspolicies} and generate simulation tasks and scenes for policy learning~\cite{wang2024gensim,wang2024robogen,katara2024gen2sim,hua2025gensim2}.
These pipelines judge whether the generated task or the learned policy succeeds, and prior 3D coding mostly judges appearance or geometry, often with a vision-language critic.
We instead test the asset itself in simulation: its joints move as declared, it stays stable under gravity, and a gripper can actuate it.
Failures return to the coding model as structured numeric feedback (\cref{sec:method}).
Optimizing against an automatic test invites reward hacking~\cite{skalse2022rewardhacking}; our structure guard rejects implausible edits, and we validate the evaluator with mutation testing~\cite{jia2011mutation}.

\paragraph{Data scaling for robot learning.}
Point-cloud policies for articulated objects predict per-point actionability~\cite{mo2021where2act}, articulation flow~\cite{eisner2022flowbot3d}, action sequences~\cite{xu2022umpnet}, or shared actionable parts~\cite{geng2023gapartnet}, and ArticuBot~\cite{wang2025articubot} transfers zero-shot to real robots.
These methods draw their training objects from the curated datasets above.
Scaling studies in robot learning vary demonstrations, environments, and objects~\cite{lin2025datascaling,openx2024,mandlekar2023mimicgen}.
A power law in the number of training objects has been observed~\cite{lin2025datascaling}, echoing scaling laws in language modeling~\cite{kaplan2020scaling,hestness2017scaling,hoffmann2022chinchilla}.
Vision-language-action (VLA) models such as $\pi_{0.5}$~\cite{intelligence2025pi05} are fine-tuned on demonstrations, and MimicGen~\cite{mandlekar2023mimicgen} adapts human demonstrations to new objects.
Unlike these studies, we scale the object library itself with generated articulated assets, and measure the effect on point-cloud and VLA policies.

%% file: sec/3_method.tex
\section{Method}
\label{sec:method}
\begin{figure*}[t]
  \centering
  \includegraphics[width=\textwidth]{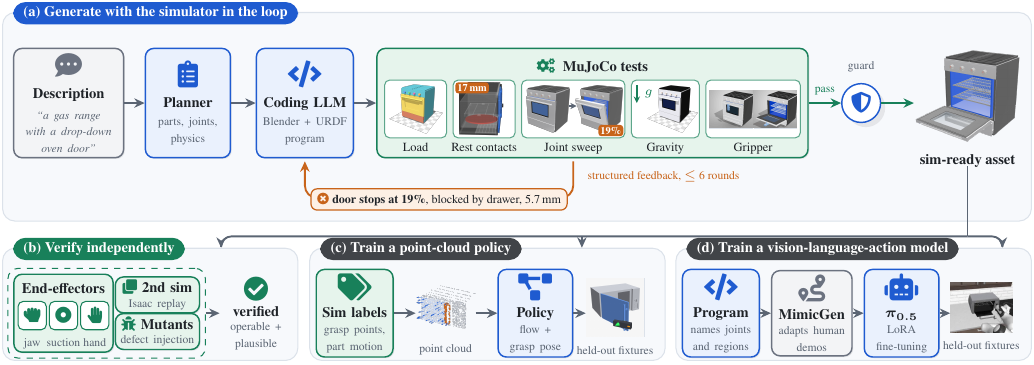}
    \caption{\textbf{\method writes articulated assets as code and revises them with feedback from physics tests.}
    (a)~A planner specifies parts, joints, and physical properties from a text description, and a coding model writes the asset as a Blender program and a URDF file.
    MuJoCo tests loading, interpenetration at rest, joint limits, gravity stability, and gripper operability.
    Failures return to the coding model as structured feedback for up to six rounds, while a structure guard rejects implausible edits.
    Assets passing all five tests are \emph{sim-ready}.
    (b)~An independent evaluator verifies task operability and structural plausibility, and is itself tested through a second simulator and defect injection.
    (c)~Simulator-labeled grasp points and part motions are used to train a point-cloud policy, evaluated on \kTasks held-out kitchen tasks and \gTasks general tasks.
    (d)~MimicGen uses program-defined joints and task regions to adapt RoboCasa's human demonstrations to generated assets.
    The vision-language-action model $\pi_{0.5}$ is fine-tuned on these demonstrations and evaluated on held-out RoboCasa fixtures.}
  \label{fig:method}
\end{figure*}

\method generates articulated assets as executable programs
from text descriptions, as illustrated in \cref{fig:method}.
Given a description, a planner specifies the object's parts,
joints, and physical properties. Based on these specifications,
a coding model writes the corresponding asset program.
A physics simulator evaluates the generated asset through
a series of physics-based tests and provides structured
feedback to the coding model for iterative refinement.
An independent evaluator assesses the operability and
structural plausibility of the delivered assets.
We use the generated assets for two forms of robot learning:
training point-cloud manipulation policies with simulator-derived
grasp and motion labels (\cref{sec:method:policy}), and fine-tuning
vision-language-action models with demonstrations generated through
MimicGen~\cite{mandlekar2023mimicgen} (\cref{sec:method:vla}).

\subsection{Assets as programs}
\label{sec:method:asset}

Each asset is represented as a Python program that constructs the geometry of its rigid parts in Blender, together with a URDF file that specifies its kinematic tree, including joint types, axes, origins, and motion limits.
In addition to geometry and articulation, the planner model declares physical properties, including part materials and masses, mounting conditions, joint springs, damping, and friction.
We execute the asset program to generate the part meshes, which are combined with the URDF file and the declared physical properties for export to MuJoCo~\cite{todorov2012mujoco}.
Collision geometries are constructed using convex hulls or convex decomposition, inertia is computed from the geometry and scaled to the declared mass, and joint properties are assigned according to the declared physical parameters.
Representing assets as code allows the coding model to directly adjust dimensions, clearances, and joint parameters based on simulation feedback.

\subsection{Planning}
\label{sec:method:plan}

Before the coding model writes any geometry, a planner LLM expands the text description into a structured plan.
The plan lists the parts, the physical properties, and the joints with their types, axes, and ranges.
It also includes checkable requirements taken from the description (\eg, ``the crisper drawers slide forward 0.35\,m'').
Both the coding model and the simulator refer to this plan.
This plan provides explicit criteria for evaluating whether the generated asset satisfies the intended kinematic and physical requirements.

\subsection{Simulation in the generation loop}
\label{sec:method:loop}

After every revision, we build, export, and test the asset.
We perform five simulation tests to check whether the generated asset is ready for robot manipulation:
1)~The model loads successfully in MuJoCo, with all parts correctly positioned according to the kinematic tree.
2)~No two parts interpenetrate at rest.
3)~A position-controlled actuator drives every joint to both of its limits with gravity off.
4)~The asset stays stable under gravity with no actuation.
5)~Simulated end-effectors can successfully actuate every articulated part.
We call a round \emph{sim-ready} when it passes all five tests.

In the fifth test, we fix the asset base and use a free-floating parallel-jaw gripper with the dimensions of a Franka Hand to perform manipulation under gravity.
For openable parts, the gripper grasps a handle or pinches a panel edge and follows a trajectory derived from the joint kinematics.
To close a part, the gripper pushes it.
Knobs are rotated and buttons are pressed.
An interaction succeeds if the joint completes at least 80\% of the commanded motion within the prescribed force and torque limits (100\,N; 3\,N$\cdot$m of torque for knobs).
We derive grasp candidates directly from the asset geometry.
We repeat the test with three additional end-effectors: a slim parallel-jaw gripper, a wide parallel-jaw gripper, and a suction cup.
To reduce dependence on any single end-effector, a task passes only if at least two of the four end-effectors succeed, including at least one parallel-jaw gripper (\cref{sec:s:gen}).

Beyond determining whether an asset passes these tests, the simulator provides quantitative feedback on each failure.
Each failure report lists the links involved, the penetration depth in millimeters, the joint position where motion stops, and the required force:
\begin{tcolorbox}[
    colback=black!5,
    colframe=black!5,
    boxrule=0pt,
    arc=2pt,
    left=4pt,
    right=4pt,
    top=3pt,
    bottom=3pt,
    boxsep=0pt,
    before skip=4pt,
    after skip=4pt
]
\small
\textbf{Example simulator feedback.}\\
Joint \texttt{range\_body\_to\_oven\_door} cannot be driven to its upper limit 1.571\,rad; it stops at 0.293\,rad (19\% of the way), blocked by \texttt{oven\_door} \vs \texttt{storage\_drawer} at 5.7\,mm.
\end{tcolorbox}
We return the report to the coding model along with a predefined repair suggestion specific to the failure type.
The coding model can also proactively call the simulator as a tool when writing code, including round~0.
Alongside the simulator tests, a vision-language judge scores each round against the description.
The loop runs for up to six refinement rounds or 180 minutes and stops early once a round passes every test and the judge.
We select the round with the highest judge score, prioritizing rounds that pass all simulator tests if their scores are within 0.1 of the highest score (\cref{sec:s:loopset}).

\paragraph{Structure guard.}
Optimizing assets against simulator tests can lead to structurally implausible modifications.
For example, the coding model may remove the glass from an oven door to access the rack or add an artificial handle to a safe door to facilitate grasping.
Such modifications can be difficult to detect from renderings but can be explicitly identified in the asset geometry.
We therefore deterministically extract changes in collision geometry between each refinement round and round~0.
A language model evaluates these changes against the original plan to identify structurally implausible modifications (\cref{sec:s:guard}).
A round is considered structurally implausible if any such modification is detected.

\subsection{Independent evaluation}
\label{sec:method:eval}

To decouple asset evaluation from iterative refinement, we introduce an independent evaluator with three properties.

First, the evaluator defines manipulation tasks independently of the generator.
For each delivered asset, an LLM specifies how each joint should be actuated and identifies dependencies between articulated parts (\eg, opening the oven door before sliding out the rack).

Second, the evaluator considers multiple interaction strategies, as failure with a particular end-effector does not necessarily imply that the asset is inoperable.
These strategies include opening obstructing parts first, pushing, and using different parallel-jaw grippers or a suction cup, all under the same physical limits (\cref{sec:s:eval}).
A task is considered operable if \emph{any} of these strategies succeeds.
We additionally evaluate the operability of the generated assets with a 16-DoF LEAP Hand~\cite{shaw2023leap}.

Third, we validate the evaluator through cross-simulator evaluation and defect injection.
We replay the recorded interaction trajectories in Isaac Sim~\cite{nvidia2025isaacsim} using Isaac Lab~\cite{nvidia2025isaaclab} to assess the consistency of evaluation results across simulators.
We also introduce known defects into delivered assets to assess the evaluator's ability to detect them.

An asset is \emph{operable} when the evaluator completes each of its tasks with at least one interaction strategy.
An asset is \emph{structurally plausible} when the structure guard identifies no implausible edits in its delivered round.
An asset is \emph{verified} when it is both operable and structurally plausible.
We report the verification rate of delivered assets.
Where noted, we also report the proportion of generation runs with at least one verified round.

\subsection{Robot learning on generated assets}
\label{sec:method:policy}

The programmatic representation of our assets provides access to joint kinematics and task-relevant regions for constructing training data for robot learning.
We investigate two settings: point-cloud manipulation policies and vision-language-action (VLA) models.

\paragraph{Point-cloud manipulation policies.}
We train an articulated-object manipulation policy on our generated assets and evaluate it on held-out objects.
The policy follows FlowBot3D~\cite{eisner2022flowbot3d} and uses a DGCNN~\cite{wang2019dgcnn} to process a single-view partial point cloud with a point prompt on the target part.
For each point, the network predicts the 3D articulation flow, a grasp score, and a grasp pose defined by an approach axis and a closing axis (\cref{sec:s:policy}).

For each asset and joint, we render partial point clouds from random viewpoints in front of the object, with the joint closed or opened to a random fraction of its range.
We derive articulation flow labels from the joint kinematics.
Grasp supervision is obtained by individually executing grasp candidates with a free-floating gripper in simulation.
Grasp labels identify points near grasps that successfully open the joint, and pose targets specify their approach and closing axes.

At test time, a scripted executor selects the top-scoring grasp candidates, approaches and grasps along the predicted axes, pulls compliantly, and re-grasps after a slip.
A trial succeeds when the normalized joint opening reaches 0.5.

\paragraph{Vision-language-action models.}
\label{sec:method:vla}
We generate manipulation demonstrations using MimicGen~\cite{mandlekar2023mimicgen}, which adapts recorded human demonstrations to new objects by transforming trajectory segments relative to the object parts they act on.
We convert our generated assets into RoboCasa~\cite{nasiriany2024robocasa} fixtures, naming their program-defined joints and regions according to the requirements of the task success checks (\cref{sec:s:vla}).
MimicGen then adapts RoboCasa's human demonstrations to each converted asset for VLA fine-tuning.

%% file: sec/4_experiments.tex
\section{Experiments}
\label{sec:exp}

We evaluate our generated assets in terms of both asset quality and downstream robot manipulation performance.
First, we test whether simulation feedback produces more verified assets and whether static geometry checks or a vision-language model judging renderings could replace simulation (\cref{sec:exp:assets}).
Then, we study how a point-cloud policy scales with the number of generated assets and compare our assets with existing libraries (\cref{sec:exp:scale,sec:exp:libraries}).
We repeat both analyses for a vision-language-action model (\cref{sec:exp:vla}).
Finally, we test zero-shot sim-to-real transfer on a real robot (\cref{sec:exp:real}).

\subsection{Setup}
\label{sec:exp:setup}

\paragraph{Generation.}
We generate two asset pools from text descriptions: a kitchen pool covering 80 kitchen product types (\cref{sec:s:misc}) and a general pool covering the product types in the general test below.
All descriptions are written from product-type names alone, never from test objects.
We generate the assets with coding agents, primarily Gemini~3.8 Flash~\cite{gdm2026gemini38flash} and Gemini~4 Argon~\cite{gdm2026gemini4argon}.\footnote{Models as served by the Gemini API between October and November 2026: \texttt{gemini-3.7-flash}~\cite{gdm2026gemini37flash}, \texttt{gemini-3.8-flash}, and \texttt{gemini-4-argon}. The models \texttt{gemini-4-hydrogen} and \texttt{gemini-4-carbon} code part of the general pool (\cref{sec:s:gen}). The loop's judge uses \texttt{gemini-4-argon}, and the evaluator judges structure with \texttt{gemini-3.1-pro-preview}~\cite{gdm2026gemini31pro}. The general pool and the controlled campaign in \cref{sec:exp:assets} use \texttt{gemini-3.8-flash} as the planner.}
The pipeline is not specific to a single model, and the kitchen pool combines three coding models (\cref{sec:s:gen}).
For all policy experiments, we use the delivered assets without filtering them based on the independent evaluator's verdicts.

\paragraph{Held-out tests.}
We evaluate our manipulation policies in simulation on two sets of held-out articulated objects.
The \emph{kitchen test} uses artist-created fixtures from RoboCasa~\cite{nasiriany2024robocasa}.
The \emph{general test} uses objects from non-kitchen categories of PartNet-Mobility~\cite{xiang2020sapien}, and no object in this test appears in any training set.
Each task requires the policy to open one revolute or prismatic joint of a single object.
A camera in front of the object captures the point cloud, with a point prompt specifying the target part.
We retain only tasks that an oracle executor completes by following the true joint motion, and we exclude joints that open under gravity alone.
This filtering leaves \kTasks kitchen tasks on \kFixtures fixtures and \gTasks general tasks on \gFixtures objects.
Of the general tasks, \gTableTasks open drawers or doors of tables (\cref{sec:s:policy}).
We train each policy with three seeds unless otherwise noted, and confidence intervals are 95\% bootstrap intervals over fixtures.

\paragraph{Train and test separation.}
During asset generation, no RoboCasa models, images, meshes, or instance names are provided to the LLMs.
Of the \aTTestModels fixtures in the RoboCasa test split, only \aTTestPoolNearStrict have a geometric near-duplicate among our \aTPoolN generated assets.
By comparison, \aTTestNativeNear have a geometric near-duplicate among the RoboCasa fixtures outside the test split (\cref{sec:s:sep}).

\paragraph{Training.}
We train every policy in \cref{sec:exp:scale,sec:exp:libraries} for the same 156,300 gradient steps, so a larger asset set does not receive more optimization (\cref{sec:s:policy}).

\paragraph{Baselines.}
We compare against two existing libraries: Articraft~\cite{zhou2026articraft} and PartNet-Mobility~\cite{xiang2020sapien}.
From each library, we draw 300 assets across its categories and 300 from the categories matching our kitchen product types (\articraftKitchenCats categories in Articraft and \pnKitchenCats in PartNet-Mobility).
For the general test, we also draw 300 Articraft records of the test product types, and we separately train on all \gArtAllRecords Articraft records of these types (\cref{sec:s:libraries}).
All \ydNativeDrawn RoboCasa fixtures outside the kitchen test serve as an in-distribution reference.

\subsection{Asset quality with simulation feedback}
\label{sec:exp:assets}

\input{figures/tab_quality}

We first evaluate asset quality on a controlled set of 1,000 kitchen descriptions.
In each run, round~0 is the first coding session, and each subsequent round passes the structured report from the previous round to a new session.
Because the coding model can already call the simulator checks as a tool in the first session, round~0 is not a baseline without simulation.

To test whether the simulator makes these assets operable, we disable it on \simoffN randomly drawn descriptions.
In this simulator-off arm, Gemini~4 Argon writes the assets again without the simulator tool, the physics rules, the simulator reports, or the structure guard.
The planner, the judges, the time budget, and the evaluator remain unchanged (\cref{tab:quality}a).
On the same descriptions, \simoffGoodOff\% of the delivered assets are verified without the simulator, \vs \simoffGoodOn\% with it (\simoffGoodGain points lower, 95\% CI [\simoffGoodGainLo, \simoffGoodGainHi]).
The drop is not limited to structural plausibility: \simoffUsableOff\% of the delivered assets are operable, \vs \simoffUsableOn\% with the simulator (\simoffUsableGain points lower, [\simoffUsableGainLo, \simoffUsableGainHi]).
Without the simulator in the loop, further revision degrades the assets: the delivered round is verified less often than round~0 (\simoffGoodOff\% \vs \simoffRZeroOff\%).
\Cref{sec:s:simoff} provides the full breakdown, including cost.

This asset-level gain carries over to the policy.
We train the policy from \cref{sec:method:policy} on all assets delivered by each arm for these descriptions, whether verified or not.
Both arms yield training data from nearly the same number of assets.
On the kitchen test, the policy reaches \sRPtOn\% with simulator-on assets and \sRPtOff\% with simulator-off assets (\sRPtDiff points, 95\% CI [\sRPtDiffLo, \sRPtDiffHi]; \cref{sec:s:p3}).
The lower bound of this interval lies just above zero.

Each feedback component contributes.
We test three changes individually: replacing the quantitative reports with a pass/fail bit, removing the end-effector test, and removing the structure guard.
The verified share drops by \sBfDropMin to \sBfDropMax points in each case, and every confidence interval lies below zero.
Each change affects a different property of the asset (\cref{sec:s:b5}).

The generation loop is not tied to a single coding model.
On the same 1,000 kitchen descriptions, \sameDelGoodGFour\% of delivered assets are verified for Gemini~4 Argon, and \sameDelGoodFlashEight\% for Gemini~3.8 Flash.
For both models, feedback between rounds increases the share of runs that reach a verified round (\cref{tab:s:loop}).
We also evaluate four Gemini~4 coding models~\cite{gdm2026gemini4argon,gdm2026gemini4carbon,gdm2026gemini4hydrogen,gdm2026gemini4neon} on the \simoffN descriptions from the simulator-off test.
With the simulator, \sCodMin\% to \sCodMax\% of their delivered assets are verified, compared with \simoffGoodOff\% for Argon without the simulator (\cref{tab:s:coders}).

We further evaluate the generated assets with a dexterous hand and a second physics simulator.
A LEAP Hand, never used during generation, completes \eeLeapGFour\% of the tasks for the Gemini~4 Argon assets (\cref{sec:s:ee}).
Across \aTIsaacAssets generated assets from general product categories, \aTIsaacPassPass\% of the \aTIsaacPassN tasks that pass in MuJoCo also pass in Isaac Sim~\cite{nvidia2025isaacsim} (\cref{tab:s:isaac}).

\begin{figure}[t]
  \centering
  \includegraphics[width=\linewidth]{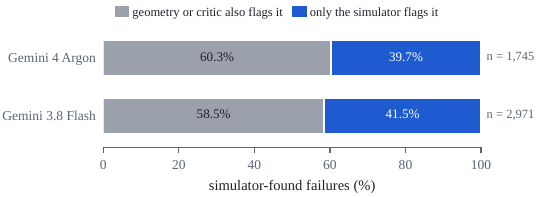}
  \caption{\textbf{Static checks miss \gatesOnlySim\% of the failures
identified by physics simulation.}
Among the failures detected by MuJoCo ($n$ at right), we report
the proportion also detected by static geometry checks or a
vision-language critic (Gemini~4 Argon on renderings) (gray),
and the proportion detected only by simulation (blue).}
  \label{fig:gates}
\end{figure}

We compare the simulator with two physics-free checks: the harness's static geometry gates and Gemini~4 Argon evaluating asset renderings (\cref{sec:s:gates}).
Across round~0 and the delivered round on these 1,000 descriptions, the simulator identifies \gatesFail failing tasks.
Of these tasks, \gatesOnlySim\% are flagged by neither check (95\% CI [\gatesOnlySimLo, \gatesOnlySimHi]; \cref{fig:gates}).
Both checks also flag tasks that the simulator completes.
Renderings and static geometry thus cannot replace contact-level tests.

Defect injection shows that our verifier also detects known defects.
Specifically, we collapse a joint's range, rotate its axis by 90$^\circ$, make the moving part 40 times heavier, or place a 5\,mm obstacle in its path.
The full verifier, which combines the simulator tests, the comparison with the plan, the structure guard, and a check for floating parts, flags each of these defects on all \mutN assets (\cref{sec:s:mutation}).
We separately check overlaps between a moving part and the part connected to it by a joint, which MuJoCo does not treat as collisions.
These overlaps change the verified rates by at most \mcDropMax points (\cref{sec:s:motioncoll}).

\begin{figure}[t]
  \centering
  \includegraphics[width=\linewidth]{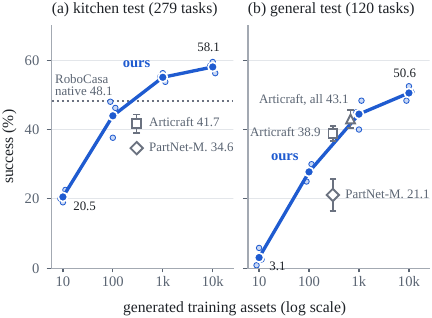}
  \caption{\textbf{Success keeps improving with more generated assets on both held-out tests.}
  Success of the policy trained only on generated assets \vs their number (log x-axis); every policy is trained for the same 156,300 steps.
  Full results across all asset counts and random seeds are provided in \cref{tab:s:curvefull}.
  (a)~Kitchen test, \kTasks tasks on held-out RoboCasa fixtures; Articraft and PartNet-Mobility: 300 assets from each library's kitchen categories; dotted line: trained on RoboCasa's own fixtures outside the test.
  (b)~General test, \gTasks tasks on held-out PartNet-Mobility objects; Articraft: 300 records of the test's product types, and all \gArtAllUsable usable ones (``all''); PartNet-Mobility: 300 assets.
  Large markers: mean over seeds; small: each seed; bars: s.d.\ over seeds.}
  \label{fig:scaling}
\end{figure}

\begin{figure*}[t]
  \centering
  \includegraphics[width=\textwidth]{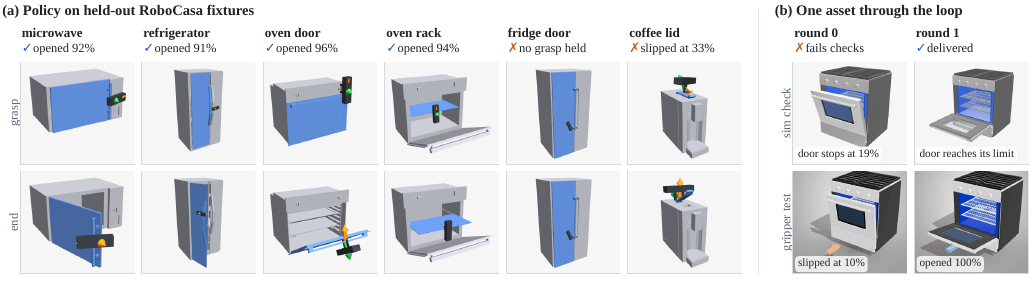}
  \caption{\textbf{The policy can manipulate held-out fixtures, and simulator feedback can repair an asset in one round.}
  (a)~Held-out RoboCasa fixtures at the grasp (top) and the end (bottom), with the share of the joint range opened; the right two are failures.
  (b)~Round~0 fails both checks (door blocked at 19\%, gripper slips); round~1 passes.}
  \label{fig:qualitative}
\end{figure*}

\subsection{Scaling with the number of assets}
\label{sec:exp:scale}

Next, we train the policy on 10 to 10,000 generated assets for the same number of steps and evaluate it on both held-out sets.
We show 10, 100, 1,000, and 10,000 assets in \cref{fig:scaling} and list every size and seed in \cref{tab:s:curvefull}.

On the kitchen test, success rises from \kTen\% with 10 assets to \kTenThousand\% with 10,000 assets.
Up to 300 assets, each increase in asset count yields a significant gain.
Beyond 300 assets, the gains are smaller and not monotone (\cref{sec:s:curve}).
Over the whole upper range, success with 10,000 assets exceeds that with 300 by \kDTenKThreeHundred points ([\kDTenKThreeHundredLo, \kDTenKThreeHundredHi]).
We show rollouts in \cref{fig:qualitative}a.

On the general test, success rises from \gTen\% with 10 assets to \gTenThousand\% with 10,000 assets.
Up to 300 assets, both increases are significant.
Each further increase adds a few points, but none is significant alone on \gTasks tasks.
Combined, these increases are significant: success with 10,000 assets exceeds that with 300 by \gDTenKThreeHundred points ([\gDTenKThreeHundredLo, \gDTenKThreeHundredHi]).

Pooled across the \aTasks tasks of both tests (\cref{fig:teaser}c), success increases from \aTen\% with 10 assets to \aTenThousand\% with 10,000 assets (\aDTenThousandTen points, 95\% CI [\aDTenThousandTenLo, \aDTenThousandTenHi]).
For this pooled result, we evaluate each test with its own policy and weight each task equally.

Thus, on both tests, success rises with every tenfold increase in the number of generated assets.
The largest gains occur below 300 assets.

Most of the gain comes from grasping (\cref{tab:s:fail}).
On the kitchen test, the share of trials in which no proposed grasp holds decreases from \sRNoGraspTen\% with 10 assets to \sRNoGraspTenK\% with 10,000 assets.
On the general test, this share decreases from \sRGNoGraspTen\% to \sRGNoGraspTenK\%.

\subsection{Comparison with existing libraries}
\label{sec:exp:libraries}

\input{figures/tab_libraries}

We compare the asset sources in \cref{tab:libraries} using 300 assets each under the same training budget.
On the kitchen test, our kitchen-targeted assets outperform the kitchen draws from Articraft and PartNet-Mobility by \kDArtKitchen and \kDPnKitchen points, respectively.
They perform on par (\kDNative points, [\kDNativeLo, \kDNativeHi]) with RoboCasa's own non-test fixtures, which come from the test distribution.
Our 10,000 assets outperform these fixtures by \kDTenKNative points ([\kDTenKNativeLo, \kDTenKNativeHi]).

On the general test at equal asset count, our assets match Articraft's records of the same product types and outperform PartNet-Mobility.
However, the sources differ in the scale each reaches: Articraft contains \gArtAllRecords records of these types, of which \gArtAllUsable are usable.
A policy trained on our 10,000 assets outperforms one trained on all of these usable records by \gDTenThousandArtAll points ([\gDTenThousandArtAllLo, \gDTenThousandArtAllHi]).

Compared with our assets, fewer library assets yield training data (\cref{tab:libraries}).
Some lack a door or drawer to open, and others fail physically, with joints that fall open under gravity or do not open under any grasp.
With the simulator in our generation loop, only \sLOursLost of the \sLOursDrawnAll assets in our three kitchen draws yield no training data (\cref{sec:s:libraries}).

This advantage depends on generating assets for the target domain.
An untargeted set of our assets falls below Articraft's all-category draw on both tests.
Targeted generation adds \kDGeneric points on the kitchen test and \gDThreeHundredGeneric points on the general test.
Filtering an existing library to the target domain does not close this gap: the kitchen draws above still trail our assets.
In addition, the kitchen categories of Articraft and PartNet-Mobility contain only \articraftKitchenRecords and \pnKitchenModels assets, respectively, while our pipeline delivered 10,000 assets (\cref{sec:s:libraries}).

\subsection{Fine-tuning a vision-language-action model}
\label{sec:exp:vla}

We fine-tune $\pi_{0.5}$~\cite{intelligence2025pi05} with LoRA on RoboCasa365~\cite{nasiriany2026robocasa365}.
The evaluation covers \vlaTasks tasks, including opening a toaster-oven door, sliding out a dishwasher rack, and turning a sink spout.
We test on \vlaTestAssets artist-made fixtures held out from training, running \vlaEpisodes rollouts per fixture in one fixed kitchen.
To build three nested training sets, we generate 10, 30, or 100 assets per task from text descriptions of the corresponding product type.
An asset qualifies and is included in the training set if at least one of its first \sVlaQual MimicGen attempts succeeds.
For comparison, we apply the same conversion and qualification to Articraft~\cite{zhou2026articraft} and build two training sets: up to 10 qualified assets per task, and all qualified assets.
We scale the number of training steps with the size of the training data (equal passes; \cref{sec:s:vla}).
\begin{figure}[t]
\centering
\includegraphics[width=\linewidth]{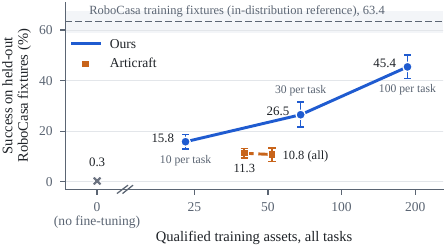}
\caption{\textbf{Scaling generated assets improves VLA
($\pi_{0.5}$).}
Success rate on \vlaTestAssets held-out RoboCasa fixtures,
averaged over \vlaTasks tasks, versus the number of qualified
training assets.
Ours: 10, 30, or 100 generated assets per task;
Articraft: up to 10 qualified assets per task, or all.
The number of fine-tuning steps scales with the size of the training data.
Error bars indicate 95\% CIs over test fixtures.}
\label{fig:vla}
\end{figure}

Without fine-tuning, $\pi_{0.5}$ succeeds in \vlaZeroShot\% of trials (\cref{fig:vla}).
Fine-tuned only on demonstrations with our generated assets, it succeeds in \vlaOursTenEp\% of trials with 10 generated assets per task, \vlaOursThirty\% with 30, and \vlaOursMGEp\% with 100.
Scaling from 10 to 30 assets per task raises success by \vlaDEpThirtyTen points (paired 95\% CI [\vlaDEpThirtyTenLo, \vlaDEpThirtyTenHi]).
Scaling from 30 to 100 adds \vlaDEpHundredThirty points (paired 95\% CI [\vlaDEpHundredThirtyLo, \vlaDEpHundredThirtyHi]).
When we train every policy for the same number of steps, success also rises with the number of assets, from \vlaOursTen\% to \vlaOursMG\% (\cref{sec:s:vla:budget}).
Compared with the Articraft set, our 10 generated assets per task yield fewer qualified assets (\vlaAssetsTen versus \vlaArtTenAssets) but higher success (\vlaOursTenEp\% versus \vlaArtTen\%).
The paired difference is \vlaDArtTen points (95\% CI [\vlaDArtTenLo, \vlaDArtTenHi]).
With all \vlaArtAllAssets qualified Articraft assets, $\pi_{0.5}$ succeeds in \vlaArtAll\% of trials.
This rate is lower than the \vlaOursThirty\% achieved with our 30 generated assets per task (\vlaAssetsThirty qualified; paired difference \vlaDArtAllThirty points, 95\% CI [\vlaDArtAllThirtyLo, \vlaDArtAllThirtyHi]).
Across the \vlaArtTenTasks tasks covered by the Articraft set, our mean success is also higher in both comparisons (\cref{sec:s:vla}).
A policy trained on RoboCasa's own training fixtures reaches \vlaNative\%.
Because these fixtures come from the test distribution, this arm serves as an in-distribution reference rather than a baseline.
Each arm consists of a single training run, and the confidence intervals do not include run-to-run variation.

\subsection{Zero-shot sim-to-real transfer}
\label{sec:exp:real}

\begin{figure}[t]
  \centering
  \begin{minipage}[c]{0.6\linewidth}
    \includegraphics[width=\linewidth]{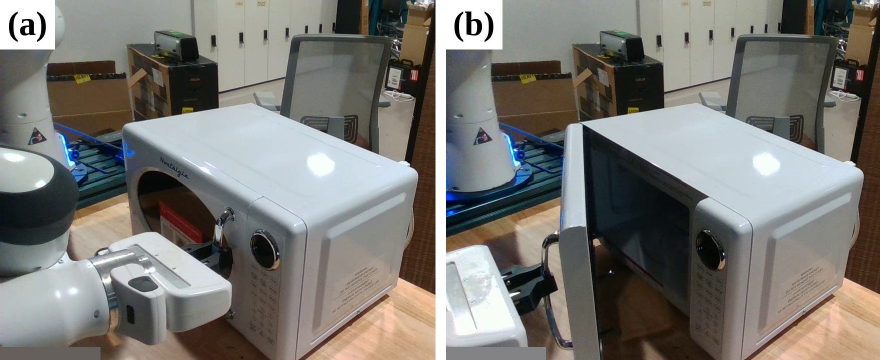}
  \end{minipage}\hfill
  \begin{minipage}[c]{0.38\linewidth}
    \centering\scriptsize\setlength{\tabcolsep}{2pt}
    \begin{tabular}{@{}lr@{}}
      \toprule
      training assets & opened \\
      \midrule
      ours, 3,000 & \textbf{\realBlindOursBig}/\realBlindN \\
      ours, 300 & \realBlindOursSmall/\realBlindN \\
      Articraft, kitchen & \realBlindArtKitchen/\realBlindN \\
      Articraft, all & \realBlindArt/\realBlindN \\
      PartNet-Mobility & \realBlindPn/\realBlindN \\
      \bottomrule
    \end{tabular}
  \end{minipage}
  \caption{\textbf{Policies trained on our generated assets achieve
better zero-shot sim-to-real transfer.}
(a)~Grasping the microwave door handle;
(b)~opening the door.
Right: successful trials out of \realBlindN interleaved trials
per policy in a blinded evaluation
(300 training assets unless otherwise noted).}
  \label{fig:real}
\end{figure}

We compare five policies in a blinded zero-shot evaluation on a real microwave (\cref{fig:real}).
They differ only in their training assets: 3,000 of ours, 300 of ours, Articraft's two draws, and PartNet-Mobility.
Each policy is a lighter network trained with simulated depth-camera noise.
Given one RealSense D435 view and an operator click, a Franka arm grasps once and pulls.
The protocol was fixed before the first trial, the operator received the checkpoints under neutral labels, and the trials of the five policies were interleaved (\cref{sec:s:real,sec:s:realblind}).
Policies trained on our assets open the door most often, and the 3,000-asset policy opens it in \realBlindOursBig of \realBlindN trials (\cref{fig:real}, right).
At equal size, our assets outperform all-category Articraft and PartNet-Mobility, whose policies never open the door ($p = \realBlindP$).
Instead, they send the hand down onto the top of the microwave in every trial (\cref{tab:s:blindfail}).

%% file: figures/tab_quality.tex
\begin{table}[t]
\centering
\footnotesize
\renewcommand{\arraystretch}{1.18}
\setlength{\tabcolsep}{3.6pt}
\newcommand{\up}[1]{\,{\color{gain}\scriptsize$\uparrow$#1}}
\begin{tabular}{@{}lccccc@{}}
\bandrow{6}{\faCode\enspace(a) Simulator in the loop, same \simoffN descriptions}
\rowcolor{headrow} & \multicolumn{3}{c}{verified (\%)} & \multicolumn{2}{c}{delivered (\%)} \\[-1pt]
\rowcolor{headrow} simulator & round 0 & best & delivered & operable & plausible \\
\midrule
off & \simoffRZeroOff & \simoffAnyOff\up{\simoffLoopGainOff} & \simoffGoodOff & \simoffUsableOff & \simoffRealOff \\
\rowcolor{oursrow} on (ours) & \textbf{\simoffRZeroOn} & \textbf{\simoffAnyOn}\up{\simoffLoopGainOn} & \textbf{\simoffGoodOn} & \textbf{\simoffUsableOn} & \textbf{\simoffRealOn} \\
\midrule
\rowcolor{stripe} on $-$ off & +\simoffRZeroGain & +\simoffAnyGain & +\simoffGoodGain & +\simoffUsableGain & +\simoffRealGain \\
\rowcolor{stripe} & {\tiny[\simoffRZeroGainLo, \simoffRZeroGainHi]} & {\tiny[\simoffAnyGainLo, \simoffAnyGainHi]} & {\tiny[\simoffGoodGainLo, \simoffGoodGainHi]} & {\tiny[\simoffUsableGainLo, \simoffUsableGainHi]} & {\tiny[\simoffRealGainLo, \simoffRealGainHi]} \\
\bottomrule
\end{tabular}

\vspace{6pt}
\setlength{\tabcolsep}{3.2pt}
\begin{tabular}{@{}c@{\hspace{5pt}}llll@{}}
\bandrow{5}{\faBug\enspace(b) Defect injection on passing assets: flagged (\%)}
\rowcolor{headrow} & change & \multicolumn{1}{c}{full verifier} & \multicolumn{1}{c}{w/o plan} & plan adds \\
\midrule
\cellcolor{grpdef} & joint range cut to 0.2\%        & \dbar{mutRange}       & \dbar[barbase]{mutRangeNoPlan}       & \plangain{mutRangePlanGain} \\
\cellcolor{grpdef} & joint axis turned 90$^\circ$    & \dbar{mutAxis}        & \dbar[barbase]{mutAxisNoPlan}        & \plangain{mutAxisPlanGain} \\
\cellcolor{grpdef} & moving part 40$\times$ heavier  & \dbar{mutHeavy}       & \dbar[barbase]{mutHeavyNoPlan}       & \plangain{mutHeavyPlanGain} \\
\cellcolor{grpdef} & 5\,mm obstacle in the path      & \dbar{mutBlocked}     & \dbar[barbase]{mutBlockedNoPlan}     & \plangain{mutBlockedPlanGain} \\
\cellcolor{grpdef} & seized joint (friction)         & \dbar{mutJam}         & \dbar[barbase]{mutJamNoPlan}         & \plangain{mutJamPlanGain} \\
\cellcolor{grpdef} & part 5\,cm off its parent       & \dbar{mutDetached}    & \dbar[barbase]{mutDetachedNoPlan}    & \plangain{mutDetachedPlanGain} \\
\cellcolor{grpdef} & grasped piece removed           & \dbar{mutGripRemoved} & \dbar[barbase]{mutGripRemovedNoPlan} & \plangain{mutGripRemovedPlanGain} \\
\cellcolor{grpdef}\multirow{-8}{*}{\rotatebox{90}{\scriptsize\bfseries\color{headdark}defects $\uparrow$}}
                   & fused into one convex hull      & \dbar{mutFused}       & \dbar[barbase]{mutFusedNoPlan}       & \plangain{mutFusedPlanGain} \\
\midrule
\cellcolor{grpctl} & exact copy (test--retest)       & \dbar{mutIdentity}    & \dbar[barbase]{mutIdentityNoPlan}    & \plangain{mutIdentityPlanGain} \\
\cellcolor{grpctl}\multirow{-2}{*}{\rotatebox{90}{\tiny\bfseries\color{black!60}benign}}
                   & moving part 1.3$\times$ heavier & \dbar{mutMassSmall}   & \dbar[barbase]{mutMassSmallNoPlan}   & \plangain{mutMassSmallPlanGain} \\
\bottomrule
\end{tabular}
\caption{\textbf{Physics feedback improves asset verification,
and defect injection validates the evaluator.}
(a)~We generate assets from the same \simoffN kitchen descriptions
with (on) and without (off) physics feedback, keeping the coding
model, planner, judges, time budget, and evaluator fixed.
The off setting removes the simulator tool, physics rules,
diagnostic reports, and structure guard.
\emph{Verified} assets are both operable (each task is completed
by at least one end-effector) and structurally plausible
(no edits rejected by the structure guard).
\emph{Round 0}, \emph{best}, and \emph{delivered} denote the
initial coding session, verification in any round, and the
final selected round, respectively.
Green numbers indicate gains over round~0.
The bottom row reports percentage-point differences with
95\% CIs.
(b)~We inject individual defects into \mutN verified assets
to evaluate defect detection.
\emph{W/o plan} removes comparison with the generation plan.
Higher detection rates are desirable for defects ($\uparrow$)
and lower rates for benign modifications ($\downarrow$).}
\label{tab:quality}
\end{table}

%% file: figures/tab_libraries.tex
\begin{table}[t]
\centering
\footnotesize
\renewcommand{\arraystretch}{1.14}
\setlength{\tabcolsep}{2.2pt}
\newcommand{\pmsd}[1]{\,{\color{black!55}\scriptsize$\pm$#1}}
\begin{tabular}{@{}lccc@{}}
\bandrow{4}{\faCubes\enspace Success on held-out objects (\%)}
\rowcolor{headrow} training source & usable & kitchen test & general test \\
\midrule
PartNet-Mobility, all categories & \ydPartnetUsable & \kPnAll\pmsd{\kSdPnAll} & \gPartnet\pmsd{\gSdPartnet} \\
\quad kitchen categories & \ydPnKitchenUsable & \kPnKitchen\pmsd{\kSdPnKitchen} & -- \\
Articraft, all categories & \ydArticraftUsable & \kArtAll\pmsd{\kSdArtAll} & \gArtAllCat\pmsd{\gSdArtAllCat} \\
\quad kitchen categories & \ydArtKitchenUsable & \kArtKitchen\pmsd{\kSdArtKitchen} & -- \\
\quad general-test types & \gUsableArtTest & -- & \gArtTest\pmsd{\gSdArtTest} \\
\quad general-test types, all \gArtAllRecords & \gArtAllUsable & -- & \gArtAll\pmsd{\gSdArtAll} \\
ours, untargeted & \ydGenericUsable & \kGeneric\pmsd{\kSdGeneric} & \gGeneric\pmsd{\gSdGeneric} \\
\rowcolor{oursrow} \textcolor{barours}{\faStar}\,\textbf{ours, kitchen-targeted} & \ydOursUsableMin--\ydOursUsableMax & \textbf{\kThreeHundred}\pmsd{\kSdThreeHundred} & \gKitchenThreeHundred\pmsd{\gSdKitchenThreeHundred} \\
\rowcolor{oursrow} \textcolor{barours}{\faStar}\,\textbf{ours, general-test types} & \gUsableThreeHundred & -- & \textbf{\gThreeHundred}\pmsd{\gSdThreeHundred} \\
\midrule
{\color{black!55}\emph{RoboCasa native, all \ydNativeDrawn}} & {\color{black!55}\ydNativeUsable} & {\color{black!55}\kNative\pmsd{\kSdNative}} & {\color{black!55}--} \\
\midrule
\rowcolor{stripe} ours $-$ Articraft, same categories & & {\color{gain}\bfseries\kDArtKitchen} & \gDThreeHundredArtTest \\
\rowcolor{stripe} & & {\scriptsize[\kDArtKitchenLo, \kDArtKitchenHi]} & {\scriptsize[\gDThreeHundredArtTestLo, \gDThreeHundredArtTestHi]} \\
\rowcolor{stripe} ours $-$ PartNet-Mobility & & {\color{gain}\bfseries\kDPnKitchen} & {\color{gain}\bfseries\gDThreeHundredPartnet} \\
\rowcolor{stripe} & & {\scriptsize[\kDPnKitchenLo, \kDPnKitchenHi]} & {\scriptsize[\gDThreeHundredPartnetLo, \gDThreeHundredPartnetHi]} \\
\bottomrule
\end{tabular}
\caption{\textbf{Policies trained on our generated assets achieve
comparable or better performance than those trained on existing
asset libraries.}
Unless otherwise specified, each source provides 300 assets,
and each policy is trained for 156,300 steps.
Results are reported as mean $\pm$ s.d.\ across three seeds.
The kitchen and general tests consist of \kTasks held-out
RoboCasa tasks and \gTasks held-out PartNet-Mobility tasks,
respectively (\cref{sec:exp:setup}).
\emph{Usable}: assets from which training data can be generated.
The bottom rows report performance differences between our
targeted assets and existing assets from matching categories,
except for PartNet-Mobility on the general test, where assets
are sampled across all categories excluding test objects.
Differences are reported in percentage points with 95\% CIs
over fixtures.
RoboCasa native uses non-test RoboCasa fixtures as an
in-distribution reference.}
\label{tab:libraries}
\end{table}

%% file: sec/5_conclusion.tex
\section{Limitations and Conclusion}
\label{sec:conclusion}

\paragraph{Limitations.}
Our robot-learning evaluation is limited in scope.
The point-cloud policy opens one joint given a point prompt, on RoboCasa kitchen fixtures and PartNet-Mobility objects, and we score only tasks that an oracle executor can complete.
The evidence for scaling is strongest below 300 assets.
The real-robot test uses one appliance, and each vision-language-action arm is a single training run that relies on RoboCasa's human demonstrations through MimicGen.
For asset verification, a language model judges structural plausibility from the listed changes in collision geometry, and we do not compare the generated assets with existing products.
Finally, the gripper in the verification loop has no arm, so the loop does not test reachability or collisions between an arm and the scene, and joint friction, springs, and latches are declared rather than measured.

\paragraph{Conclusion.}
We introduce \method, a framework for generating articulated assets as code with a physics simulator in the loop.
Simulation feedback improves the asset verification rate from \simoffGoodOff\% to \simoffGoodOn\%. Representing assets as code allows us to generate both per-point supervision and manipulation demonstrations for robot learning.
Scaling generated assets improves the success rates of both point-cloud manipulation policies (from \kTen\% to \kTenThousand\% on RoboCasa and from \gTen\% to \gTenThousand\% on PartNet-Mobility, with 10 to 10,000 assets) and vision-language-action models (from \vlaOursTenEp\% to \vlaOursMGEp\% on RoboCasa, with 10 to 100 assets per task).
Policies trained on our assets match or outperform those trained on existing asset libraries at equal asset counts, with point-cloud policies further demonstrating zero-shot sim-to-real transfer.
Our findings highlight object-level data scaling as a promising direction for robot learning through generative simulation.

%% file: sec/6_llm_statement.tex
\section*{LLM Usage Statement}
Large language models are components of the method studied in this paper: they plan the assets, write the asset programs, and judge the results (\cref{sec:method}).
We list the models and their roles in \cref{sec:exp:setup}.
Beyond the method, we used LLM coding agents to write and run much of the experiment, analysis, and data-generation code under our direction.
We used LLM tools to draft and edit text, related-work summaries, and figures, which we reviewed and revised.
We also obtained reviewer-style feedback on the manuscript from LLMs.
The research questions, claims, and conclusions are our own.
All results were produced by the code described in the paper, and every number in the text is generated from the experiment logs.
We take full responsibility for all content.

%% file: supp/body.tex
This supplementary material provides supporting details for the main text.
\cref{sec:s:gen} describes the generation pipeline, \cref{sec:s:eval} the independent evaluator, and \cref{sec:s:policy} the policy and the test sets.
\cref{sec:s:vla} covers fine-tuning a vision-language-action model with MimicGen demonstrations on our assets, and \cref{sec:s:sep} explains how the training assets relate to the test fixtures.
\cref{sec:s:results} reports additional results, including the comparison with existing libraries (\cref{sec:s:libraries}), the real-robot experiment (\cref{sec:s:real}), and the blind comparison of training assets on the robot (\cref{sec:s:realblind}).
\cref{sec:s:qual} presents qualitative examples, \cref{sec:s:video} describes the videos on the project page, and \cref{sec:s:misc} covers the product types, compute, and release.
As in the main text, every number in this document is read by a script from the result files or the code.

\section{Generation pipeline}
\label{sec:s:gen}

\subsection{Descriptions}
The \sPrompts kitchen descriptions cover \sProducts product types in \sCategories categories (\cref{sec:s:misc}).
In the kitchen pool, we assign each description to one of three coding models by hashing its identifier, so the kitchen results do not come from a single model.
In the general pool, Gemini~4 Argon codes most of the delivered assets (7,602 of 9,849).
Gemini~4 Hydrogen~\cite{gdm2026gemini4hydrogen} codes 1,529, and Gemini~4 Carbon~\cite{gdm2026gemini4carbon} codes the remaining 718.
Each description comes with a few checkable requirements, which the planner turns into acceptance items in the plan.
An example:
\begin{quote}\small
\emph{A standard white top-freezer refrigerator with right-hinged doors and two bottom crisper drawers inside.}\\[2pt]
Requirements: Cabinet roughly 0.76m W x 0.78m D x 1.68m H with top freezer compartment and bottom fridge compartment / Top freezer door and bottom fridge door both right-hinged, opening 130 degrees / Two side-by-side lower crisper drawers inside the fridge compartment sliding forward 0.35m / Fridge door must open at least 95 degrees so interior door bins clear the pull-out crisper drawers.
\end{quote}

\subsection{Plan and physical declaration}
The plan is a typed record.
Each \emph{part} specifies a name, a role, a shape description, an axis-aligned box, a material, and the part it attaches to.
It also records a symmetry, a number of instances, and optional sub-parts with their own boxes.
Each \emph{joint} specifies a type (revolute, prismatic, continuous, or fixed), parent and child parts, a unit axis, and a pivot point.
It also includes lower and upper limits, a rest value, a one-line description of what the motion does, and an optional mimic relation.
Finally, the plan lists acceptance items taken from the description.

A second planner call declares the physical properties that geometry does not determine.
For each part, this call specifies a mass and a construction (solid, hollow shell, panel, frame, or wire).
For each joint, it specifies a spring (a counterbalance that holds the part where it is placed, a return spring, or none) and, only for a stiff joint, damping and dry friction.
It also records how a person operates the joint (pull, push, lift, twist, or press), what the hand holds, and which joints must be opened first.
For the object as a whole, it specifies a mounting (floor, wall, counter, or free) and a total mass.

The simulation rules we give the planner and the coding model are short.
The rules for the planner include:
\begin{quote}\small\itshape
give every operated link the grip features the REAL product has, as children, at their real size and position [\ldots]; never invent a handle or tab the real product lacks; every part names a real material; leave 3\,mm of clearance along every motion path.
\end{quote}
The rules for the coding model state that each link collides as the convex hulls of its primitives and that every joint is driven to both limits.
They also instruct the model:
\begin{quote}\small\itshape
Model the real product, not the test. [\ldots] Never add a handle, block or tab the real product does not have, and never remove or hollow out a real feature (glass, gaskets, panels, the thickness of a door) to make a test pass. The harness compares every round's geometry with the plan and with your first build, and rejects such edits.
\end{quote}

\subsection{Export and tests}
We list the export and in-loop test parameters in \cref{tab:s:gripper}.
These parameters are the same for every asset and every coding model.

\begin{table}[t]
\centering\footnotesize
\renewcommand{\arraystretch}{1.12}
\begin{tabular}{@{}>{\raggedright\arraybackslash}p{0.2\linewidth}>{\raggedright\arraybackslash}p{0.74\linewidth}@{}}
\toprule
\rowcolor{headrow} item & setting \\
\midrule
Fingers & 80\,mm stroke, 70\,N per finger, 55\,mm long; rubber pads 18$\times$8$\times$40\,mm, friction 1.5 \\
Handle fit & grip features up to 70\,mm thick; closing direction searched in 12 steps around the approach \\
Approach & pre-grasp 100\,mm back; 12 poses checked along the stroke, grazing up to 3\,mm; pads more than 5\,mm inside the part is a collision \\
Stroke & open to 90\% of the range along the joint's own trajectory; pass at 80\% of the commanded stroke \\
Effort & median of 8 samples per stroke segment below 100\,N at the grasp (3\,N$\cdot$m for knobs) \\
Closing & push with the closed fingertips from 3\,mm, pressing 4\,mm into the surface \\
Special parts & knobs (moving part within 60\,mm of the axis) are twisted; strokes under 15\,mm are buttons and are pressed \\
Simulation & MuJoCo, 1\,ms step; rest contacts over 1\,mm fail; a servo at 3\,Hz drives each joint to each limit in 3\,s, within 5\% of the range \\
Collision & one convex hull per primitive; a piece more than 1.25$\times$ its hull volume is decomposed (CoACD, threshold 0.03, at most 16 hulls) \\
Mass and joints & declared masses; otherwise density from the material word (default 700\,kg/m$^3$), metal and plastic parts as shells 1.2 and 3\,mm thick; default damping 0.05 (hinge) and 1.0 (slide), friction 0.02 and 0.2 \\

\bottomrule
\end{tabular}
\caption{\textbf{Export and in-loop test parameters.} The floating hand has the dimensions of a Franka Hand. Grasp candidates come from the geometry of the moving part.}
\label{tab:s:gripper}
\end{table}

\paragraph{Contact parameters.}
Every collision piece of the asset uses MuJoCo's three-dimensional frictional contacts with a sliding friction of \sLGeomFric.
The gripper pads have friction \sLPadFric and use the stiffest contact that stays stable at the \sLStepMs\,ms time step (time constant \sLPadSolref\,ms).
Joint damping and friction loss come from the planner's declaration when specified.
Otherwise, we use the defaults in \cref{tab:s:gripper}, scaled with the mass moved by the joint (clamped to \sLMassClampLo--\sLMassClampHi\,kg).
The end-effector force limit of \sLMaxPullN\,N matches what a Franka-class arm can sustain.
For reference, on the real robot, the microwave latch released at \sLRrLatchMinN to \sLRrLatchMaxN\,N.

The gripper gate runs as an end-effector coverage test across all campaigns in the paper.
It evaluates three parallel jaws (Franka-sized, slim, and wide) and a suction cup under the same stroke, speed, and force limits.
A task passes when a parallel jaw \emph{and} at least \sMinEes end-effectors in total complete it.
This coverage test differs from a single-hand test in both directions.
A task that fails with the Franka-sized jaw can still pass with the slim and wide jaws.
Conversely, an asset that only one tool can operate (for example, only a suction cup) does not pass.
When a task fails, the feedback message reports which end-effectors failed and why, along with the hint from \cref{tab:s:hints}.

\begin{table}[t]
\centering\footnotesize
\renewcommand{\arraystretch}{1.1}
\begin{tabular}{@{}>{\raggedright\arraybackslash}p{0.3\linewidth}>{\raggedright\arraybackslash}p{0.64\linewidth}@{}}
\toprule
\rowcolor{headrow} failure note contains & hint returned to the coding model \\
\midrule
\emph{no collision-free start pose} & leave room for fingers around the real grip feature: about 30 mm between it and the face and the neighbouring parts \\
\emph{nothing to} & the real grip feature (pull, recess, lip) must stand clear of the face enough to pinch, about 15 mm \\
\emph{no flat face} & real panels have a flat area: keep a flat patch of at least 40 mm on the moving part \\
\emph{blocked by} & keep the swept path clear: the moving part hits the named part on its way \\
\emph{let go} & too heavy or stiff for a vacuum cup: check the declared mass and springs against the real product \\

\bottomrule
\end{tabular}
\caption{\textbf{Hints of the coverage gate.} Every hint is followed by the instruction to change only what the real product has.}
\label{tab:s:hints}
\end{table}

\subsection{Structure guard}
\label{sec:s:guard}
The structure guard first maps the collision pieces to the planned parts.
It then compares the pieces of each round with those of round~0, part by part.
\cref{tab:s:structure} gives its thresholds.
One language-model call reviews the resulting findings against the plan and decides which changes a real product of this kind would not have.
In \cref{sec:s:qual}, we show edits rejected by the guard.

\begin{table}[t]
\centering\footnotesize
\renewcommand{\arraystretch}{1.1}
\begin{tabular}{@{}lc>{\raggedright\arraybackslash}p{0.5\linewidth}@{}}
\toprule
\rowcolor{headrow} rule & value & meaning \\
\midrule
piece size floor & 12\,mm & smaller pieces are detail, not structure \\
removal floor & 50\,mm & smaller removed pieces count as re-cut, not removed \\
match tolerance & 20\,mm & centre and extent distance under which two pieces are the same \\
thinning & 50\% & a part thinner than this share of its round-0 thickness was hollowed \\
planned part present & 50\% & share of its planned box that must be solid \\
planned part gone & 15\% & below this share it counts as removed \\

\bottomrule
\end{tabular}
\caption{\textbf{Structure-guard thresholds.}}
\label{tab:s:structure}
\end{table}

\subsection{Loop settings and the delivered round}
\label{sec:s:loopset}
Each run consists of a baseline round and at most \sRounds refinement rounds, with a wall-clock limit of \sMinutes minutes.
The run stops early when a round passes every simulator test and the vision-language judge.
A refinement round that makes no changes does not end the run if tests still fail.
Instead, the coding model is asked again, up to \sNoChangeRetries times.
After the run, the pipeline delivers the round with the highest judge score.
However, if a round passes every simulator test and scores within \sPickMargin of the highest score, that round is delivered instead.

The planner uses Gemini~3.8 Flash in the controlled campaign of \mainref{sec:exp:assets}\ofmain, while the loop judge and the evaluator's operation spec use Gemini~4 Argon.
In that campaign, the plan failed validation after a retry for \sNoPlanGFour of the 1,000 descriptions coded by Gemini~4 Argon and for \sNoPlanFlashEight of those coded by Gemini~3.8 Flash.
As a result, no program was written in these cases.
\Mainref{sec:exp:assets}\ofmain and the tables here report the remaining \sRunsGFour and \sRunsFlashEight runs.
Counting the descriptions without a program as not verified would give \sVerOfAllGFour\% and \sVerOfAllFlashEight\% verified delivered assets out of 1,000.

\subsection{What the structure guard rejects}
\label{sec:s:guardstats}
We count the structure guard's verdicts on every refinement round of the controlled campaign (\cref{tab:s:guardstats}).
Round~0 is the reference and is not judged.
The guard rejects \aTGuardFlagPctGFour\% of the refinement rounds written by Gemini~4 Argon and \aTGuardFlagPctFlashEight\% of those written by Gemini~3.8 Flash.
Most refined runs receive at least one rejection (\aTGuardRunsPctGFour\% and \aTGuardRunsPctFlashEight\%, respectively).
Most rejected rounds add pieces to a planned part or remove pieces from it, for example a structural panel of a carcass (\cref{sec:s:qual} quotes such verdicts).
Thinned pieces and planned sub-parts that disappear are rarer.

We compare the guard with the evaluator.
For scoring, the evaluator applies the guard's comparison to every round and uses Gemini~3.1 Pro~\cite{gdm2026gemini31pro}, a model outside the generation pipeline, to judge the findings.
Gemini~3.7 Flash serves as a fallback when Gemini~3.1 Pro does not answer.
The loop's own verdicts therefore do not grade the loop.
In the main text, the structure guard's verdict that defines structural plausibility is the evaluator's judgement on the delivered round.
The model list in \mainref{sec:exp:setup}\ofmain names the models of the generation pipeline, whose judges are all Gemini~4 Argon.
Gemini~3.1 Pro is used only for this scoring judgement, and neither it nor Gemini~3.7 Flash codes any asset in the controlled campaign or the simulator-off study.
The guard and evaluator judgements agree on \aTGuardAgreeGFour\% of the rounds written by Gemini~4 Argon and \aTGuardAgreeFlashEight\% of those written by Gemini~3.8 Flash.
The corresponding Cohen's $\kappa$ values are \aTGuardKappaGFour and \aTGuardKappaFlashEight.

A guard rejection does not end a run, and an asset counts as verified only if the evaluator's structure judgement accepts its edits.
We replay other delivery rules in \cref{sec:s:reselect}.

\begin{table}[t]
\centering\footnotesize
\setlength{\tabcolsep}{3pt}
\resizebox{\linewidth}{!}{%
\begin{tabular}{@{}lcc@{}}
\toprule
\rowcolor{headrow} & Gemini~4 Argon & Gemini~3.8 Flash \\
\midrule
refinement rounds & 1,615 & 1,901 \\
rounds the guard rejects (\%) & 40.8 & 54.9 \\
refined runs with a rejection (\%) & 64.4 & 74.7 \\
rejected edits per rejected round & 3.16 & 3.94 \\
\quad rejected rounds with pieces added to a planned part (\%) & 77.4 & 78.4 \\
\quad rejected rounds with pieces removed (\%) & 70.9 & 71.3 \\
\quad rejected rounds with a piece made much thinner (\%) & 8.5 & 9.6 \\
\quad rejected rounds with a planned sub-part gone (\%) & 11.5 & 22.2 \\
agreement with the evaluator's judge (\%) & 95.1 & 94.1 \\
Cohen's $\kappa$ & 0.90 & 0.88 \\
guard rejections the judge also rejects (\%) & 94.5 & 94.3 \\
judge rejections the guard caught (\%) & 93.5 & 94.9 \\

\bottomrule
\end{tabular}}
\caption{\textbf{An independent model agrees with the structure guard's verdicts.} Controlled campaign, refinement rounds only (round~0 is the reference). \emph{Evaluator's judge}: the same measured changes judged by Gemini~3.1 Pro instead of Gemini~4 Argon.}
\label{tab:s:guardstats}
\end{table}

\section{Independent evaluator}
\label{sec:s:eval}

\subsection{Operation spec}
The evaluator uses an operation spec for the \texttt{order} method.
We produce this spec for each delivered asset with a language model (Gemini~4 Argon, falling back to Gemini~3.7 Flash when the quota is exhausted).
The model reads the product's name, one-line summary, and list of moving joints.
For each joint, this list gives its name, its type, the part it moves, and the part it is attached to.
From these inputs, the model specifies how a person operates each joint of a real product of this kind and which joints must be opened first.
It sees no geometry and no renders.
The model does not read the generator's own declaration of how each joint is operated and which joints open first (\cref{sec:s:gen}).

\subsection{Manipulation portfolio}
The evaluator tries the methods of \cref{tab:s:portfolio} in the listed order, and the first success counts.
All methods share the stroke, the speed (except \texttt{slow}), the \sPullN\,N limit at the end effector, and the success rule of the in-loop test.
If no method completes a task, we attribute the failure to the asset.

\begin{table}[t]
\centering\footnotesize
\renewcommand{\arraystretch}{1.1}
\begin{tabular}{@{}l>{\raggedright\arraybackslash}p{0.53\linewidth}l@{}}
\toprule
\rowcolor{headrow} method & what changes & hand \\
\midrule
\texttt{strict} & Franka-sized hand, as in the loop & 80\,mm, 70\,N \\
\texttt{order} & the strict hand after opening the joints the operation spec lists first & same \\
\texttt{push} & closed fingertips push instead of pulling & same \\
\texttt{slim} & slim fingers, 90\,mm long, pads 9\,mm thick & 80\,mm, 70\,N \\
\texttt{wide} & a wide parallel hand & 140\,mm, 125\,N \\
\texttt{slow} & the strict hand at 50\% of the stroke speed & same \\
\texttt{suction} & 40\,mm cup on a flat face whose normal is within $\cos^{-1}0.7$ of the motion & 75\,N hold \\

\bottomrule
\end{tabular}
\caption{\textbf{Evaluator portfolio.} Every method works under the same limits at the end effector (\sLMaxPullN\,N of pull and \sTwistNm\,N$\cdot$m of twist). The last column gives the hand's own opening and closing force. The strict method alone is reported as \emph{operable (strict)} in the loop statistics.}
\label{tab:s:portfolio}
\end{table}

\subsection{End-effector coverage and the LEAP Hand}
\label{sec:s:ee}
For the end-effector analysis, we test each end-effector separately from the same initial state.
The dexterous hand is a 16-DoF LEAP Hand~\cite{shaw2023leap} that floats in the same way as the jaw.
It executes three scripted grasps from the human grasp taxonomy: a hook (four fingers curled, as people pull a handle), a power wrap with the thumb opposed, and a pinch.
We place the hand on the evaluator's own grasp candidates and require two hand segments on the moving part for a hold.
The hand then follows the stroke of the contact point.
On the Gemini~4 Argon assets from the controlled campaign, \sLeapHook\% of the hand's successes use the hook, \sLeapWrap\% use the wrap, and \sLeapPinch\% use the pinch.
\cref{tab:s:ee} shows which combinations of end-effectors can complete each task.

\begin{table}[t]
\centering\footnotesize
\renewcommand{\arraystretch}{1.1}
\begin{tabular}{@{}lcc@{}}
\toprule
\rowcolor{headrow} end-effectors that & Gemini 4 & Gemini 3.8 \\
\rowcolor{headrow} complete the task & Argon & Flash \\
\midrule
jaw + suction + hand & 44.9 & 32.0 \\
jaw + suction & 14.4 & 12.7 \\
jaw + hand & 12.5 & 11.3 \\
jaw only & 6.8 & 5.7 \\
suction + hand & 3.1 & 4.8 \\
suction only & 5.4 & 12.8 \\
hand only & 2.0 & 3.8 \\
none & 10.9 & 16.8 \\

\bottomrule
\end{tabular}
\caption{\textbf{End-effector combinations}. Entries give the share (\%) of the \sEeTasksGFour and \sEeTasksFlashEight tasks across the delivered assets from the same 1,000 descriptions. \emph{Jaw} denotes any of the three parallel jaws, and \emph{hand} denotes the LEAP Hand.}
\label{tab:s:ee}
\end{table}

\subsection{Isaac Sim replay}
For each MuJoCo interaction test, we record the hand's target trajectory, finger commands, held joints, and initial joint state from the attempt that decided the verdict.
We import the same URDF with the exporter's convex pieces into Isaac Sim~\cite{nvidia2025isaacsim}, the simulator underlying Isaac Lab~\cite{nvidia2025isaaclab}.
We build the same hand: a palm and two pads on prismatic fingers, with position drives capped at the finger force.
The palm follows the recorded target through a joint with drives capped at \sPullN\,N per axis, so a part that needs more force lags behind, as with a real arm.
The twist cap is \sIsaacTwistNm\,N$\cdot$m in Isaac Sim, compared with \sTwistNm\,N$\cdot$m in MuJoCo.
We copy the joint damping and declared springs from the MuJoCo model.
However, we do not replay the joint friction loss because PhysX treats joint friction as a coefficient on the joint's reaction force rather than as a constant loss.
The pads have the same friction as in MuJoCo (\sLIsaacPadFric), and the object keeps PhysX's default material.
PhysX runs at a \sLIsaacDtMs\,ms time step with \sLIsaacPosIter position iterations, \sLIsaacVelIter velocity iterations, and a contact offset of \sLIsaacContactMm\,mm.
We determine the verdict from the target joint's travel as a fraction of the MuJoCo command, using the same \sSuccessPct\% threshold.

The replayed tasks come from \aTIsaacAssets generated assets in our generation campaigns across general product categories, scored by the same evaluator.
We report the verdicts in \cref{tab:s:isaac}: overall, the two simulators agree on \sIsaacAgree of \sIsaacN tasks (\aTIsaacAgree\%).
Because \aTIsaacPassN of the \sIsaacN replayed tasks are MuJoCo passes, we examine the two conditional agreement rates.
First, Isaac Sim confirms \aTIsaacPassPass\% of the \aTIsaacPassN MuJoCo passes ([\aTIsaacPassLo, \aTIsaacPassHi]).
A pass is the verdict that makes an asset verified, so this is the rate that matters for the verified shares.
Second, Isaac Sim fails \aTIsaacFailK of the \aTIsaacFailN MuJoCo failures, but we replayed so few failures that this rate has a wide interval ([\aTIsaacFailLo, \aTIsaacFailHi]).
Of the \sIsaacPassFail MuJoCo passes that fail in Isaac Sim, \sIsaacNear move the part at least half of the stroke, and \sIsaacStill move it less than 10\%.
This suggests that the first group comes from cases near the threshold, and the second comes from contact differences at the grasp.
The replay supports the claim that a verified asset is not an artifact of MuJoCo.

\begin{table}[t]
\centering\footnotesize
\setlength{\tabcolsep}{3.4pt}
\begin{tabular}{@{}lcccc@{}}
\toprule
\rowcolor{headrow} MuJoCo verdict & tasks & same in Isaac Sim & \% & 95\% interval \\
\midrule
\multicolumn{5}{@{}l}{\emph{MuJoCo pass, by the method that passed}} \\
\texttt{strict} & 471 & 450 & 95.5 \\
\texttt{slim} & 21 & 18 & 85.7 \\
\texttt{wide} & 9 & 7 & 77.8 \\
\texttt{push} & 9 & 9 & 100.0 \\
\texttt{order} & 18 & 18 & 100.0 \\

\midrule
all MuJoCo passes & 528 & 502 & 95.1 & [92.9, 96.6] \\
MuJoCo failures & 15 & 13 & 86.7 & [62.1, 96.3] \\
\midrule
all tasks & 543 & 515 & 94.8 & \\

\bottomrule
\end{tabular}
\caption{\textbf{Isaac Sim confirms most MuJoCo passes.} We replay interaction tasks from \aTIsaacAssets generated assets in Isaac Sim. \emph{Same in Isaac Sim} means Isaac Sim passes a MuJoCo pass or fails a MuJoCo failure. Rows list the portfolio method that decided the MuJoCo pass (\cref{tab:s:portfolio}), and \emph{All tasks} reports overall agreement. We report Wilson 95\% intervals.}
\label{tab:s:isaac}
\end{table}

\subsection{Defect injection}
\label{sec:s:mutation}
We use \sMutBases base assets from the same campaigns as the Isaac Sim replay, each paired with one \emph{open} task that the strict hand passes.
Each defect modifies the exported simulation package (model, URDF, and meshes together).
It cuts the joint range to almost zero (\emph{range}), turns the axis by 90$^\circ$ (\emph{axis}), makes the moving link 40 times heavier without a counterbalance (\emph{heavy}), places a fixed 5\,mm obstacle in the path (\emph{blocked}), adds large dry friction to the joint (\emph{jam}), shifts the moving link 5\,cm off its parent (\emph{detached}), removes the collision piece held by the hand (\emph{grasped piece removed}), or fuses the moving link's pieces into one convex hull (\emph{fused}).
The grasped-piece defect applies to \sMutGripN of the \sMutBases bases.
The benign controls are an exact copy and a 30\% heavier moving link.
Four checks can flag a variant: the simulator tests, the comparison with the plan, the structure guard against the original package, and a test for pieces floating more than 5\,mm from their parent.

\cref{tab:s:mutation} shows which checks catch each defect and reports a Wilson 95\% interval for the full verifier.
Each rate is based on at most \sMutBases assets.
The full verifier flags a cut range, a turned axis, a 40-fold heavier part, and an obstacle in the path on every asset, yielding rates of at least \aTMutBlockedLo\% at 95\% confidence.
It flags a seized joint and a detached part on most assets, but catches two structural defects less reliably.
A removed grasp piece is flagged on \aTMutGrip\% of the assets where it applies ([\aTMutGripLo, \aTMutGripHi]).
A part fused into one convex hull is flagged on \aTMutFused\% ([\aTMutFusedLo, \aTMutFusedHi]).
A fused part can usually still be grasped and moved, so the simulator has little reason to fail it.

The checks divide the work by design.
The simulator tests motion through the range declared in the file.
Comparison with the plan therefore catches defects that change the declaration itself (a cut range, a turned axis, and a 40-fold heavier part).
Without this check, they are caught in only \mutRangeNoPlan\%, \mutAxisNoPlan\%, and \mutHeavyNoPlan\% of cases, respectively.
The simulator itself catches defects that act on motion (an obstacle in the path and a seized joint).
Geometry that departs from the original package (a detached part or a removed piece) is caught mostly by the structure guard.

On the benign controls, the verifier flags the exact copy in \mutIdentity\unskip\% of cases ([\aTMutIdentityLo, \aTMutIdentityHi]) and the 1.3-fold heavier part in \mutMassSmall\unskip\% of cases.
The exact-copy share is the test-retest rate (the rate at which the verifier flags an unchanged asset).
These flags are not random: on both benign controls, the verifier flags the same \sMutRepBases bases.
A simulator check elsewhere on the asset fails on \sMutRepAsset of these bases, the floating check flags a piece on \sMutRepFloat, and the injected task fails on \sMutRepTask.
The verdict of the injected task itself repeats on \sMutTaskSame of the \sMutBasesAll bases.
The effect added by a defect therefore appears on the remaining bases.
Every defect is flagged more often than the exact copy.

\begin{table}[t]
\centering\footnotesize
\setlength{\tabcolsep}{2.6pt}
\resizebox{\linewidth}{!}{%
\begin{tabular}{@{}lccccccc@{}}
\toprule
\rowcolor{headrow} change & $n$ & sim & plan & structure & floating & any & 95\% interval \\
\midrule
joint range cut to 0.2\% & 60 & 16.7 & 100.0 & 0.0 & 3.3 & 100.0 & [94.0, 100.0] \\
joint axis turned 90$^\circ$ & 60 & 53.3 & 100.0 & 0.0 & 3.3 & 100.0 & [94.0, 100.0] \\
moving part 40$\times$ heavier & 60 & 28.3 & 100.0 & 0.0 & 3.3 & 100.0 & [94.0, 100.0] \\
5\,mm obstacle in the path & 60 & 100.0 & 0.0 & 0.0 & 3.3 & 100.0 & [94.0, 100.0] \\
seized joint (dry friction) & 60 & 76.7 & 0.0 & 0.0 & 3.3 & 78.3 & [66.4, 86.9] \\
part 5\,cm off its parent & 60 & 11.7 & 0.0 & 75.0 & 60.0 & 98.3 & [91.1, 99.7] \\
grasped piece removed & 33 & 9.1 & 0.0 & 54.5 & 3.0 & 60.6 & [43.7, 75.3] \\
fused into one convex hull & 60 & 20.0 & 0.0 & 16.7 & 3.3 & 31.7 & [21.3, 44.2] \\
\midrule
exact copy & 60 & 8.3 & 0.0 & 0.0 & 3.3 & 11.7 & [5.8, 22.2] \\
moving part 1.3$\times$ heavier & 60 & 8.3 & 0.0 & 0.0 & 3.3 & 11.7 & [5.8, 22.2] \\

\bottomrule
\end{tabular}}
\caption{\textbf{The verifier flags every injected defect more often than an exact copy, but catches a fused hull on only a third of the assets.} Share of the variants flagged by each check (\%). \emph{Any}: the full verifier of \mainref{sec:exp:assets}\ofmain, with its Wilson 95\% interval. The last two rows are benign controls.}
\label{tab:s:mutation}
\end{table}

\subsection{Collisions created by motion}
\label{sec:s:motioncoll}
\Mainref{sec:exp:assets}\ofmain measures collisions created by part motion, including those the simulator cannot see.
This section describes the method and reports the results.

\paragraph{What the simulator does not see.}
In the MuJoCo export, parts connected by fixed joints form one group.
The export enables collisions between every pair of parts except between a moving part and the group it is jointed to.
Hinges, runners, and drawer boxes touch their mount by design, and a contact at rest would otherwise hold the joint in place.
As a result, a door that swings through its own carcass or a basket that slides through the front of its own drawer passes the physics tests.
The harness includes a static check for such collisions.
Its joint-sweep gate tests the meshes of every pair of parts for overlap at rest, at each joint's limits and midpoint, and at eight random joint combinations.
The gate reports any overlap above 2\,mm back to the coding model, but it does not check positions between these samples.

\paragraph{Measurement.}
For each delivered asset in the controlled campaign, we sweep every joint from rest to each limit in 10\% steps, with the other joints at rest.
At each step, we check the moving part's meshes for collisions with every other part using the harness's own collision code.
Penetration depth alone underestimates the most visible case: when a part passes through a thin panel, the depth never exceeds half the panel's thickness.
We therefore also measure the size of the overlap using the dense surface samples of each part that lie inside the other.
Specifically, we define this size as the diagonal of the bounding box (2nd to 98th percentile) of these samples.
A \emph{deep} collision has a depth of at least \sMcDeepMm\,mm over an overlap region at least \sMcExtentMm\,mm across that does not exist at rest.
A \emph{shallow} rub meets the same size threshold and has a depth of \sMcShallowMm to \sMcDeepMm\,mm.
It is typically the hinge-side edge of a door brushing the carcass.

\begin{table}[t]
\centering\footnotesize
\setlength{\tabcolsep}{2.6pt}
\resizebox{\linewidth}{!}{%
\begin{tabular}{@{}lrrrrrrr@{}}
\toprule
\rowcolor{headrow} & & \multicolumn{2}{c}{all assets (\%)} & \multicolumn{2}{c}{verified assets (\%)} & \multicolumn{2}{c}{verified rate (\%)} \\
\rowcolor{headrow} coding model & assets & deep & shallow & deep & shallow & reported & no deep \\
\midrule
Gemini~4 Argon & 987 & 12.1 & 3.0 & 0.5 {\scriptsize(3/561)} & 1.6 & 56.8 & 56.5 \\
Gemini~3.8 Flash & 988 & 18.3 & 6.2 & 0.9 {\scriptsize(3/348)} & 3.2 & 35.2 & 34.9 \\
\midrule
both & 1,975 & 15.2 & 4.6 & 0.7 {\scriptsize(6/909)} & 2.2 & 46.0 & 45.7 \\

\bottomrule
\end{tabular}}
\caption{\textbf{Collisions created by motion} for delivered assets in the controlled campaign. \emph{No deep}: the verified rate if assets with a deep collision are counted as not verified, giving the change reported in \mainref{sec:exp:assets}\ofmain.}
\label{tab:s:motioncoll}
\end{table}

\paragraph{Results.}
We summarize the results in \cref{tab:s:motioncoll}.
Of the \sMcN delivered assets, \sMcDeep have a deep collision.
The joint-sweep gate had reported \sMcDeepGateErr of them on the delivered round, and in \sMcDeepMount the deep collision is between a part and its own mount.
Only \sMcDeepGood of them are verified.
Counting deep collisions as failures therefore lowers the verified rates by at most \mcDropMax points (\cref{tab:s:motioncoll}), as \mainref{sec:exp:assets}\ofmain states.
The evaluator's verdicts in the main text do not count motion collisions.

\section{Policy and test sets}
\label{sec:s:policy}

\paragraph{Network.}
The policy follows FlowBot3D~\cite{eisner2022flowbot3d} and uses a DGCNN backbone~\cite{wang2019dgcnn} with three EdgeConv blocks on $k$-nearest-neighbor graphs ($k=\sKnn$) and a global max feature.
Each EdgeConv block has 256 channels, the global feature has 2,048, and the per-point head uses two layers of 1,024 and 512 channels (\wParams M parameters).
The network takes a partial point cloud of \sPoints points, centered and scaled to unit radius.
A fourth input channel provides a Gaussian heat map ($\sigma=\sClickCm$\,cm) around one click on the part to open.
For each point, the network predicts its unit flow when the part opens (3 channels), a grasp score (1 channel), and a grasp pose (6 channels).
The grasp pose consists of an approach direction and a closing axis.
The real-robot policy (\mainref{sec:exp:real}\ofmain) uses a quarter of every channel width (\wParamsNarrow\,M parameters).

\paragraph{Data.}
For each asset and joint, we render \sPerJoint partial point clouds from cameras in front of the object.
In each rendering, the joint is closed or opened to a random fraction of its range.
Parts hidden behind a closed door are opened while sampling, and joints that open by themselves under gravity are excluded.
Flow labels follow from the joint's kinematics.
Grasp positives are points within \sLabelCm\,cm of a grasp that opened the joint when executed alone by the simulated hand.
The pose targets are the approach and closing axes of these grasps.

\paragraph{Optimization.}
We train with Adam using a learning rate of \sLr, a cosine schedule, and a batch size of \sBatch.
The loss combines terms for flow, grasp score, and pose axes.
The flow term is the mean squared error on all points plus $1-\cos$ on moving points.
The grasp-score term is weighted binary cross-entropy with the positive weight capped at \sPosWMax, and the pose term is $1-|\cos|$ on positive points.
We train every policy for \sTrainSteps steps, regardless of the size of its training set.
Training a curve checkpoint takes a median of \sTrainHours\,h on one RTX 6000 Ada (\sTrainJobs runs).

\paragraph{Training sets.}
We draw the kitchen sets from a pool of 10,000 delivered rounds of the kitchen campaigns, and \wPoolAssets of these rounds yield training data.
For each seed, the sets of 10, 30, 100, 300, 1,000, and 3,000 assets are nested uniform random subsets of this pool, drawn independently across seeds.
Their seed spread therefore includes the choice of assets.
In contrast, the general sets are the first 10, 100, 300, 1,000, 3,000, and 10,000 assets delivered by the general campaign, in the order their descriptions were written.
Each of these sizes uses one fixed set, so its seed spread reflects training alone.
As in \mainref{sec:exp:setup}\ofmain, we do not filter the training sets by the evaluator's verdict.
The simulator determines which grasps become labels, because only grasps that opened a joint in simulation are positives.
Although a few drawn assets yield no training data, we name each set by the number of assets drawn.
\cref{sec:s:diversity} describes the composition of the kitchen pool.

\paragraph{Executor.}
The executor observes the fixture, selects points on the moving part with predicted flow norm above \sLExecFlowMin, and ranks them by grasp score.
It retains up to \sLExecPlanK candidates separated by at least \sLExecSepCm\,cm and attempts them in order.
The executor skips any candidate for which the pads would start inside the part.
Otherwise, the hand approaches along the predicted approach direction and closes along the predicted closing axis.
If the two pads do not both touch the same body, the hand releases and attempts the next candidate, leaving the joint in its current position.
Once the executor establishes the first hold, it pulls the free hand along the actual direction of hand motion in steps of \sExecStepCm\,cm.
A spring-damper drives this pull using gains \sExecKp and \sExecKd, with force capped at \sExecMaxN\,N.
After a slip, the executor takes a new observation and queries the policy again.
It re-grasps at most \sLExecRegrasps times within a single trial budget of \sExecSteps pull steps.
A trial succeeds when the joint opens at least \sExecSuccessPct\% of its range.
The real robot (\cref{sec:s:real}) does not allow re-grasping.
This executor produces the simulation results of the flow policy on the two test sets in both the main text and this supplementary material, except in \cref{sec:s:all3}.
In that section, a variant adds three contact primitives that execute only when no pinch holds in the first round.
These primitives are a fingertip drag along a flush sliding face, a lift under the free edge of a lid, and a push on a hinged face that opens away from the hand.

\paragraph{Test sets.}
The kitchen test set begins with \tasksAllTest opening tasks on \sFixturesAllTest RoboCasa fixtures.
We remove the \selfOpeningTest tasks whose joint opens on its own within 5\,s under gravity, because taking no action would pass them.
This leaves \kTasksAll tasks.
The general test set begins with \gTasksAll opening tasks on objects from \sRGCatsAll non-kitchen categories in PartNet-Mobility.
For the \sRGLaptopTasksAll laptop tasks, opening means lifting the screen from the folded position.

Even with the true motion, the executor cannot complete some tasks because the parallel-jaw hand has no grasp that holds the part.
For example, a flush window sash or a folded laptop screen offers no edge to pinch.
Such tasks measure the executor rather than the training assets.
We therefore filter each test to retain only the tasks that an oracle completes.
The oracle grasps the part using the executor's grasp planner on the true geometry and then follows the true joint motion.
It completes \kTasks of the \kTasksAll kitchen tasks on \kFixtures fixtures in \sRKGroups groups (\sRKDoors doors and lids, \sRKSliders drawers and racks).
It completes \gTasks of the \gTasksAll general tasks on \gFixtures objects (\sRGDoors hinged, \sRGSliders sliding).
This filter changes the composition of the general test.
Of its \gTasks tasks, \sRGTableTasks (\sRGTablePct\%) are on tables.
The filter leaves \sRGWindowTasks of the \sRGWindowTasksAll window tasks and \sRGLaptopTasks of the \sRGLaptopTasksAll laptop tasks, and \sRGEmptyCats of the \sRGCatsAll categories retain no tasks.
The general test thus measures mostly the drawers and doors of tables and provides little information about windows and laptops.
We evaluate every policy on the same two sets.
The validation set, used during development, contains \tasksAllNval kitchen tasks on \sFixturesAllNval other fixtures.
After the self-opening filter, \tasksNval tasks on \fixturesNval fixtures remain.

We compute confidence intervals by resampling fixtures with replacement (10,000 resamples) and reporting the 2.5 and 97.5 percentiles of the seed-averaged success.
These intervals cover task sampling rather than training-seed variance.
We therefore list every seed in \cref{tab:s:curvefull}.
Each test object stands alone without a surrounding scene, and the observation contains only the object.
The first observation of every task uses one fixed camera relative to its object so that every policy sees the same view.
This camera, drawn once from the training distribution, sits \sLCamTestAz{}$^\circ$ to the side, \sLCamTestEl{}$^\circ$ above, and \sLCamTestDist half-diagonals away.
The training distribution spans azimuths within $\pm$\sLCamAz{}$^\circ$ of the front, elevations of \sLCamElLo--\sLCamElHi{}$^\circ$, and distances of \sLCamDistLo--\sLCamDistHi half-diagonals of the object, with a \sLCamFov{}$^\circ$ field of view.
After a slip, we draw a new camera from that distribution for the next observation.
For the point prompt, we select one visible point of the target part at random and encode it as a Gaussian heat map with $\sigma = \sLClickSigmaCm$\,cm.

\input{supp/vla}

\section{Train and test separation}
\label{sec:s:sep}
We train our point-cloud policies only on generated assets.
In this section, we focus on the kitchen test, in which the RoboCasa fixtures share product types with our kitchen descriptions.
We detail where the descriptions come from, how close the training assets are to the test fixtures in shape, and how diverse the 10,000-asset pool is.
For the general test, the descriptions are written from the product-type names alone, and no test object appears in any training set (\mainref{sec:exp:setup}\ofmain).

\subsection{Where the descriptions come from}
\label{sec:s:prov}
Gemini~4 Argon wrote all \aTPrompts descriptions, with Gemini~3.7 Flash as a fallback when a call failed.
Each call received one product-type name, the number of products to write, and the descriptions already written for that type, with the instruction not to repeat them.
No call received anything from RoboCasa: no model, image, mesh, or name.
The planner and the coding model then received only the description and its requirements.
No kitchen description came with a reference image.

The \aTTypes product types form a fixed list of kitchen products written before generation (\cref{sec:s:misc}).
The descriptions target kitchen products (\mainref{sec:exp:setup}\ofmain), so many of these types share a name with a RoboCasa test group.
The RoboCasa test split contains \sFixturesAllTest fixtures across \aTTestGroups groups, and \cref{tab:s:types} maps each group to our product types with matching names.
All tasks on the toasters open by themselves under gravity, so the \kTasksAll valid test tasks cover \groupsTest groups.
Every RoboCasa test group has between \aTTypesPerGroupMin and \aTTypesPerGroupMax matching types, and \aTMatchedTypes of the \aTTypes types match a test group.
The remaining types are other kitchen products such as cabinets, blenders, and air fryers.

At the instance level, however, the two sets are separate.
A search of every description and requirement finds \aTHitsRoboCasa mentions of RoboCasa and \aTHitsModels of the \aTTestModels test model names.

\begin{table}[t]
\centering\footnotesize
\setlength{\tabcolsep}{3pt}
\begin{tabular}{@{}lcc>{\raggedright\arraybackslash}p{0.5\linewidth}@{}}
\toprule
\rowcolor{headrow} test group & fixtures & types & our product types \\
\midrule
coffee machines & 23 & 3 & drip coffee maker with hinged filter lid; espresso machine with water tank lid and drip tray; pod coffee machine with lever lid \\
dishwashers & 12 & 3 & built-in dishwasher with pull-out racks; countertop dishwasher; dishwasher drawer \\
electric kettles & 12 & 1 & electric kettle with flip-up lid \\
fridges & 25 & 9 & beverage center with glass door; built-in refrigerator column; chest freezer with lid; french door refrigerator with bottom freezer drawer; side-by-side refrigerator; top-freezer refrigerator; under-counter mini fridge; upright freezer with pull-out drawers; wine cooler with glass door \\
microwaves & 25 & 4 & countertop microwave oven; microwave cabinet with drawer below; microwave drawer; over-the-range microwave \\
ovens & 12 & 5 & built-in wall oven with oven rack; double wall oven; freestanding range with oven door and control knobs; range with bottom storage drawer; steam wall oven \\
sinks & 25 & 6 & kitchen island sink with cabinet doors; kitchen sink faucet with lever handle; pot filler faucet on swing arm; pull-down kitchen faucet; sink base cabinet with double doors; under-sink pull-out organizer \\
stand mixers & 12 & 1 & tilt-head stand mixer \\
stoves & 13 & 6 & freestanding range with oven door and control knobs; gas cooktop with control knobs; over-the-range microwave; range hood with control buttons; range with bottom storage drawer; under-cabinet range hood with flip-up visor \\
toaster ovens & 25 & 3 & countertop convection oven with french doors; speed oven with drop-down door; toaster oven with wire rack and crumb tray \\
toasters & 24 & 1 & pop-up toaster with lever \\

\bottomrule
\end{tabular}
\caption{\textbf{Every RoboCasa test group has at least one of our product types with a matching name.} This table maps each RoboCasa test group to our matching product types. \emph{Fixtures}: fixtures in the test split per group. The toasters have no task in the test set.}
\label{tab:s:types}
\end{table}

\subsection{How close the training assets are to the test fixtures}
\label{sec:s:shape}
We also compare shapes directly.
To represent each asset, we sample a point cloud on its meshes at rest, center it, and scale it to unit box diagonal.
The distance between two assets is the symmetric Chamfer distance, minimized over the eight rotations and mirrorings about the vertical axis.
Together, scaling to unit box diagonal and minimizing over these transformations ensure that neither size nor front direction affects the distance.
For each of the \aTTestModels test fixtures, we run a coarse search over all assets in a training set and finely compare the \aTRefineTop nearest.
Two independent samplings of the same asset are \aTSelfMed\% of the box diagonal apart.
We use this resampling distance as the noise floor.
Under the strict rule, a pair is a near-duplicate if its distance is at most \aTNearStrict times the floor.
The rule with joints instead requires a distance of at most \aTNearKin times the floor and the same number of joints of each kind.

Three findings follow from the results in \cref{tab:s:shape}.
First, no training set contains copies of the test fixtures.
Only \aTTestPoolNearStrict of the \aTTestModels test fixtures have a strict near-duplicate among all \aTPoolN pool assets (\aTTestPoolNearKin under the rule with joints).
In contrast, RoboCasa's own fixtures are far more alike.
Specifically, \aTTestNativeNear test fixtures have a strict near-duplicate among the RoboCasa fixtures outside the test split, and \aTTestTestNear have one among the other test fixtures.
Second, the test fixtures are farther from our pool than pool assets are from each other.
The median nearest-neighbor distance from the test fixtures to our pool is \aTTestPoolMed\%, compared with \aTPoolPoolMed\% among pool assets.
Only \aTTestCloserThanPoolMedian\% of the test fixtures are closer to the pool than the median pool asset is to its nearest neighbor.
Third, the similarity that does exist is at the category level, as intended.
For \aTNNTypeMatch\% of the test fixtures, the nearest pool asset belongs to a product type that matches the fixture's group.

At equal set size, our assets are about as close to the test fixtures as those from the libraries (median \aTOursMed\% versus \aTArtKitchenMed\% to \aTPnMed\%).
The gains in \mainref{tab:libraries}\ofmain are therefore not explained by near-copies of the test fixtures.
This descriptor compares coarse shape: it rules out near-copies of a fixture but does not resolve details such as handles or hinges.

\begin{table}[t]
\centering\footnotesize
\setlength{\tabcolsep}{2.4pt}
\resizebox{\linewidth}{!}{%
\begin{tabular}{@{}lccccc@{}}
\toprule
\rowcolor{headrow} nearest neighbour of a test fixture in & median & 10--90\% & / floor & near-dup. & with joints \\
\midrule
ours, whole pool (10,000) & 3.1 & 2.8--3.5 & 1.24 & 2 & 2 \\
ours, 300 drawn (three draws) & 3.3 & 2.9--4.2 & 1.32 & 1.0 & 1.7 \\
Articraft, kitchen categories (300) & 3.4 & 2.9--4.2 & 1.34 & 2 & 0 \\
Articraft, all categories (300) & 3.4 & 3.0--4.1 & 1.35 & 0 & 2 \\
PartNet-Mobility, kitchen categories (300) & 3.4 & 3.1--4.5 & 1.36 & 0 & 0 \\
PartNet-Mobility, all categories (300) & 3.5 & 3.2--4.3 & 1.42 & 0 & 0 \\
RoboCasa, outside the test split (252) & 3.0 & 2.6--3.5 & 1.22 & 19 & 44 \\
RoboCasa test, the other test fixtures & 3.0 & 2.6--3.5 & 1.21 & 19 & 42 \\
\midrule
\emph{pool asset to the rest of the pool} (1,000 drawn) & 2.9 & 2.4--3.3 & 1.19 & 13.3\% & 4.7\% \\

\bottomrule
\end{tabular}}
\caption{\textbf{No training set contains near-copies of the test fixtures, while RoboCasa's own fixtures often resemble each other.} We report the shape distance from each of the \aTTestModels test fixtures to its nearest neighbor in each set (Chamfer, \% of the box diagonal). \emph{/ floor}: median ratio to the fixture's own resampling distance. \emph{Near-dup.} and \emph{with joints}: test fixtures with a near-duplicate under the strict rule and under the rule with joints, respectively (mean over three draws for our 300). Last row: pool assets compared against the rest of the pool, as shares of the drawn assets.}
\label{tab:s:shape}
\end{table}

\subsection{Diversity of the 10,000-asset pool}
\label{sec:s:diversity}
The pool covers all \aTPoolTypes product types evenly because the descriptions were written round-robin across them.
Each type has \aTPoolPerTypeMin to \aTPoolPerTypeMax assets, with a median of \aTPoolPerTypeMed.
Within a type, the assets differ in articulation as well as in shape.
To measure size and articulation diversity, we assign each asset a signature.
This signature records the asset's size in bins of \aTSigBinPct\% per axis, along with the type, axis, hinge side, and range of every movable joint.
The pool contains \aTPoolSigs distinct signatures among \aTPoolN assets (\aTPoolSigShare\%).
The median shape distance from each asset to its nearest other asset in the pool is \aTPoolPoolMed\% of the box diagonal (last row of \cref{tab:s:shape}).

\section{Additional results}
\label{sec:s:results}

\subsection{The scaling curves}
\label{sec:s:curve}
\cref{tab:s:curvefull} lists every training seed for every size of the scaling curves, including the sizes between the decade points shown in \mainref{fig:scaling}\ofmain.
On both tests, every step up to 300 assets holds seed by seed: each seed at the larger size exceeds every seed at the smaller size.
Above 300 assets, the seed ranges of adjacent sizes overlap.
On the kitchen test, the 3,000-asset mean is below the 1,000-asset mean, and each seed at 10,000 assets exceeds every seed at 300 and at 3,000.

\paragraph{Steps between sizes.}
We compute differences between sizes by pairing policies task by task and obtain 95\% intervals by resampling fixtures.
On the kitchen test, success increases by \kDStepThirty points ([\kDStepThirtyLo, \kDStepThirtyHi]) from 10 to 30 assets, by \kDStepHundred ([\kDStepHundredLo, \kDStepHundredHi]) from 30 to 100, and by \kDStepThreeHundred ([\kDStepThreeHundredLo, \kDStepThreeHundredHi]) from 100 to 300.
Success then increases by \kDStepThousand points ([\kDStepThousandLo, \kDStepThousandHi]) from 300 to 1,000 assets, changes by \kDStepThreeThousand ([\kDStepThreeThousandLo, \kDStepThreeThousandHi]) from 1,000 to 3,000, and increases by \kDStepTenThousand ([\kDStepTenThousandLo, \kDStepTenThousandHi]) from 3,000 to 10,000.
On the general test, success increases by \gDStepHundred points ([\gDStepHundredLo, \gDStepHundredHi]) from 10 to 100 assets and by \gDStepThreeHundred ([\gDStepThreeHundredLo, \gDStepThreeHundredHi]) from 100 to 300.
Each subsequent step adds a few points (\gDStepThousand, \gDStepThreeThousand, and \gDStepTenThousand), and none of these steps alone is significant on \gTasks tasks.
Together, they are significant: 10,000 assets outperform 300 by \gDTenKThreeHundred points ([\gDTenKThreeHundredLo, \gDTenKThreeHundredHi]).
The final step from 3,000 to 10,000 assets thus yields a significant gain on the kitchen test, but not on the general test.
Pooled across the \aTasks tasks of both tests, 10,000 assets outperform 300 by \aDTenThousandThreeHundred points ([\aDTenThousandThreeHundredLo, \aDTenThousandThreeHundredHi]).
We compute the pooled intervals by resampling fixtures within each test.

\cref{tab:s:curve} breaks down both curves by joint type.
On the kitchen test, sliders start much lower than doors and gain more, rising from \sRKSliderTen\% to \sRKSliderTenK\%, compared with \sRKDoorTen\% to \sRKDoorTenK\% for doors.
On the general test, both types start near zero, and sliders gain more.
In this test, \sRGTableSliders of the \sRGSliders sliding tasks are table drawers.

\begin{table}[t]
\centering\footnotesize
\setlength{\tabcolsep}{3pt}
\begin{tabular}{@{}rccc@{}}
\toprule
\rowcolor{headrow} assets & seeds 0 / 1 / 2 & mean $\pm$ s.d. & 95\% CI \\
\midrule
\multicolumn{4}{@{}l}{\emph{kitchen test}, \kTasks tasks on \kFixtures RoboCasa fixtures} \\
10 & 20.1 / 19.0 / 22.6 & 20.5\,{\scriptsize$\pm$\,1.8} & [17.4, 24.1] \\
30 & 30.8 / 31.5 / 36.6 & 33.0\,{\scriptsize$\pm$\,3.1} & [28.8, 37.5] \\
100 & 48.0 / 37.6 / 46.2 & 44.0\,{\scriptsize$\pm$\,5.6} & [39.2, 49.1] \\
300 & 50.9 / 49.8 / 54.1 & 51.6\,{\scriptsize$\pm$\,2.2} & [46.5, 57.1] \\
1{,}000 & 55.2 / 56.3 / 53.8 & 55.1\,{\scriptsize$\pm$\,1.3} & [49.5, 60.9] \\
3{,}000 & 50.2 / 54.1 / 53.4 & 52.6\,{\scriptsize$\pm$\,2.1} & [47.3, 58.1] \\
10{,}000 & 58.4 / 59.5 / 56.3 & 58.1\,{\scriptsize$\pm$\,1.6} & [52.7, 63.7] \\
\midrule
\multicolumn{4}{@{}l}{\emph{general test}, \gTasks tasks on \gFixtures PartNet-Mobility objects} \\
10 & 0.8 / 5.8 / 2.5 & 3.1\,{\scriptsize$\pm$\,2.5} & [1.0, 5.6] \\
100 & 25.0 / 28.3 / 30.0 & 27.8\,{\scriptsize$\pm$\,2.5} & [20.7, 35.9] \\
300 & 37.5 / 41.7 / 39.2 & 39.4\,{\scriptsize$\pm$\,2.1} & [31.3, 47.3] \\
1{,}000 & 45.0 / 40.0 / 48.3 & 44.4\,{\scriptsize$\pm$\,4.2} & [36.3, 52.4] \\
3{,}000 & 41.7 / 50.0 / 50.0 & 47.2\,{\scriptsize$\pm$\,4.8} & [39.2, 55.0] \\
10{,}000 & 48.3 / 52.5 / 50.8 & 50.6\,{\scriptsize$\pm$\,2.1} & [42.4, 57.9] \\

\bottomrule
\end{tabular}
\caption{\textbf{Every training seed of the two scaling curves} (success, \%). Kitchen sets are new random draws for each seed, while general sets use one fixed set per size. $\pm$ denotes the sample standard deviation over seeds. CI gives the interval for seed-averaged success, computed by resampling fixtures.}
\label{tab:s:curvefull}
\end{table}

\begin{table}[t]
\centering\footnotesize
\setlength{\tabcolsep}{5pt}
\begin{tabular}{@{}rcccc@{}}
\toprule
\rowcolor{headrow} & \multicolumn{2}{c}{kitchen test} & \multicolumn{2}{c}{general test} \\
\rowcolor{headrow} assets & doors & sliders & doors & sliders \\
\midrule
10 & 29.9 & 1.4 & 4.7 & 2.2 \\
30 & 45.3 & 8.0 & -- & -- \\
100 & 52.8 & 26.1 & 21.7 & 31.2 \\
300 & 60.4 & 33.7 & 22.5 & 48.9 \\
1{,}000 & 59.9 & 45.3 & 27.1 & 54.1 \\
3{,}000 & 57.9 & 41.7 & 36.4 & 53.2 \\
10{,}000 & 62.4 & 49.3 & 40.3 & 56.3 \\

\bottomrule
\end{tabular}
\caption{\textbf{Sliders start lower and gain more than doors} (success, \%, mean over seeds). The kitchen test has \sRKDoors door and lid tasks and \sRKSliders drawer and rack tasks. The general test has \sRGDoors hinged and \sRGSliders sliding tasks, with no 30-asset point.}
\label{tab:s:curve}
\end{table}

\subsection{Success by fixture group}
In \cref{tab:s:pergroup}, we break down the scaling curve on the kitchen test by RoboCasa fixture group.
Every group improves from 10 to 10,000 assets.
With \sRGroupFixMin to \sRGroupFixMax fixtures per group, individual steps within a group are noisy.
Among groups with at least \sRBigGainMinTasks tasks, gains exceed 40 points in \sRBigGainGroups.
The lowest-performing groups at 10,000 assets are \sRLowGroups.
After the oracle filter, the stand-mixer group has only \sRMixerTasks tasks and the kettle group has \sRKettleTasks, so these two groups carry little weight in the kitchen test.

\begin{table}[t]
\centering\footnotesize
\setlength{\tabcolsep}{3.4pt}
\begin{tabular}{@{}lcccccc@{}}
\toprule
\rowcolor{headrow} & & & \multicolumn{4}{c}{generated training assets} \\
\rowcolor{headrow} group & tasks & fixtures & 10 & 100 & 1k & 10k \\
\midrule
fridges & 84 & 25 & 10.7 & 31.3 & 46.8 & 44.4 \\
sinks & 47 & 24 & 5.7 & 20.6 & 17.0 & 26.2 \\
coffee machines & 26 & 19 & 11.5 & 20.5 & 37.2 & 48.7 \\
microwaves & 25 & 25 & 56.0 & 96.0 & 97.3 & 100.0 \\
ovens & 25 & 12 & 28.0 & 74.7 & 86.7 & 76.0 \\
stoves & 24 & 12 & 19.4 & 61.1 & 59.7 & 73.6 \\
toaster ovens & 24 & 19 & 38.9 & 55.6 & 88.9 & 84.7 \\
dishwashers & 19 & 11 & 40.4 & 52.6 & 68.4 & 82.5 \\
stand mixers & 4 & 4 & 0.0 & 0.0 & 25.0 & 25.0 \\
electric kettles & 1 & 1 & 0.0 & 66.7 & 100.0 & 100.0 \\

\bottomrule
\end{tabular}
\caption{\textbf{Every kitchen test group improves from 10 to 10,000 assets.}
We report mean success rates (\%) over three seeds for the checkpoints of \mainref{fig:scaling}\ofmain.}
\label{tab:s:pergroup}
\end{table}

\subsection{Failure modes}
\cref{tab:s:fail} classifies every test trial across both curves by outcome.
On the kitchen test, the fraction of trials in which no proposed grasp closes both pads on one body falls from \sRNoGraspTen\% to \sRNoGraspTenK\%.
This reduction accounts for most of the gain, while slips remain between \sRSlipMin\% and \sRSlipMax\% at every asset count.
The general test shows the same pattern: the fraction of trials with no grasp held falls from \sRGNoGraspTen\% to \sRGNoGraspTenK\%.

\cref{tab:s:oracle} evaluates the seed-0 kitchen checkpoints by replacing one policy output at a time with ground truth.
The oracle executor, which replaces both outputs, completes every task in the set by construction.
The 10,000-asset checkpoint completes \sROraclePolicyTenK\% of the tasks using its own grasps and flow.
With geometric grasps on the true geometry and its own flow, it completes \sROraclePlannerTenK\%.
With its own grasps and the true flow, it completes \sROracleFlowTenK\%.
Success with the geometric grasps stops increasing after 100 assets, but the policy's own success continues to increase.
These results suggest that the learned flow is adequate early, and that the grasp is both the main limitation and the main source of later gains.

\begin{table}[t]
\centering\footnotesize
\begin{tabular}{@{}lcccc@{}}
\toprule
\rowcolor{headrow} assets & success & no grasp held & slipped & held, too little \\
\midrule
\multicolumn{5}{@{}l}{\emph{kitchen test}} \\
10 & 20.5 & 59.1 & 16.0 & 4.3 \\
30 & 33.0 & 49.6 & 13.9 & 3.6 \\
100 & 44.0 & 38.8 & 14.7 & 2.5 \\
300 & 51.6 & 34.2 & 11.0 & 3.2 \\
1{,}000 & 55.1 & 30.9 & 11.5 & 2.5 \\
3{,}000 & 52.6 & 32.5 & 12.3 & 2.6 \\
10{,}000 & 58.1 & 24.3 & 14.8 & 2.9 \\
\midrule
\multicolumn{5}{@{}l}{\emph{general test}} \\
10 & 3.1 & 67.2 & 29.4 & 0.3 \\
100 & 27.8 & 49.2 & 22.8 & 0.3 \\
300 & 39.4 & 45.6 & 14.4 & 0.6 \\
1{,}000 & 44.4 & 39.2 & 15.3 & 1.1 \\
3{,}000 & 47.2 & 37.8 & 14.2 & 0.8 \\
10{,}000 & 50.6 & 30.3 & 18.9 & 0.3 \\

\bottomrule
\end{tabular}
\caption{\textbf{More assets mostly turn failed grasps into successes.} Outcome of every test trial (\% of tasks $\times$ seeds).}
\label{tab:s:fail}
\end{table}

\begin{table}[t]
\centering\footnotesize
\setlength{\tabcolsep}{2.4pt}
\begin{tabular}{@{}lccc@{}}
\toprule
\rowcolor{headrow} assets & policy & geometric grasps + policy flow & policy grasps + true flow \\
\midrule
10 & 20.1 & 63.1 & 38.0 \\
100 & 48.0 & 83.9 & 62.4 \\
1{,}000 & 55.2 & 81.7 & 66.3 \\
10{,}000 & 58.4 & 80.6 & 69.5 \\

\bottomrule
\end{tabular}
\caption{\textbf{Oracle decomposition} (\%, kitchen test, seed-0 checkpoints of \mainref{fig:scaling}\ofmain). Each column replaces one policy output with ground truth: geometric grasps on the true geometry, or the true flow of the part.}
\label{tab:s:oracle}
\end{table}

\subsection{A PartNet-Mobility cabinet test}
\label{sec:s:cab}
The kitchen test uses RoboCasa fixtures, while the general test excludes PartNet-Mobility's kitchen categories, which include storage furniture.
\cref{tab:s:cab} reports a separate, earlier cabinet test consisting of \sCabTasks opening tasks (\sCabDoors doors and \sCabDrawers drawers) on \sCabModels storage-furniture and table models from PartNet-Mobility~\cite{xiang2020sapien}.
The policies use the lighter network from the real-robot experiment (\cref{sec:s:real}).
We train them with the same recipe on assets from a campaign with storage-furniture and table descriptions or on kitchen-targeted assets, using one training seed per point.
The policies observe each model from a camera at its front, with the depth noise of the real-robot experiment.
These results are therefore not comparable with the tests in the main text.
The cabinet test retains all tasks, including those that the oracle executor cannot complete.
Policy success remains low, although the oracle executor opens \sCabOracleDoors\% of the doors and \sCabOracleSliders\% of the drawers.
At 300 cabinet-targeted assets, none of the proposed grasps holds in \sCabNoHold\% of the trials, indicating that the learned grasp is again the limiting factor (\cref{tab:s:fail,tab:s:oracle}).

\begin{table}[t]
\centering\footnotesize
\setlength{\tabcolsep}{3.2pt}
\begin{tabular}{@{}lcccccc@{}}
\toprule
\rowcolor{headrow} & \multicolumn{3}{c}{cabinet-targeted} & \multicolumn{3}{c}{kitchen-targeted} \\
\rowcolor{headrow} assets & all & doors & drawers & all & doors & drawers \\
\midrule
10 & 5.5 & 2.9 & 7.7 & 3.1 & 2.4 & 3.6 \\
30 & 5.2 & 1.1 & 8.6 & 3.2 & 3.1 & 3.2 \\
100 & 6.3 & 2.4 & 9.5 & 5.0 & 3.9 & 5.9 \\
300 & 8.0 & 3.9 & 11.3 & 5.8 & 4.2 & 7.2 \\

\bottomrule
\end{tabular}
\caption{\textbf{Cabinet test} (\%, one seed).}
\label{tab:s:cab}
\end{table}

\input{supp/libraries}

\subsection{The general test with a second executor}
\label{sec:s:all3}
The default executor completes almost no window or laptop tasks, even with the true motion (\cref{sec:s:policy}).
We therefore repeat the general test with the variant executor from \cref{sec:s:policy}, which adds a drag, a lift, and a push when no pinch holds.
This executor's own oracle completes \sRAllTasks of the \gTasksAll general tasks on \sRAllFixtures objects across \sRAllCats categories.
The resulting set includes \sRAllWindowTasks window tasks and \sRAllTableTasks tasks on tables.
We evaluate every policy on this set and report results for both executors side by side in \cref{tab:s:all3}.
Because the two columns use different task sets, entries in a row should not be compared across columns.

With the variant executor, our 300 assets of the general-test types lead Articraft's 300 records of the same types by \sRAllDArtTest points (95\% CI [\sRAllDArtTestLo, \sRAllDArtTestHi]).
With the default executor, these two sets perform comparably.
Above 300 assets, the scaling curve with the variant executor is flat: 10,000 assets differ from 300 by \sRAllDTenKThreeHundred points ([\sRAllDTenKThreeHundredLo, \sRAllDTenKThreeHundredHi], an interval that includes zero).
10,000 assets lead the full Articraft set of the general-test types by \sRAllDTenKArtAll points ([\sRAllDTenKArtAllLo, \sRAllDTenKArtAllHi]), as with the default executor.
The main text reports results with the default executor, which we use for all other results.

\begin{table}[t]
\centering\footnotesize
\setlength{\tabcolsep}{3pt}
\resizebox{\linewidth}{!}{%
\begin{tabular}{@{}lcc@{}}
\toprule
\rowcolor{headrow} training source & default executor & with drag, lift and push \\
\midrule
ours, general-test types, 300 & 39.4\,{\scriptsize$\pm$\,2.1} & 39.1\,{\scriptsize$\pm$\,4.1} \\
\quad 1{,}000 & 44.4\,{\scriptsize$\pm$\,4.2} & 41.0\,{\scriptsize$\pm$\,3.1} \\
\quad 3{,}000 & 47.2\,{\scriptsize$\pm$\,4.8} & 43.9\,{\scriptsize$\pm$\,2.9} \\
\quad 10{,}000 & 50.6\,{\scriptsize$\pm$\,2.1} & 42.6\,{\scriptsize$\pm$\,0.9} \\
ours, kitchen-targeted, 300 & 32.8\,{\scriptsize$\pm$\,2.9} & 26.0\,{\scriptsize$\pm$\,3.5} \\
\quad 10{,}000 & 49.7\,{\scriptsize$\pm$\,2.5} & 36.6\,{\scriptsize$\pm$\,3.1} \\
ours, untargeted, 300 & 14.4\,{\scriptsize$\pm$\,2.5} & 17.8\,{\scriptsize$\pm$\,3.4} \\
Articraft, all categories & 31.1\,{\scriptsize$\pm$\,2.4} & 22.2\,{\scriptsize$\pm$\,2.3} \\
\quad general-test types & 38.9\,{\scriptsize$\pm$\,2.1} & 30.3\,{\scriptsize$\pm$\,1.0} \\
\quad general-test types, all \gArtAllRecords & 43.1\,{\scriptsize$\pm$\,2.5} & 34.4\,{\scriptsize$\pm$\,2.4} \\
PartNet-Mobility, all categories & 21.1\,{\scriptsize$\pm$\,4.6} & 25.8\,{\scriptsize$\pm$\,3.1} \\
\midrule
ours $-$ Articraft, general-test types (300 each) & +0.6 {\scriptsize[$-$4.5, +5.8]} & +8.9 {\scriptsize[+3.7, +14.6]} \\
ours $-$ PartNet-Mobility (300 each) & +18.3 {\scriptsize[+9.2, +26.7]} & +13.3 {\scriptsize[+5.7, +20.6]} \\
ours 10{,}000 $-$ Articraft, all \gArtAllRecords & +7.5 {\scriptsize[+0.6, +14.6]} & +8.2 {\scriptsize[+2.9, +13.9]} \\

\bottomrule
\end{tabular}}
\caption{\textbf{The general test with two executors} (success, \%, mean $\pm$ s.d.\ over three seeds). The two columns show the default executor on the \gTasks tasks of the main text and the variant executor on the \sRAllTasks tasks that its own oracle completes. We train on 300 assets per source unless noted. The bottom rows report differences in points with 95\% CIs over fixtures.}
\label{tab:s:all3}
\end{table}

\subsection{Coding models and planners}
\Mainref{sec:exp:assets}\ofmain compares two coding models at the asset level.
In \cref{tab:s:coder}, we compare them at the policy level on the kitchen test.
Each model generates its own asset pool from the same descriptions, and we train policies on 10 to about 10,000 assets from that pool.
The policy trained on Gemini~4 Argon assets leads at every asset count, by \sRCoderDiffTen points at 10 assets and \sRCoderDiffTenK at 10,000 (with one training seed at 1,000 and 10,000 assets).
This lead narrows as the number of assets grows, indicating that the stronger model matters most when few assets are available.

\Cref{tab:s:coders} compares four Gemini~4 coding models at the asset level.
Each model generates code with the loop for the \sCodN descriptions from \cref{sec:s:simoff}, while we keep the planner, judges, budget, and evaluator unchanged.
Hydrogen and Argon reach a similar verified share of delivered assets (\sCodHydrogen\% \vs \sCodArgon\%), with a difference of \sCodDHydrogen points (95\% CI [\sCodDHydrogenLo, \sCodDHydrogenHi]).
Neon and Carbon have clearly smaller shares, at \sCodNeon\% and \sCodCarbon\% (\sCodDNeon and \sCodDCarbon points lower, with both intervals below zero).
Both also remain below a rerun of Argon (\sCodRerun\%).
Each of the four models still achieves a far higher verified share than Argon without the simulator (\sCodOff\%).
The smallest gain, for Carbon, is \sCodOffDMin points (95\% CI [\sCodOffDMinLo, \sCodOffDMinHi]).

We report the two planner studies in \cref{tab:s:planner}.
As a planner, Gemini~4 Argon produces valid plans less often at the planning stage, requires more re-asks, and takes longer per plan.
End to end, however, the two planners reach a similar verified share of assets (difference of \sPlanGoodDiff points, 95\% CI [\sPlanGoodLo, \sPlanGoodHi]).

\begin{table}[t]
\centering\footnotesize
\setlength{\tabcolsep}{3pt}
\begin{tabular}{@{}lcccc@{}}
\toprule
\rowcolor{headrow} & main & Gemini 4 & Gemini 3.8 & \\
\rowcolor{headrow} assets & campaign & Argon & Flash & difference \\
\midrule
10 & 20.5\,{\scriptsize$\pm$\,1.8} & 33.6\,{\scriptsize$\pm$\,0.2} & 18.3\,{\scriptsize$\pm$\,1.9} & +15.3 {\scriptsize[+10.1, +21.0]} \\
100 & 44.0\,{\scriptsize$\pm$\,5.6} & 44.8\,{\scriptsize$\pm$\,0.7} & 37.6\,{\scriptsize$\pm$\,0.7} & +7.2 {\scriptsize[+2.7, +11.8]} \\
1{,}000 & 55.1\,{\scriptsize$\pm$\,1.3} & 57.3$^\dagger$ & 52.0$^\dagger$ & +5.4 \\
10{,}000 & 58.1\,{\scriptsize$\pm$\,1.6} & 59.1$^\dagger$ & 54.8$^\dagger$ & +4.3 \\

\bottomrule
\end{tabular}
\caption{\textbf{The stronger coding model leads most when assets are few} (success, \%, kitchen test). \emph{Main campaign} shows the kitchen curve of \mainref{fig:scaling}\ofmain over three seeds. The two model columns use assets written from the same descriptions by one model only. In the largest row, each of these columns uses its model's whole pool of just under 10,000 assets. Here, $\pm$ denotes the sample standard deviation over three training seeds of the same draw. We report the difference with its 95\% fixture-bootstrap interval, and $^\dagger$ marks entries with one seed.}
\label{tab:s:coder}
\end{table}

\begin{table*}[t]
\centering\footnotesize
\begin{tabular}{@{}lrrrrrrr@{}}
\toprule
\rowcolor{headrow} coding model & verified & operable & plausible & round~0 & USD & $-$ main text [95\% CI] & $-$ simulator off [95\% CI] \\
\midrule
Gemini 4 Argon, main text & 51.0 & 56.5 & 81.0 & 50.0 & 5.33 & -- & $+$43.5 {\scriptsize[$+$36.5, $+$51.0]} \\
Gemini 4 Argon, rerun & 46.0 & 52.0 & 72.0 & 44.5 & 10.82 & $-$5.0 {\scriptsize[$-$12.5, $+$2.5]} & $+$38.5 {\scriptsize[$+$31.0, $+$45.5]} \\
Gemini 4 Hydrogen & 50.0 & 56.0 & 80.0 & 42.5 & 10.99 & $-$1.0 {\scriptsize[$-$8.0, $+$6.0]} & $+$42.5 {\scriptsize[$+$35.5, $+$49.5]} \\
Gemini 4 Neon & 35.0 & 43.5 & 72.0 & 32.0 & -- & $-$16.0 {\scriptsize[$-$23.0, $-$9.0]} & $+$27.5 {\scriptsize[$+$21.0, $+$34.0]} \\
Gemini 4 Carbon & 33.5 & 42.5 & 72.0 & 31.5 & 8.83 & $-$17.5 {\scriptsize[$-$25.0, $-$10.0]} & $+$26.0 {\scriptsize[$+$19.0, $+$33.0]} \\
\midrule
Gemini 4 Argon, simulator off & 7.5 & 26.0 & 23.5 & 29.5 & 5.75 & $-$43.5 {\scriptsize[$-$51.0, $-$36.5]} & -- \\

\bottomrule
\end{tabular}
\caption{\textbf{Every Gemini~4 coding model yields far more verified assets with the loop than Argon without the simulator.} Delivered assets (\%) for the \sCodN descriptions in \cref{sec:s:simoff}, with only the coding model varying. \emph{Operable}: by some method in the portfolio. \emph{Plausible}: structurally plausible. \emph{Round~0}: verified in round~0. \emph{USD}: list price of all model calls per run. This price depends on how much input the API served from its cache, which differed between periods. These prices are therefore comparable only across runs made at the same time. No list price was recorded for Neon. The last two columns report the verified share minus that of the main-text run and of simulator off, paired over descriptions, with 95\% intervals. Runs lost to provider errors in the first pass were rerun (Hydrogen \sCodHydrogenResumed, Neon \sCodNeonResumed, Carbon \sCodCarbonResumed).}
\label{tab:s:coders}
\end{table*}

\begin{table}[t]
\centering\footnotesize
\setlength{\tabcolsep}{3pt}
\resizebox{\linewidth}{!}{%
\begin{tabular}{@{}lcccccc@{}}
\toprule
\rowcolor{headrow} planner & plans & valid \% & re-asked \% & parts & joints & s / plan \\
\midrule
Gemini 3.8 Flash & 120 & 97.5 & 24.2 & 8 & 5 & 137 \\
Gemini 4 Argon & 120 & 89.2 & 39.2 & 10 & 5 & 412 \\

\midrule
\rowcolor{headrow} end to end & runs & passed \% & by clock \% & min & verified \% & operable \% \\
\midrule
Gemini 4 Argon & 150 & 54.7 & 35.3 & 78 & 62.8 & 67.9 \\
Gemini 3.8 Flash & 150 & 46.0 & 49.3 & 168 & 62.0 & 63.5 \\

\bottomrule
\end{tabular}}
\caption{\textbf{Planner studies.} Top: planning stage only on the same saved inputs, with medians for parts, joints, and seconds. Bottom: \sPlanEtoE descriptions run end to end with Gemini~4 Argon as the coding model. Verified and operable are reported on the \planPaired delivered in both arms.}
\label{tab:s:planner}
\end{table}

\subsection{Loop statistics}
\cref{tab:s:loop} tracks the controlled campaign round by round.
Most of the gain occurs in the first two refinement rounds, after which the share of runs verified so far changes only slightly.
As a result, runs stopped by the time budget lose little.
Gemini~4 Argon passes and stops early in \sLoopStopPassGFour\% of the runs, and Gemini~3.8 Flash does so in \sLoopStopPassFlashEight\% (\cref{tab:s:stop}).
Most other runs end when they reach the time budget.
The repair counts in \cref{tab:s:stop} show why plausibility is part of the verified label.
Among tasks that fail in round~0, Gemini~3.8 Flash passes more with an edit rejected by the structure judgement than with a plausible one.
Rounds with a rejected edit do not count as verified (\cref{sec:s:guardstats}).
\cref{tab:s:loopfail} shows why tasks fail: most failing tasks have no collision-free start pose for the strict hand.
Access to the grip feature is therefore the main problem the loop works on.

\begin{table*}[t]
\centering\footnotesize
\begin{tabular}{@{}lccccccc@{}}
\toprule
\rowcolor{headrow} round & 0 & 1 & 2 & 3 & 4 & 5 & 6 \\
\midrule
\multicolumn{8}{@{}l}{\emph{Gemini 4 Argon} (987 runs)} \\
runs still refining & 987 & 694 & 512 & 273 & 86 & 32 & 18 \\
verified so far (\%) & 54.4 & 62.9 & 65.5 & 66.7 & 67.1 & 67.1 & 67.3 \\
operable so far (\%) & 54.4 & 65.9 & 68.4 & 70.1 & 70.5 & 70.5 & 70.7 \\
delivered here (\%) & 44.0 & 23.2 & 19.6 & 9.3 & 2.9 & 0.8 & 0.2 \\
\midrule
\multicolumn{8}{@{}l}{\emph{Gemini 3.8 Flash} (988 runs)} \\
runs still refining & 988 & 860 & 702 & 311 & 33 & 7 & 2 \\
verified so far (\%) & 33.9 & 38.3 & 41.3 & 42.0 & 42.1 & 42.1 & 42.1 \\
operable so far (\%) & 33.9 & 43.2 & 48.2 & 49.1 & 49.2 & 49.2 & 49.2 \\
delivered here (\%) & 37.6 & 28.7 & 23.0 & 9.8 & 0.9 & 0.0 & 0.0 \\

\bottomrule
\end{tabular}
\caption{\textbf{The loop round by round} on the same 1,000 descriptions. \emph{So far} means a run has reached such a round by the given round, and \emph{delivered here} gives the share of runs whose delivered round is the given round.}
\label{tab:s:loop}
\end{table*}

\begin{table}[t]
\centering\footnotesize
\begin{tabular}{@{}>{\raggedright\arraybackslash}p{0.585\linewidth}cc@{}}
\toprule
\rowcolor{headrow} & Gemini 4 & Gemini 3.8 \\
\rowcolor{headrow} runs (\%) or counts & Argon & Flash \\
\midrule
\multicolumn{3}{@{}l}{\emph{why the run stopped}} \\
passed every test and the judge & 46.4 & 24.3 \\
180-minute clock (provider errors included) & 50.9 & 74.7 \\
six refinement rounds & 1.7 & 0.2 \\
a round changed nothing & 1.0 & 0.8 \\
other / not recorded & 0.0 & 0.0 \\
\midrule
rounds per run (mean) & 2.6 & 2.9 \\
minutes per run, provider errors excluded (median) & 176 & 158 \\
round-0 failing tasks fixed plausibly & 285 & 240 \\
round-0 failing tasks fixed by an implausible edit & 168 & 403 \\
round-0 failing tasks never fixed & 639 & 1,241 \\

\bottomrule
\end{tabular}
\caption{\textbf{Stop reasons and repairs} in the controlled campaign.}
\label{tab:s:stop}
\end{table}

\begin{table*}[t]
\centering\footnotesize
\begin{tabular}{@{}llccccccc@{}}
\toprule
\rowcolor{headrow} & & & & \multicolumn{5}{c}{share of failing tasks (\%) by the strict hand's first failure note} \\
\rowcolor{headrow} coding model & round & tasks & failing \% & no access & blocked / jammed & too heavy / stiff & slips & other \\
\midrule
Gemini 4 Argon & 0 & 8,321 & 14.0 & 88.5 & 4.0 & 2.4 & 2.9 & 2.2 \\
 & 1 & 6,193 & 17.1 & 89.2 & 2.8 & 3.5 & 2.6 & 1.9 \\
 & 2 & 4,405 & 17.1 & 88.8 & 3.2 & 2.9 & 3.3 & 1.7 \\
 & 3 & 2,204 & 18.7 & 87.7 & 4.4 & 2.2 & 4.4 & 1.5 \\
\midrule
Gemini 3.8 Flash & 0 & 8,176 & 23.4 & 85.6 & 4.6 & 2.5 & 3.6 & 3.8 \\
 & 1 & 7,027 & 24.9 & 85.8 & 4.4 & 3.7 & 2.9 & 3.2 \\
 & 2 & 5,675 & 25.7 & 85.1 & 5.2 & 3.1 & 3.4 & 3.2 \\
 & 3 & 2,392 & 25.4 & 87.3 & 4.6 & 1.8 & 1.8 & 4.4 \\

\bottomrule
\end{tabular}
\caption{\textbf{Why tasks fail} in each round among the runs still refining. A task fails when no method in the portfolio completes it.}
\label{tab:s:loopfail}
\end{table*}

\subsection{Which round to deliver}
\label{sec:s:reselect}
Each run produces round~0 and up to \sRounds refinement rounds, and the pipeline selects the delivered round by the judge's score (\cref{sec:s:loopset}).
The evaluator scores every round of every run in the controlled campaign (\aTSelRunsGFour runs for Gemini~4 Argon and \aTSelRunsFlashEight for Gemini~3.8 Flash).
With these per-round scores, we can replay other delivery rules without generating anything new.
\cref{tab:s:reselect} reports the change in the verified rate that each rule would yield.

One alternative rule delivers the first round that passes the loop's own simulator tests, or the last round when none passes.
This rule raises the verified rate of Gemini~4 Argon from \aTSelDelivGFour\% to \aTSelFirstGFour\% (\aTSelFirstDiffGFour points, [\aTSelFirstLoGFour, \aTSelFirstHiGFour]).
For Gemini~3.8 Flash, the change is \aTSelFirstDiffFlashEight points ([\aTSelFirstLoFlashEight, \aTSelFirstHiFlashEight]).
The verified rates reported in the main text are therefore conservative.
All simulator-in-the-loop arms in the main text use the same delivery rule, so we compare them under a single rule.
Switching to this alternative rule would widen the gap between the two coding models.

\begin{table}[t]
\centering\footnotesize
\setlength{\tabcolsep}{3pt}
\resizebox{\linewidth}{!}{%
\begin{tabular}{@{}lcc@{}}
\toprule
\rowcolor{headrow} delivery rule & Gemini~4 Argon & Gemini~3.8 Flash \\
\midrule
first round passing the loop's tests, else the last & +5.9 [+4.1, +7.8] & +1.3 [$-$0.2, +2.8] \\
last round passing the loop's tests, else the last & +5.0 [+3.1, +6.8] & +0.9 [$-$0.5, +2.4] \\

\bottomrule
\end{tabular}}
\caption{\textbf{Delivering the first round that passes the loop's tests would raise the verified rate of Gemini~4 Argon.} We report the change in the verified rate (points, 95\% interval over runs) relative to the delivered round (\aTSelDelivGFour\% and \aTSelDelivFlashEight\%, \mainref{sec:exp:assets}\ofmain). We compute these changes by replaying each rule on the per-round evaluator scores from the controlled campaign. The levels for round~0 and the best round are in \cref{tab:s:loop}.}
\label{tab:s:reselect}
\end{table}

\subsection{Cost}
\cref{tab:s:cost} reports the cost of every generation call in the controlled campaign (planner, coding agent, and judges).
We include failed and timed-out calls and exclude the benchmark's own scoring.
We price Gemini~4 Argon at its list rates on the run dates (introductory rates): \$2.00 per 1M input tokens, \$0.10 per 1M cached tokens, and \$10.00 per 1M output tokens including thinking.
The corresponding rates for Gemini~3.8 Flash are \$0.75, \$0.075, and \$3.75.
For other models, we use the per-call prices recorded by the harness.

The two coding models incur similar costs per description: the median difference is \$\sCostPairedDiff over \sCostPairedN pairs, and Gemini~4 Argon is cheaper on \sCostGFourCheaper.
Gemini~3.8 Flash makes more calls and consumes more than three times as many input tokens, most of which are cached.
Because Gemini~4 Argon delivers more verified assets, the cost per verified delivered asset is \$\sCostPerGoodGFour with Gemini~4 Argon and \$\sCostPerGoodFlashEight with Gemini~3.8 Flash.
On the \simoffN descriptions in \cref{sec:s:simoff}, a run has a similar cost with and without the simulator (\$\simoffUsdOn \vs \$\simoffUsdOff).
The resulting cost per verified asset is \$\simoffUsdGoodOn with the simulator and \$\simoffUsdGoodOff without it.

\begin{table}[t]
\centering\footnotesize
\begin{tabular}{@{}lcc@{}}
\toprule
\rowcolor{headrow} & Gemini 4 Argon & Gemini 3.8 Flash \\
\midrule
descriptions & 1,000 & 1,000 \\
calls (median) & 164 & 253 \\
input M tokens, cached (median) & 8.2 (7.1) & 27.2 (24.6) \\
output M tokens (median) & 0.25 & 0.45 \\
minutes (median) & 176 & 158 \\
\$ per description, p10 & 1.30 & 1.45 \\
\$ per description, median & 5.08 & 5.89 \\
\$ per description, p90 & 9.79 & 7.37 \\
\$ per description, mean & 5.32 & 5.23 \\
\$ per verified delivered asset & 9.49 & 15.05 \\

\bottomrule
\end{tabular}
\caption{\textbf{Generation cost} on the same 1,000 descriptions, at list prices on the run dates. Output tokens include thinking. \emph{Per verified delivered asset} = total cost / number of verified delivered assets.}
\label{tab:s:cost}
\end{table}

\subsection{Three gates}
\label{sec:s:gates}
\Mainref{sec:exp:assets}\ofmain asks whether a check without physics would have caught the failures that the simulator finds.
Here we describe the setup and report the full numbers.

\paragraph{Assets and reference.}
We evaluate the assets from the controlled campaign (\mainref{sec:exp:assets}\ofmain), generated from the same 1,000 descriptions by Gemini~4 Argon and by Gemini~3.8 Flash.
From each run, we take round~0 and the delivered round, yielding \sGatesAssets assets in total; a round that is both is counted once.
A task is one joint in one direction, and it fails when no method in the evaluator's portfolio (\cref{tab:s:portfolio}) completes it.

\paragraph{Static geometry.}
The harness runs five static gates on every round.
The first three are a connectivity check for floating parts, a kinematic sweep that samples joint poses and reports overlapping parts, and a URDF lint.
The remaining two compare the motion direction of each joint and the part sizes against the plan.
The \emph{3 gates} variant uses only the first three.
A gate flags a task when it reports an error on that joint or on the part the joint moves.

\paragraph{Critic.}
As the critic, Gemini~4 Argon (\texttt{gemini-4-argon}, thinking level high, temperature 1.0) inspects the two images that the harness renders for each round.
These images are a contact sheet of several views at rest and an articulation sheet with every joint at its limits.
For each task, the critic decides whether any tool in the portfolio could complete it and names the problem when none could.
The median call uses \sGatesThoughts thinking tokens.
We give the critic the following instruction:
\begin{quote}\footnotesize\itshape
You inspect a 3D model of an articulated product that will be used as a robot-simulation asset. You get a contact sheet (several views at rest) and an articulation sheet (each joint at its limits), plus the list of moving joints. For EACH joint and direction asked, decide from the pictures alone whether a robot could perform it with ANY of these tools, working from outside the object: a parallel-jaw gripper (fingers 2 cm wide, opening up to 8 cm; also available with slim long fingers or with a 14 cm opening), pushing with closed fingertips, or a 4 cm suction cup that holds at most 75 N. The robot may open other parts first, and it may push or pull with at most 100 N (3 N*m on knobs). The task succeeds when the moving part travels through most of its range without jamming on anything. Be concrete about the problem you see. JSON only.

\end{quote}
We compute 95\% percentile confidence intervals from 2,000 bootstrap draws over descriptions.
Resampling keeps all tasks of a description together across both of its rounds and, in the pooled row, across both coding models.

\begin{table*}[t]
\centering\footnotesize
\renewcommand{\arraystretch}{1.12}
\setlength{\tabcolsep}{4.2pt}
\begin{tabular}{@{}lrrcccccccc@{}}
\toprule
\rowcolor{headrow} & & & \multicolumn{5}{c}{share of simulator failures flagged (\%)} & \multicolumn{3}{c}{false alarms (\%)} \\
\rowcolor{headrow} assets & tasks & failures & 3 gates & geometry & critic & either & only sim. & geometry & critic & either \\
\midrule
pooled & 25,680 & 4,716 & 35.8 & 38.5 & 40.6 & 59.1 & \textbf{40.9} & 21.3 & 11.8 & 29.6 \\
\quad 95\% CI & & & & {\scriptsize[35.2, 42.2]} & {\scriptsize[37.5, 43.8]} & {\scriptsize[55.7, 62.3]} & {\scriptsize[37.7, 44.3]} & {\scriptsize[19.3, 23.4]} & {\scriptsize[10.7, 12.8]} & \\
Gemini 4 Argon & 12,786 & 1,745 & 34.0 & 36.7 & 44.6 & 60.3 & \textbf{39.7} & 16.6 & 12.2 & 26.1 \\
\quad 95\% CI & & & & {\scriptsize[31.5, 41.8]} & {\scriptsize[39.5, 49.9]} & {\scriptsize[55.2, 65.2]} & {\scriptsize[34.8, 44.8]} & {\scriptsize[14.7, 18.7]} & {\scriptsize[10.9, 13.6]} & \\
Gemini 3.8 Flash & 12,894 & 2,971 & 36.9 & 39.6 & 38.3 & 58.5 & \textbf{41.5} & 26.5 & 11.3 & 33.4 \\
\quad 95\% CI & & & & {\scriptsize[35.3, 43.6]} & {\scriptsize[34.5, 42.0]} & {\scriptsize[54.4, 62.5]} & {\scriptsize[37.5, 45.6]} & {\scriptsize[23.8, 29.2]} & {\scriptsize[10.0, 12.6]} & \\
\midrule
delivered rounds & 15,846 & 2,658 & 31.8 & 34.5 & 40.1 & 55.6 & \textbf{44.4} & 16.3 & 11.4 & 24.9 \\
round 0 & 16,182 & 3,021 & 41.0 & 43.8 & 42.0 & 63.4 & \textbf{36.6} & 25.8 & 11.7 & 33.6 \\

\bottomrule
\end{tabular}
\caption{\textbf{Three gates.} \emph{Failures}: tasks that no method in the portfolio completes in simulation. \emph{3 gates}: connectivity, sweep, and lint only. \emph{geometry}: all five static gates. \emph{either}: geometry or critic. \emph{only sim.}: flagged by neither. \emph{False alarms}: share of tasks completed by the simulator that a check flags.}
\label{tab:s:gates}
\end{table*}

\paragraph{Results.}
\cref{tab:s:gates} presents the full numbers.
The share of failures found only by the simulator is similar for the two coding models.
This share is higher on the delivered rounds (\sGatesOnlySimDeliv\%) than on round~0 (\sGatesOnlySimRoundZero\%), and the geometry gates account for most of the change.
These gates flag \sGatesGeoRoundZero\% of failures on round~0 and \sGatesGeoDeliv\% of failures on the delivered rounds, while the critic stays near 40\%.
The static gates also run in the loop and return their reports to the coding model.
This suggests that the loop first removes failures that static geometry can flag, and that what remains after refinement is harder to detect without physics.

\cref{tab:s:gates_cat} breaks down the simulator failures by the first note of the strict gripper.
In \sGatesNoAccessPct\% of these failures, the hand finds no collision-free pose at the part.
Blocked or jammed parts are the easiest to detect: the geometry gates flag \sGatesBlockedGeo\%, and the critic flags \sGatesBlockedVlm\%.
Slips are the hardest for the critic (\sGatesSlipsVlm\%), since they depend on contact and friction that a rendering does not show.
The three smallest categories have fewer than 160 failures each, so their shares are uncertain.

False alarms are disagreements with the simulator.
\cref{tab:s:gates_ex} shows three failures that only the simulator finds and one false alarm from each cheaper check.
In the critic's false alarm, the coding model had fixed the collision in round~1, but the critic still reports it.

\begin{table}[t]
\centering\footnotesize
\setlength{\tabcolsep}{4pt}
\begin{tabular}{@{}lrccc@{}}
\toprule
\rowcolor{headrow} strict gripper's first note & failures & geometry & critic & only sim. \\
\midrule
no access & 3,678 & 37.9 & 41.5 & 40.7 \\
other & 654 & 35.3 & 39.8 & 44.3 \\
slips & 154 & 48.7 & 18.2 & 46.8 \\
too heavy / stiff & 133 & 49.6 & 33.8 & 31.6 \\
blocked / jammed & 97 & 53.6 & 57.7 & 27.8 \\

\bottomrule
\end{tabular}
\caption{\textbf{Simulator failures by category}, grouped by the first note of the strict gripper (pooled, \% of each category).}
\label{tab:s:gates_cat}
\end{table}

\begin{table*}[t]
\centering\scriptsize
\renewcommand{\arraystretch}{1.15}
\begin{tabular}{@{}l>{\raggedright\arraybackslash}p{0.25\linewidth}>{\raggedright\arraybackslash}p{0.22\linewidth}>{\raggedright\arraybackslash}p{0.33\linewidth}@{}}
\toprule
\rowcolor{headrow} case & object: joint, direction & simulator (first note of the strict gripper) & cheaper checks \\
\midrule
only the simulator & trash compactor: \texttt{compactor\_ram\_stroke}, close & needs 408 N at the grasp (an arm sustains $\sim$100 N) & geometry: no error; critic: operable \\
only the simulator & double wall oven: \texttt{lower\_rack\_slide}, close & blocked by lower\_telescopic\_guide along the stroke & geometry: no error; critic: operable \\
only the simulator & air fryer with pullout basket: \texttt{SledSlide}, open & no collision-free start pose for the gripper at this part & geometry: no error; critic: operable \\
critic false alarm & sandwich maker: \texttt{chassis\_to\_door}, open & completed & critic: The top bar and lower plates of front\_door sit behind the protruding handles and arms of left\_sandwich\_cage and right\_sandwich\_cage, so pivoting the door open causes it to collide with the sandwich cages. \\
geometry false alarm & steam wall oven: \texttt{chassis\_to\_warming\_drawer}, open & completed & joint sweep: links 'main\_door$|$warming\_drawer' overlap in 3 of the sampled poses (worst 8.6 mm at chassis\_to\_main\_door=1.57) \\

\bottomrule
\end{tabular}
\caption{\textbf{Examples} of simulator-only failures and false alarms from the delivered rounds, quoted from the result files.}
\label{tab:s:gates_ex}
\end{table*}

\subsection{Simulator off}
\label{sec:s:simoff}
\Mainref{sec:exp:assets}\ofmain switches the simulator off and codes \sSimoffN descriptions again.
Here we detail the setup and report the full numbers.

\paragraph{Setup.}
We randomly sample the \sSimoffN descriptions (seed 20261103) from the 1,000 kitchen descriptions in the controlled campaign.
Gemini~4 Argon codes each description twice: once with the simulator on, as in the controlled campaign, and once with the simulator off (\mainref{tab:quality}a\ofmain).
Everything else is the same in both arms: the harness version, Gemini~3.8 Flash as the planner, Gemini~4 Argon as the loop judge, and the evaluator.
Both arms also allow up to six refinement rounds and 180 minutes per run.
With the simulator off:
1)~The coding session has no simulator tool (its tools are build, connectivity, contract, reference comparison, cross sections, isolation, joint sweep, measurement, and renders).
2)~We remove the physics rules: the coding prompt has no physics section, and the planner (the same model as with the simulator on) receives no physics rules.
3)~No simulator test runs between rounds, so no simulator report reaches the coding model.
4)~The structure guard, the gripper test, and the end-effector coverage test are off.
5)~The loop does not stop on a pass, since there is none, and instead delivers the round with the highest judge score.
The physical declaration (masses, springs, and mounting) is written after generation by the same call and model as with the simulator on.
The evaluator's MuJoCo export therefore reads declared physics in both arms, while the simulator-off coding model never sees this declaration.
One simulator-off run wrote no program and counts as not verified.
All differences are paired over descriptions, with 95\% intervals from 10,000 bootstrap draws.

\begin{table}[t]
\centering\footnotesize
\renewcommand{\arraystretch}{1.12}
\setlength{\tabcolsep}{3.4pt}
\begin{tabular}{@{}lrrr@{}}
\toprule
\rowcolor{headrow} & sim on & sim off & off $-$ on [95\% CI] \\
\midrule
\multicolumn{4}{@{}l}{\emph{rates (\%)}} \\
delivered verified & 51.0 & 7.5 & $-$43.5 {\scriptsize[$-$51.0, $-$36.5]} \\
delivered operable, any method & 56.5 & 26.0 & $-$30.5 {\scriptsize[$-$38.0, $-$23.0]} \\
delivered operable, strict hand & 25.5 & 10.0 & $-$15.5 {\scriptsize[$-$21.5, $-$10.0]} \\
delivered structurally plausible & 81.0 & 23.5 & $-$57.5 {\scriptsize[$-$65.0, $-$50.0]} \\
round 0 verified & 50.0 & 29.5 & $-$20.5 {\scriptsize[$-$28.5, $-$13.0]} \\
verified in any round & 61.5 & 31.0 & $-$30.5 {\scriptsize[$-$38.5, $-$23.0]} \\
\multicolumn{4}{@{}l}{\emph{per run (mean)}} \\
cost (\$) & 5.33 & 5.75 & +0.42 {\scriptsize[$-$0.12, +0.94]} \\
minutes & 132 & 109 & $-$23 {\scriptsize[$-$33, $-$14]} \\
rounds & 2.7 & 5.2 & +2.5 {\scriptsize[+2.3, +2.8]} \\
\multicolumn{4}{@{}l}{\emph{all runs}} \\
\$ per verified delivered asset & 10.45 & 76.61 & \\

\bottomrule
\end{tabular}
\caption{\textbf{Simulator off}, paired on \sSimoffN descriptions coded by Gemini~4 Argon. Cost is reported at list price.}
\label{tab:s:simoff}
\end{table}

\begin{table}[t]
\centering\footnotesize
\setlength{\tabcolsep}{4pt}
\begin{tabular}{@{}lccccccc@{}}
\toprule
\rowcolor{headrow} round & 0 & 1 & 2 & 3 & 4 & 5 & 6 \\
\midrule
with the simulator & 50.0 & 58.5 & 59.5 & 61.0 & 61.0 & 61.0 & 61.5 \\
without & 29.5 & 30.0 & 30.5 & 31.0 & 31.0 & 31.0 & 31.0 \\

\bottomrule
\end{tabular}
\caption{\textbf{Runs with a verified round so far (\%)}, by refinement round, with and without the simulator.}
\label{tab:s:simoff_curve}
\end{table}

\begin{table}[t]
\centering\footnotesize
\begin{tabular}{@{}lrr@{}}
\toprule
\rowcolor{headrow} first note of the strict gripper & sim on & sim off \\
\midrule
no access & 216 & 470 \\
blocked / jammed & 3 & 26 \\
too heavy / stiff & 2 & 13 \\
slips & 3 & 7 \\
other & 6 & 31 \\
\midrule
tasks of the delivered assets & 1,662 & 1,580 \\

\bottomrule
\end{tabular}
\caption{\textbf{Tasks of the delivered assets that no method of the portfolio completes}, grouped by the category of the strict gripper's first failure note.}
\label{tab:s:simoff_cat}
\end{table}

\paragraph{Results.}
\cref{tab:s:simoff} gives the full numbers, \cref{tab:s:simoff_curve} tracks the share of runs with a verified round after each round, and \cref{tab:s:simoff_cat} breaks down the failures of the delivered assets.
Part of the drop in the verified share comes from a loss of structural plausibility.
Without the structure guard, rounds driven by the visual judge drift from round~0, and only \simoffRealOff\% of the delivered assets remain structurally plausible.
Even the best round of a run is verified in only \simoffAnyOff\% of simulator-off runs, \vs \simoffAnyOn\% with the simulator on.
Round~0 is structurally plausible by construction, but its verified share already differs (\simoffRZeroOff\% \vs \simoffRZeroOn\%).
This difference is what the simulator tool and the physics rules contribute before any simulator report comes back.
Without the simulator, the loop executes about twice as many rounds after round~0, yet adds almost no runs with a verified round.
Further rounds add \simoffLoopGainOff points to the share of runs with a verified round, \vs \simoffLoopGainOn with simulator reports.
The delivered simulator-off assets fail mostly because the gripper finds no access to the part, as with the simulator on, but more than twice as often.
We also evaluate the end-effectors of \cref{sec:s:ee} on the door and slider tasks of the delivered assets (\sSimoffEeTasksOn tasks with the simulator, \sSimoffEeTasksOff without).
Every end-effector operates fewer tasks without the simulator: \sSimoffEeJawOff\% \vs \sSimoffEeJawOn\% (off $-$ on \sSimoffEeJawDiff) for the parallel jaw, and \sSimoffEeSuctionOff\% \vs \sSimoffEeSuctionOn\% (\sSimoffEeSuctionDiff) for the suction cup.
The LEAP Hand, which neither arm used during generation, operates \sSimoffEeHandOff\% \vs \sSimoffEeHandOn\% (\sSimoffEeHandDiff).
Across these end-effectors, the share of tasks operated by at least one is \sSimoffEeAnyOff\% \vs \sSimoffEeAnyOn\% (\sSimoffEeAnyDiff).

\subsection{The simulator loop at the policy level}
\label{sec:s:p3}
As \cref{sec:s:simoff} shows, the simulator makes the delivered assets operable.
We ask whether this gain transfers to the policy.
For the same \sSimoffN descriptions, we train the policy of \mainref{sec:method:policy}\ofmain on all delivered assets in each arm, verified or not.
We use the pipeline, recipe, and executor of the scaling curve (\sTrainSteps steps, \sPtSeeds seeds) and evaluate the policy on the \kTasks tasks of the kitchen test.
The policy trained on simulator-on assets reaches \sRPtOn\% success, compared with \sRPtOff\% without the simulator (\cref{tab:s:p3}).
This is \sRPtDiff points higher (95\% CI [\sRPtDiffLo, \sRPtDiffHi]), with the lower bound just above zero.
Both arms yield training data from nearly the same number of assets: \sPtAssetsOn with the simulator and \sPtAssetsOff without.
The policy gain therefore does not come from a larger asset count.
Instead, it reflects what the loop adds on top of the label pipeline shared by both arms.
That pipeline keeps only grasps that opened a joint in simulation (\cref{sec:s:policy}), so an asset not verified by the evaluator still contributes its working joints.

\begin{table}[t]
\centering\footnotesize
\setlength{\tabcolsep}{3.4pt}
\begin{tabular}{@{}lccc@{}}
\toprule
\rowcolor{headrow} arm & with data & test success & on $-$ arm \\
\midrule
simulator on & \sPtAssetsOn & 51.9\,{\scriptsize$\pm$\,1.0} & -- \\
simulator off & \sPtAssetsOff & 47.6\,{\scriptsize$\pm$\,2.0} & +4.3 {\scriptsize[+0.2, +8.5]} \\

\bottomrule
\end{tabular}
\caption{\textbf{With the same number of assets, simulator-on assets train a better policy.} Kitchen test success (\%, mean $\pm$ s.d.\ over \sPtSeeds seeds) for the policy trained on all delivered assets from the \sSimoffN descriptions in \cref{sec:s:simoff}. \emph{With data}: delivered assets that yield training data. Brackets: 95\% interval, paired over tasks, from a bootstrap over the \kFixtures test fixtures.}
\label{tab:s:p3}
\end{table}

\subsection{Which feedback matters}
\label{sec:s:b5}
Which part of the loop's feedback leads to verified delivered assets?
We remove one part at a time and have Gemini~4 Argon code the \sBfN descriptions from \cref{sec:s:simoff} again.
1)~\emph{Pass/fail only}: every simulator report reaches the LLM as one line (PASS or FAIL) in the refinement prompt, the loop judge, and the simulator tool of the coding session.
We also move the detailed reports out of the workspace.
2)~\emph{No end-effector test}: the end-effector coverage test does not run between rounds or in the coding session.
The asset is still loaded, checked for contacts at rest, and driven to both limits of every joint, while the structure guard remains active.
3)~\emph{No structure guard}: the guard never runs, and every simulator test stays.
The prompts, planner, judges, stop rule, and budget from \cref{sec:s:simoff} are unchanged.
We compare each ablation with a same-period rerun of the full loop, which verifies \sBfRerun\% of the delivered assets (\cref{tab:s:b5}).
In this rerun, \sBfRerunNoDl of the \sBfN runs have no evaluated delivered round and count as not verified.
On its \sBfRerunEvalN runs with an evaluated delivered round, the rerun verifies \sBfRerunEvalPct\%, compared with \sBfOn\% for the main-text run, where every run has one.
The spread between the two runs of the full loop is far below the ablation effects (\sBfDropMin to \sBfDropMax points).
All differences are paired over descriptions, with 95\% intervals from 10,000 bootstrap draws.

\begin{table}[t]
\centering\footnotesize
\setlength{\tabcolsep}{3pt}
\resizebox{\linewidth}{!}{%
\begin{tabular}{@{}lrrrrr@{}}
\toprule
\rowcolor{headrow} arm & verified & operable & plausible & rounds & arm $-$ rerun [95\% CI] \\
\midrule
simulator on, main text & 51.0 & 56.5 & 81.0 & 2.65 & -- \\
simulator on, rerun & 46.0 & 52.0 & 72.0 & 2.94 & -- \\
\midrule
pass/fail only & 30.5 & 34.5 & 70.5 & 2.56 & $-$15.5 {\scriptsize[$-$23.5, $-$7.5]} \\
no end-effector test & 31.5 & 33.5 & 82.5 & 2.65 & $-$14.5 {\scriptsize[$-$21.5, $-$7.5]} \\
no structure guard & 22.5 & 52.5 & 42.5 & 2.87 & $-$23.5 {\scriptsize[$-$31.5, $-$15.5]} \\

\bottomrule
\end{tabular}}
\caption{\textbf{Removing any one part of the loop's feedback lowers the share of verified assets.} Results on delivered assets (\%) for the \sBfN descriptions from \cref{sec:s:simoff}, coded by Gemini~4 Argon. \emph{Operable}: by some method in the portfolio. \emph{Plausible}: structurally plausible. \emph{Rounds}: mean per run. Last column: verified share minus that of the rerun, paired over descriptions, with its 95\% interval. A run without an evaluated delivered round counts as not verified (\sBfRerunNoDl, \sBfBinaryNoDl, \sBfNogripNoDl, and \sBfNoguardNoDl runs for the rerun and the three ablations, respectively).}
\label{tab:s:b5}
\end{table}

\paragraph{Results.}
Removing any one part of the feedback lowers the verified share by \sBfDropMin to \sBfDropMax points relative to the rerun, and every interval lies below zero (\cref{tab:s:b5}).
Each part acts on a different property of the asset.
With pass/fail feedback instead of detailed reports, fewer delivered assets have every joint reach both limits (\sBfBinaryJoint\% \vs \sBfRerunJoint\%), and fewer are operable (\sBfBinaryOp\% \vs \sBfRerunOp\%).
Without the end-effector test, the joints reach their limits as often (\sBfNogripJoint\% \vs \sBfRerunJoint\%), but only \sBfNogripOp\% of the assets are operable.
Without the structure guard, the assets are as operable as in the rerun (\sBfNoguardOp\% \vs \sBfRerunOp\%), but only \sBfNoguardReal\% remain structurally plausible (\vs \sBfRerunReal\%).

\input{supp/realrobot}
\input{supp/base5}

\section{Qualitative results}
\label{sec:s:qual}

\begin{figure*}[p]
\centering
\includegraphics[width=\textwidth]{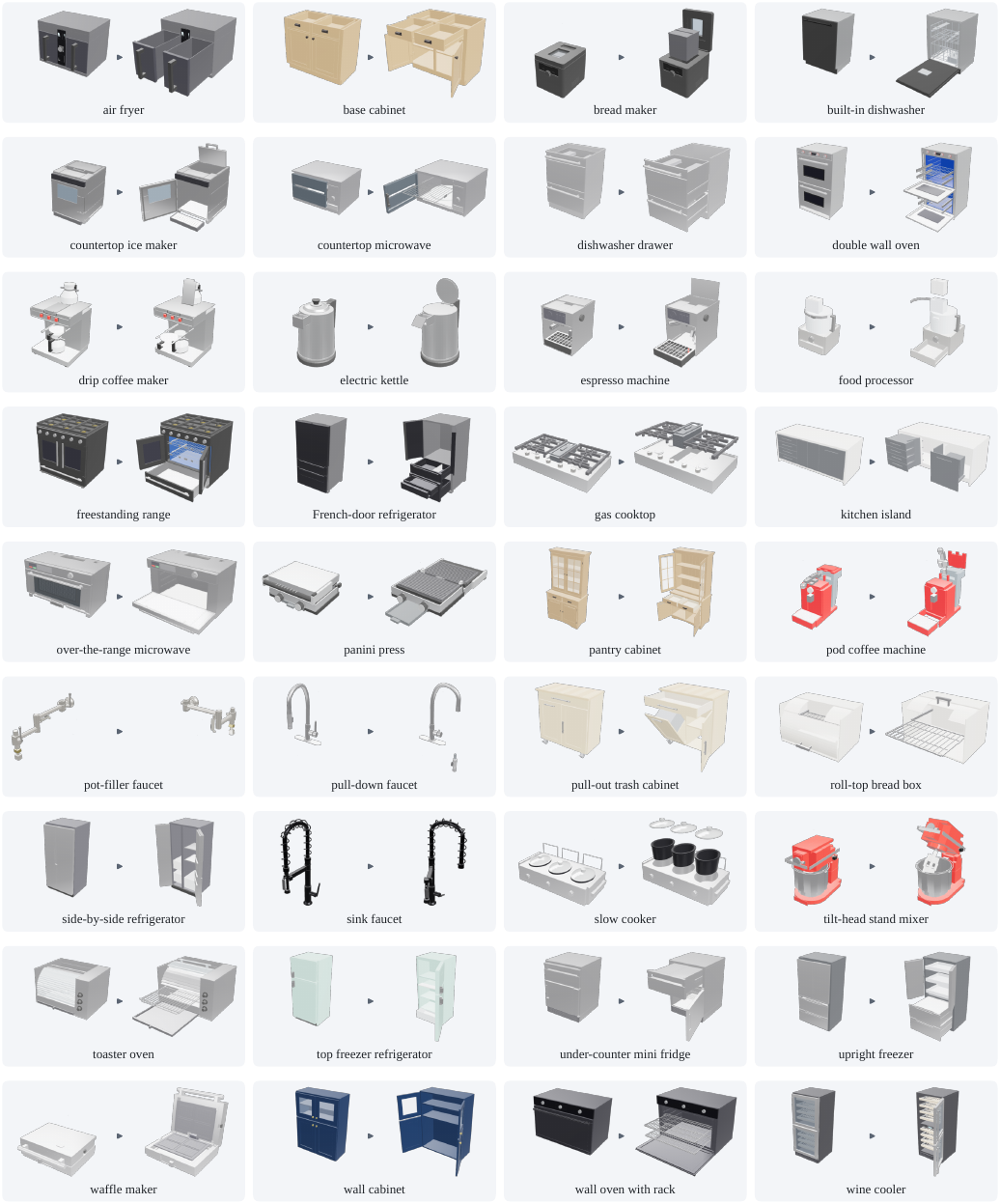}
\caption{\textbf{Generated assets}, one per product type: at rest (left) and with every joint opened (right).
Each asset is the delivered round of a run that the evaluator rates as verified (operable for every task and structurally plausible).
For each product type, we show the asset with the most tasks.}
\label{fig:s:gallery}
\end{figure*}

\begin{figure*}[t]
\centering
\includegraphics[width=\textwidth]{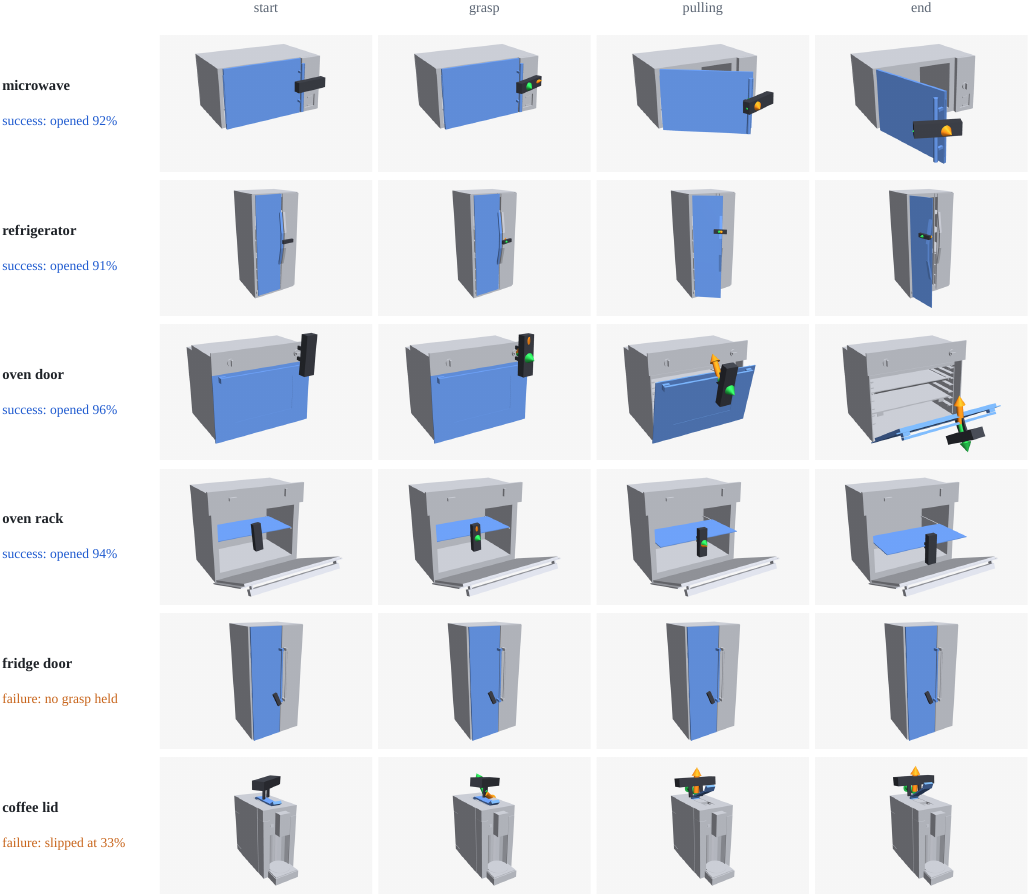}
\caption{\textbf{Policy episodes} on held-out RoboCasa fixtures (the 10,000-asset checkpoint from \mainref{fig:scaling}\ofmain, seed 0): start, grasp, pulling, and end of each trial.
Each episode reproduces its row of the test results.}
\label{fig:s:rollouts}
\end{figure*}

\cref{fig:s:gallery} shows one generated, verified asset for each of \sGalleryTypes product types in the kitchen-targeted library.
\cref{fig:s:rollouts} shows the six policy episodes from \mainref{fig:qualitative}a\ofmain, frame by frame.
These episodes include one failure from each of the two most common categories in \cref{tab:s:fail}.
On the fridge door, no proposed grasp closes both pads on a single body, so the door does not move.
On the coffee machine, the hand holds the lid, slips, and re-grasps it until the executor exhausts its re-grasp budget, and the lid never opens halfway.

\paragraph{Feedback as the coding model sees it.}
The first messages are taken verbatim from round~0 of runs in which the loop later fixed the task.
The last are edits that the structure guard rejected.
\begin{itemize}[leftmargin=1.3em,itemsep=2pt,font=\footnotesize]\footnotesize
\item \texttt{sim\_check}: joint 'Cabinet\_to\_UpperShelf1' cannot be driven to its upper limit 0.35 m: it stops at 0.02202 m (6\% of the way) -- blocked by 'upper\_door' vs 'upper\_shelf1' 0.3 mm at (-0.259, -0.252, 0.674)\\\textsc{fix}: give the moving part 1-3 mm clearance along its WHOLE path at that point, or bring the limit in to where it really stops; the visual sweep tolerates 2 mm of overlap, a physics engine does not
\item \texttt{sim\_check}: in the physics model links 'main\_chassis' and 'pan\_bail\_handle' start 3.4 mm inside each other at rest, near (-0.065, 0.057, 0.195) m\\\textsc{fix}: separate them by 1-3 mm at that point (move or shrink the piece in model.py); a moving part needs clearance, not contact
\item \texttt{sim\_gripper}: only suction can open joint 'rear\_lid\_hinge'; a sim asset should work for a parallel gripper and 1+ other end-effector(s) -- franka: grasp slipped; slim: grasp slipped; wide: grasp slipped\\\textsc{fix}: Change only what the real product has (clearance, flat panel areas, a clear path, real weight); do not add a handle, block or tab the real product does not have, and do not remove real features
\item \texttt{sim\_structure}: unrealistic edit: planned part 'Carcass' of 'carcass': 1 piece(s) removed (560x527x13 mm) -- Removing a large structural panel from the carcass leaves an unrealistic hole.
\item \texttt{sim\_structure}: unrealistic edit: planned part 'LowerArm' of 'lower\_arm': 3 piece(s) removed (60x60x30, 142x240x14, 82x178x14 mm) -- Removing the swing arm pieces breaks the kinematic mechanism of the tray.
\item \texttt{sim\_structure}: unrealistic edit: planned part 'SupportColumn' of 'lower\_shelf': 1 piece(s) removed (8x8x72 mm) -- Removing parts of the central support column compromises the structure.
\item \texttt{sim\_structure}: unrealistic edit: planned part 'DoorSlab' of 'carcass': 1 piece(s) added (16x17x780 mm) -- Adding a random thin strip to the carcass does not match the planned door slab.

\end{itemize}

\section{Videos}
\label{sec:s:video}
The videos are available on the project page at \url{https://adonis-galaxy.github.io/RoboCodeVerse/}.
They show generated assets moving as defined by their programs, an asset repaired by the simulator loop, a Franka arm operating generated assets and held-out fixtures in simulation, and the blind real-robot trials from \cref{sec:s:realblind}.

\section{Product types, compute and release}
\label{sec:s:misc}

\paragraph{Product types.}
The \sPrompts kitchen descriptions span \sProducts product types:\par\smallskip
{\footnotesize\textbf{Large appliances} (24 types, 3,020 descriptions): beverage center with glass door; built-in dishwasher with pull-out racks; built-in refrigerator column; built-in wall oven with oven rack; chest freezer with lid; countertop dishwasher; countertop microwave oven; dishwasher drawer; double wall oven; freestanding range with oven door and control knobs; french door refrigerator with bottom freezer drawer; microwave drawer; over-the-range microwave; range hood with control buttons; range with bottom storage drawer; side-by-side refrigerator; speed oven with drop-down door; steam wall oven; top-freezer refrigerator; trash compactor; under-counter mini fridge; upright freezer with pull-out drawers; warming drawer; wine cooler with glass door.\par\smallskip
\textbf{Countertop appliances} (28 types, 3,520 descriptions): air fryer with pullout basket; bread maker with hinged lid; canister with hinged lid; countertop blender with lid; countertop convection oven with french doors; countertop ice maker with lid; deep fryer with lid and basket; drip coffee maker with hinged filter lid; egg cooker with lid; electric grill with hinged lid; electric kettle with flip-up lid; espresso machine with water tank lid and drip tray; food dehydrator with pull-out trays; food processor with locking lid; ice cream maker with lid; juicer with hinged lid; kitchen trash can with step pedal lid; panini press; pod coffee machine with lever lid; pop-up toaster with lever; popcorn machine with front door; pressure cooker with locking lid; rice cooker with hinged lid; sandwich maker; slow cooker with lid; tilt-head stand mixer; toaster oven with wire rack and crumb tray; waffle maker.\par\smallskip
\textbf{Cabinets and storage} (21 types, 2,580 descriptions): blind corner base cabinet; buffet sideboard with doors and drawers; china hutch with glass doors and drawers; corner base cabinet with lazy susan doors; deep pot drawer base cabinet; kitchen base cabinet with drawers; kitchen cart with drawers and a door; kitchen island with drawers and doors; kitchen wall cabinet with hinged doors; microwave cabinet with drawer below; pantry cabinet with doors and drawers; pull-out spice rack cabinet; pull-out trash cabinet; roll-top bread box; sink base cabinet with double doors; tall pantry cabinet with pull-out shelves; three-drawer base cabinet; tray divider cabinet with door; under-sink pull-out organizer; wall cabinet with glass doors; wall cabinet with lift-up door.\par\smallskip
\textbf{Fixtures} (7 types, 880 descriptions): dish drying rack with cutlery drawer; gas cooktop with control knobs; kitchen island sink with cabinet doors; kitchen sink faucet with lever handle; pot filler faucet on swing arm; pull-down kitchen faucet; under-cabinet range hood with flip-up visor.\par\smallskip
}

\paragraph{Compute.}
Asset generation runs on CPU servers: each run uses Blender, MuJoCo, and a headless renderer, with the language models accessed through an API.
A run takes a median of \sLoopMedianMinGFour minutes with Gemini~4 Argon as the coding model and \sLoopMedianMinFlashEight minutes with Gemini~3.8 Flash.
We train the flow policy using one GPU per checkpoint (\cref{sec:s:policy}) and evaluate both the policy and the assets on CPUs.

\paragraph{Release.}
We will release the code, the generated assets, and the trained models on the project page.

%% file: supp/vla.tex
\section{Fine-tuning a vision-language-action model}
\label{sec:s:vla}

This section describes how we fine-tune the vision-language-action model $\pi_{0.5}$~\cite{intelligence2025pi05} with MimicGen demonstrations on generated assets and, for comparison, on Articraft assets.
It also reports per-task results (\cref{tab:s:vla}) and an ablation of the training budget (\cref{sec:s:vla:budget}).

\paragraph{Benchmark and split.}
We follow the downstream protocol of Artisan~\cite{cai2026artisan} on RoboCasa365~\cite{nasiriany2026robocasa365} using the \sVlaTasks atomic tasks listed in \cref{tab:s:vla}.
Every rollout takes place in a single fixed kitchen (layout \sVlaLayout, style \sVlaStyle) with a fixture slot for each task.
The task's slot holds the fixture under test, while the rest of the kitchen remains unchanged.
The test set contains every RoboCasa fixture of the corresponding slot type in RoboCasa's test kitchens, totaling \sVlaTestFixtures fixtures.
For the native reference, we sample \sVlaNatCand fixtures per task from RoboCasa's training kitchens, none of which is a test fixture.
Because the Artisan authors do not publish their asset identifiers, our split differs from theirs, and our numbers are not comparable with those they report.

\paragraph{Demonstrations.}
MimicGen~\cite{mandlekar2023mimicgen} produces demonstrations by adapting RoboCasa's human demonstrations of a task to each training asset.
We place the asset in the task's slot in the fixed kitchen and record up to \sVlaDemos successful demonstrations.
An asset qualifies if at least one of its first \sVlaQual attempts succeeds.
Once an asset qualifies, we continue collection until it reaches \sVlaDemos demonstrations or uses \sVlaCap attempts.

\paragraph{Training sets.}
For the native reference, we collect MimicGen demonstrations on the \sVlaNatCandAll native training fixtures.
Of these, \sVlaNatAssets qualify, yielding \sVlaNatDemosAll demonstrations (\sVlaNatFrames frames).
Because these fixtures come from the same distribution as the test fixtures, this arm serves as an in-distribution reference rather than a baseline.

For our arms, we use the pipeline of \mainref{sec:method}\ofmain to generate up to \sVlaPerTask assets per task from descriptions of each task's product type.
We train on this full set as well as on 10 and 30 assets per task.
The three training sets are nested, so every asset in a smaller set is also included in each larger set.
We convert each asset into a RoboCasa fixture, naming the joints and regions read by the task's success check.
This conversion also scales the asset to the size assigned to that fixture type by RoboCasa's registry or layout slot.
With MimicGen demonstrations, \sVlaAssetsTen assets qualify at 10 assets per task (\sVlaFramesTen frames), \sVlaAssetsThirty at 30 (\sVlaFramesThirty frames), and \sVlaOursAssets at \sVlaPerTask (\sVlaOursFrames frames).
The largest set contains \sVlaOursDemosAll demonstrations, and some assets reach the attempt limit with fewer than \sVlaDemos.

For PartNet-Mobility~\cite{xiang2020sapien}, we run the same conversion and demonstration pipeline on the \sVlaPnModels models whose own part annotations include the part a task operates on.
Of these, \sVlaPnConverted convert to a RoboCasa fixture, and \sVlaPnChecked pass the task's success check when the part is moved to its goal.
None of the \sVlaPnChecked qualifies, so PartNet-Mobility provides no training data for these tasks.

For Articraft~\cite{zhou2026articraft}, we run the same pipeline on its \sVlaArtRecords kitchen records for the tasks' product types.
Of these, \sVlaArtConverted convert to a RoboCasa fixture, \sVlaArtChecked pass the task's success check when the part is moved to its goal, and \sVlaArtQualified qualify: \sVlaArtQualList.
No Articraft asset qualifies for the \sVlaArtNoneList tasks.
To form the Articraft set, we retain the first 10 qualified assets per task in an order fixed before any conversion, yielding \vlaArtTenAssets in total.
A second Articraft set contains all \vlaArtAllAssets qualified assets.

\paragraph{Training.}
All arms start from the $\pi_{0.5}$ base checkpoint and use the same training recipe.
We train LoRA adapters of rank \sVlaRankVlm in the language model of the vision-language backbone and rank \sVlaRankAct in the action expert.
Following the openpi LoRA configuration, we train the weights outside these two transformers in full, including the vision encoder.
The main comparison uses equal passes.
Each arm's step count is \sVlaSteps times the ratio of its training frames to those of the native reference, rounded to 1,000 and capped at \sVlaStepsCap.
We fixed this rule before any such run.
It yields \sVlaStepsEpTen steps for 10 assets per task, \sVlaStepsEpHundred for \sVlaPerTask, \sVlaStepsEpArtTen for the Articraft set, and \vlaStepsEpArtAll for all qualified Articraft assets.
For 30 assets per task, the rule yields \sVlaStepsEpThirtyRule steps.
Instead, we reuse the \sVlaSteps-step run, which completes at least as many passes.
For equal steps, used in the ablation of \cref{sec:s:vla:budget}, we train every arm for \sVlaSteps steps.
All arms use batch size \sVlaBatch and AdamW with $\beta = (\sVlaBetaA, \sVlaBetaB)$, weight decay $\sVlaWd$, and gradient norm clipping at \sVlaClip.
After \sVlaWarmup warmup steps, the learning rate follows a cosine schedule from $\sVlaPeakLr$ to $\sVlaEndLr$ over each arm's training steps.
We do not use weight averaging.
The policy observes three camera views (wrist, left, and right), the robot state, and the task instruction.
We pad and resize each view to $\sVlaRes\times\sVlaRes$ pixels.
Each asset forms one dataset, and we sample each dataset with weight proportional to its length raised to the power \sVlaMixAlpha.

\paragraph{Evaluation.}
Each fine-tuned policy runs \sVlaEpisodes rollouts per test fixture.
It predicts an action chunk and replans every \sVlaReplan steps up to the RoboCasa task horizon.
The benchmark's own check determines success.
Without fine-tuning, $\pi_{0.5}$ uses the normalization statistics of the native reference.
It runs \sVlaZsEpisodes rollouts per fixture with the same environment seeds as the first \sVlaZsEpisodes rollouts of each arm.
For each task, success is the mean over its fixtures, and we report the mean across the \sVlaTasks tasks.
We compute the 95\% confidence interval of this mean by resampling test fixtures within each task (\sVlaBoot resamples).
Each arm corresponds to a single training run, so the intervals do not include run-to-run variation.

\paragraph{Results.}
Under equal passes, increasing from 10 to 30 assets per task raises the mean by \vlaDEpThirtyTen points ([\vlaDEpThirtyTenLo, \vlaDEpThirtyTenHi]).
Increasing from 30 to \sVlaPerTask assets per task raises it by \vlaDEpHundredThirty points ([\vlaDEpHundredThirtyLo, \vlaDEpHundredThirtyHi]).
In total, increasing from 10 to \sVlaPerTask assets per task raises the mean by \vlaDEpHundredTen points ([\vlaDEpHundredTenLo, \vlaDEpHundredTenHi]).
The mean across tasks rises with each increase, but individual task success does not always improve (\cref{tab:s:vla}).
Under both budgets, success on the stand-mixer and stove tasks is lower with \sVlaPerTask assets per task than with 30.
Success on the toaster-oven task is also lower with 30 assets per task than with 10 under both budgets.
On every task, success is higher with the RoboCasa training fixtures than with any of our sets.
Across all \sVlaTasks tasks, our 10-per-task set exceeds the Articraft set by \vlaDArtTen points ([\vlaDArtTenLo, \vlaDArtTenHi]).
This eight-task mean is the primary comparison.
On the \vlaArtTenTasks tasks with Articraft assets, the difference is \vlaDArtTenCov points ([\vlaDArtTenCovLo, \vlaDArtTenCovHi]).
Per task, the Articraft set has higher success on the dishwasher-rack and oven-rack tasks.
A policy trained on all \vlaArtAllAssets qualified Articraft assets reaches \vlaArtAll\% ([\vlaArtAllLo, \vlaArtAllHi]).
Our 30-per-task set (\vlaAssetsThirty qualified assets) exceeds it by \vlaDArtAllThirty points ([\vlaDArtAllThirtyLo, \vlaDArtAllThirtyHi]) across all \sVlaTasks tasks and by \vlaDArtAllThirtyCov points ([\vlaDArtAllThirtyCovLo, \vlaDArtAllThirtyCovHi]) on the \vlaArtAllTasks tasks with Articraft assets.
The comparison between our \sVlaPerTask-per-task set and all Articraft assets, fixed before these runs, yields a difference of \vlaDArtAllHundred points ([\vlaDArtAllHundredLo, \vlaDArtAllHundredHi]).

\begin{table*}[t]
\centering\small
\setlength{\tabcolsep}{2.5pt}
\begin{tabular}{l c cccccc c ccc cccc c}
\toprule
 & & \multicolumn{6}{c}{Training assets} & \multicolumn{9}{c}{Success (\%)} \\
\cmidrule(lr){3-8}\cmidrule(lr){9-17}
 & & \multicolumn{3}{c}{Ours, per task} & & & & & \multicolumn{3}{c}{Equal steps} & \multicolumn{4}{c}{Equal passes} & \\
\cmidrule(lr){3-5}\cmidrule(lr){10-12}\cmidrule(lr){13-16}
Task & Test fixtures & 10 & 30 & 100 & Art. & Art.\ all & Native & Zero-shot & 10 & 30 & 100 & 10 & 100 & Art. & Art.\ all & Native \\
\midrule
Open kettle lid & 5 & 1 & 5 & 18 & 0$^\dagger$ & 0$^\dagger$ & 10 & 0.0 & 2.4 & 13.6 & 36.4 & 6.4 & 53.6 & 1.6$^\dagger$ & 0.4$^\dagger$ & 71.2 \\
Open fridge drawer & 5 & 1 & 4 & 8 & 0$^\dagger$ & 0$^\dagger$ & 9 & 0.0 & 0.8 & 8.4 & 17.2 & 0.4 & 28.4 & 0.0$^\dagger$ & 2.0$^\dagger$ & 32.0 \\
Open stand-mixer head & 6 & 5 & 15 & 49 & 10 & 14 & 7 & 0.0 & 27.0 & 37.7 & 29.3 & 27.3 & 33.3 & 20.7 & 21.3 & 54.3 \\
Open toaster-oven door & 10 & 3 & 9 & 22 & 7 & 7 & 10 & 0.0 & 23.0 & 22.2 & 39.0 & 25.0 & 51.8 & 1.4 & 4.6 & 71.0 \\
Slide dishwasher rack & 6 & 2 & 6 & 17 & 9 & 9 & 10 & 0.0 & 24.7 & 26.7 & 41.7 & 23.7 & 42.3 & 34.3 & 25.3 & 70.0 \\
Slide oven rack & 7 & 2 & 6 & 16 & 4 & 4 & 10 & 0.0 & 14.6 & 22.3 & 45.1 & 20.3 & 53.1 & 24.0 & 20.0 & 62.0 \\
Turn on stove & 8 & 7 & 10 & 22 & 10 & 18 & 10 & 2.5 & 16.5 & 35.5 & 33.2 & 16.2 & 34.0 & 8.2 & 12.5 & 66.8 \\
Turn sink spout & 9 & 2 & 13 & 34 & 0$^\dagger$ & 0$^\dagger$ & 10 & 0.0 & 16.0 & 45.8 & 55.8 & 7.3 & 66.9 & 0.0$^\dagger$ & 0.0$^\dagger$ & 79.6 \\
\midrule
Total / mean & 56 & 23 & 68 & 186 & 40 & 52 & 76 & 0.3 & 15.6 & 26.5 & 37.2 & 15.8 & 45.4 & 11.3 & 10.8 & 63.4 \\
\bottomrule
\end{tabular}
\caption{\textbf{Fine-tuning $\pi_{0.5}$ on RoboCasa365, per task.} Success on the held-out RoboCasa fixtures, 50 rollouts per fixture (zero-shot: 5), averaged over the fixtures of each task; the last row is the mean over the tasks. Training assets: assets with at least one MimicGen demonstration in the training set, from 10, 30, or 100 generated assets per task (nested sets), up to 10 per task from Articraft (Art.), all qualified Articraft assets (Art.\ all), and RoboCasa's training fixtures. Columns: $\pi_{0.5}$ without fine-tuning; fine-tuned on our assets with MimicGen demonstrations for \sVlaSteps steps (equal steps) or for steps proportional to the training frames (equal passes: \sVlaStepsEpTen and \sVlaStepsEpHundred steps; the 30-per-task run is shared); fine-tuned on up to 10 qualified Articraft assets per task (Art., equal passes: \sVlaStepsEpArtTen steps) or on all of them (Art.\ all, \vlaStepsEpArtAll steps); and fine-tuned on RoboCasa's training fixtures of the same tasks (in-distribution reference). $^\dagger$No Articraft asset qualifies for this task; the Articraft policies are still evaluated on it. Each arm is a single training run.}
\label{tab:s:vla}
\end{table*}

\subsection{Equal steps versus equal passes}
\label{sec:s:vla:budget}

\begin{figure}[t]
\centering
\includegraphics[width=\linewidth]{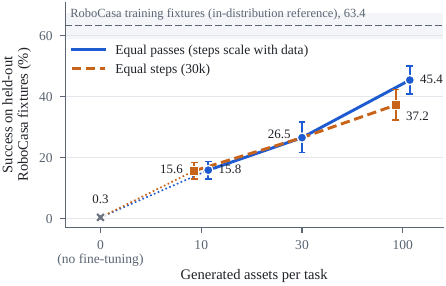}
\caption{\textbf{The step budget.} We fine-tune $\pi_{0.5}$ on our assets with MimicGen demonstrations under two budgets. Training uses either a step count proportional to the training data (equal passes, as in \mainref{fig:vla}\ofmain) or \sVlaSteps steps (equal steps). Both budgets share the 30-per-task run. Error bars show 95\% confidence intervals over test fixtures. Results come from single training runs.}
\label{fig:s:vla:budget}
\end{figure}

Larger training sets receive more steps under equal passes, so part of the increase in \mainref{fig:vla}\ofmain could come from longer training.
To control for training length, we also train on each of the three sets for \sVlaSteps steps (\cref{fig:s:vla:budget}).
Under equal steps, success is \vlaOursTen\% with 10 assets per task, \vlaOursThirty\% with 30, and \vlaOursMG\% with \sVlaPerTask.
Each increase in assets per task raises success, first by \vlaDThirtyTen points ([\vlaDThirtyTenLo, \vlaDThirtyTenHi]) and then by \vlaDHundredThirty points ([\vlaDHundredThirtyLo, \vlaDHundredThirtyHi]).
Success with \sVlaPerTask assets per task exceeds that with 10 by \vlaDHundredTen points ([\vlaDHundredTenLo, \vlaDHundredTenHi]).
The increase with the number of assets therefore does not come from longer training alone.

For a fixed training set, the step budget affects success with \sVlaPerTask assets per task, but not with 10.
With 10 assets per task, \sVlaStepsEpTen and \sVlaSteps steps yield the same success within the confidence interval (a difference of \vlaDSameTen points, [\vlaDSameTenLo, \vlaDSameTenHi]).
With \sVlaPerTask assets per task, training for \sVlaStepsEpHundred steps instead of \sVlaSteps raises success by \vlaDSameHundred points ([\vlaDSameHundredLo, \vlaDSameHundredHi]).
These results suggest that making full use of a larger training set requires more steps, which equal passes provide.

%% file: supp/libraries.tex
\subsection{Comparison with existing libraries}
\label{sec:s:libraries}
This section provides the details underlying \mainref{tab:libraries}\ofmain.
It covers how we drew each source, how library assets enter our pipeline, why some drawn assets yield no training data, and the result of every training seed.
We then report two additional comparisons: a usable-matched control and a second policy class.

\paragraph{Draws.}
\cref{tab:s:libdraws} specifies the selection rule for each row.
Articraft-10K contains \articraftRecords successful records.
For its all-category draw, we form a two-part pool of \sLArtPool compiled records.
One part takes up to the first \sLArtPoolOneMax successful records, in the library's own order, from each of \sLArtPoolOneCats categories chosen before this comparison.
The other takes the \sLArtPoolTwoPer highest-rated records from each of \sLArtPoolTwoCats categories matched to our generic campaign.
We randomly sample 300 records from this pool.
These 300 records span all \sLArtDrawCats categories in the pool, and \sLArtDrawKitchen of them fall in the \articraftKitchenCats kitchen categories (\sLArtDrawKitchenUsable usable).
The PartNet-Mobility pool takes up to \sLPnPer models per category, ordered by lowest identifier first, and \sLPnPool of them compile.
Its random draw of 300 models covers all \sLPnDrawCats categories, including \sLPnDrawKitchen in the \pnKitchenCats kitchen categories (\sLPnDrawKitchenUsable usable).
Because PartNet-Mobility models are size-normalized, we scale each model to the real size of its category and place it on the floor.

The Articraft and PartNet-Mobility kitchen draws start from all records in the matching categories and iterate round-robin so that each category contributes approximately equally.
Within each category, we order Articraft records highest rated first and use a fixed random order for PartNet-Mobility records.
Each kitchen draw consists of the first 300 candidates whose export compiles.

Our generic set comes from a campaign spanning \sLGenTypes product types in \sLGenFamilies families, each matched to an Articraft category.
Of these types, \sLGenKitchenTypes are kitchen products.
This set is further from the test domain than Articraft's all-category draw.
Specifically, \sLGenDrawKitchen of its 300 assets belong to these \sLGenKitchenTypes kitchen types, compared with \sLArtDrawKitchen of Articraft's 300 in its kitchen categories.
Our generic set uses Gemini~3.7 Flash (\sLGenFlashSeven of the 300) and Gemini~3.8 Flash (\sLGenFlashEight) as coding models.
With the rest of the pipeline fixed, the choice of coding model changes kitchen-test success by \sRCoderDiffHundredAbs points at 100 assets (\cref{tab:s:coder}).
This change is far less than the \kDGenericAbs points added by targeting at 300.

The general test adds two sources drawn in the same way.
For Articraft's general-test draw, we select the Articraft-10K categories whose objects belong to one of the test product types.
We then iterate round-robin over these types, ordering records highest rated first, and keep the first 300 records whose export compiles (\gUsableArtTest usable).
The full set trains on all \gArtAllRecords records in these categories (\gArtAllUsable usable).
Our general-test set consists of the first 300 assets delivered by the general campaign (\gUsableThreeHundred usable).

The RoboCasa reference contains the \ydNativeDrawn fixtures outside the test split: other models from the \sLNativeTestGroups test groups and from \sLNativeOtherGroups additional groups.
No fixture is shared with the test set.

\begin{table*}[t]
\centering\footnotesize
\renewcommand{\arraystretch}{1.12}
\begin{tabular}{@{}l>{\raggedright\arraybackslash}p{0.5\linewidth}ccc@{}}
\toprule
\rowcolor{headrow} training source & draw rule & categories & drawn & usable \\
\midrule
PartNet-Mobility, all categories & random 300 of a pool of up to \sLPnPer models per category, lowest ids first (\sLPnPool compiled) & \sLPnDrawCats & 300 & 159 \\
PartNet-Mobility, kitchen categories & every model of the \pnKitchenCats matching categories (\pnKitchenModels); random order within a category, round-robin over categories & \pnKitchenCats & 300 & 171 \\
Articraft, all categories & random 300 of \sLArtPool compiled records: the first up to \sLArtPoolOneMax per category in \sLArtPoolOneCats categories, the \sLArtPoolTwoPer highest rated in \sLArtPoolTwoCats more & \sLArtDrawCats & 300 & 244 \\
Articraft, kitchen categories & the \articraftKitchenRecords records of the \articraftKitchenCats matching categories; highest rated first within a category, round-robin over categories & \articraftKitchenCats & 300 & 260 \\
ours, generic & random 300 delivered rounds of an earlier campaign over \sLGenTypes product types matched to Articraft categories, in \sLGenFamilies families & \sLGenTypes & 300 & 269 \\
ours, kitchen-targeted & per seed, a random 300 of the 10,000-asset pool (the curve's 300 point) & \sLPoolTypes & 300 & 298--300 \\
\midrule
RoboCasa native (reference) & every RoboCasa fixture outside the test split & \sLNativeGroups groups & 252 & 186 \\

\bottomrule
\end{tabular}
\caption{\textbf{Every kitchen-test source of \mainref{tab:libraries}\ofmain is drawn by a fixed rule written before training.}
The general-test sources are described in the text.
\emph{Categories}: categories or product types the 300 assets span.
\emph{Usable}: assets that yield training data.
Our kitchen-targeted row uses a new random draw for each training seed.
The other rows each use one fixed draw trained with three seeds.}
\label{tab:s:libdraws}
\end{table*}

\paragraph{From a library file to training data.}
We compile Articraft records into URDF with the Articraft SDK.
The same frozen evaluator used for our assets then exports both libraries with the same convex collision pieces and MuJoCo settings (\cref{tab:s:gripper}).
Library files declare no physical properties.
Every link of a library asset therefore receives the default density of \sLDefDensity\,kg/m$^3$.
Every joint receives the default damping and friction loss (\sLHingeDamp and \sLHingeFric for hinges, \sLSlideDamp and \sLSlideFric for slides), scaled with the moving mass clamped to \sLMassClampLo--\sLMassClampHi\,kg.
No joint has a spring, and each library asset stands on the floor.
By contrast, our assets use the masses, springs, and mounting that the planner declared (\cref{sec:s:gen}).
From there, every source goes through the same steps.
For each asset, we obtain grasp labels from the simulated gripper, turn its front toward the camera, and remove self-opening joints.
We open nested parts while sampling and then produce point clouds and pose targets as in \cref{sec:s:policy}.
Every policy uses the network of \cref{sec:s:policy} and is trained for \sLTrainSteps steps.

\paragraph{Why drawn assets yield no training data.}
An asset yields no training data in three main cases, and \cref{tab:s:liblosses} reports the loss counts.
First, it has no door, lid, or drawer to open (knobs, buttons, or no moving part a gripper can pull).
Second, all of its joints fall open under gravity.
Third, no grasp by the simulated gripper opens any of its joints.
The first case reflects the categories spanned by a draw and costs PartNet-Mobility \ydPartnetNoJoint of its 300 all-category assets.
Restricting the draw to kitchen categories still costs \sLPnKitchenNoJoint assets.
The second case comes from missing springs.
A door or lid that a real product holds with a spring or counterbalance falls open when the asset file declares none.
This loss costs the PartNet-Mobility kitchen draw \sLPnKitchenSelf assets, and it costs RoboCasa's own fixtures \sLNativeSelf under the same export.
In contrast, our pipeline declares springs and tests each asset under gravity.
Of the \sLOursDrawnAll assets across our three draws, only \sLOursLost yield no data, and all of them are range hoods.
\cref{tab:s:libkcats} lists the number of usable assets per kitchen category.
The usable-matched control removes this asset loss from the comparison: we train on \ydArticraftUsable of our usable assets, the same number yielded by Articraft's all-category draw.
This control reaches \sRCtrl\% on the kitchen test, on par with our full 300 (\sRDCtrl points, [\sRDCtrlLo, \sRDCtrlHi]).
It still leads the Articraft kitchen draw by \sRDCtrlArtKitchen points ([\sRDCtrlArtKitchenLo, \sRDCtrlArtKitchenHi]) and the PartNet-Mobility kitchen draw by \sRDCtrlPnKitchen points ([\sRDCtrlPnKitchenLo, \sRDCtrlPnKitchenHi]).
RoboCasa's own fixtures pass through the same default-physics export and reach \kNative\%, on par with our 300 (\kDNative points, [\kDNativeLo, \kDNativeHi]).
This result indicates that the default properties do not by themselves hold a source back.

\paragraph{Targeting and filtering.}
Our assets are most effective when generated for the target domain.
An untargeted set of our assets yields training data from \ydGenericUsable of its 300 assets.
However, this set achieves only \kGeneric\% on the kitchen test and \gGeneric\% on the general test, falling below Articraft's all-category draw on both.
Targeted generation adds \kDGeneric points ([\kDGenericLo, \kDGenericHi]) on the kitchen test and \gDThreeHundredGeneric points ([\gDThreeHundredGenericLo, \gDThreeHundredGenericHi]) on the general test.
On the kitchen test, filtering a library to the kitchen categories improves PartNet-Mobility by \kDPnFilter points ([\kDPnFilterLo, \kDPnFilterHi]) and leaves Articraft essentially unchanged (\kDArtFilter, [\kDArtFilterLo, \kDArtFilterHi]).

\begin{table}[t]
\centering\footnotesize
\setlength{\tabcolsep}{2.6pt}
\resizebox{\linewidth}{!}{%
\begin{tabular}{@{}lcccccc@{}}
\toprule
\rowcolor{headrow} & & no door & all joints & no grasp & & \\
\rowcolor{headrow} training source & drawn & or drawer & self-opening & opens it & other & usable \\
\midrule
PartNet-Mobility, all categories & 300 & 112 & 18 & 10 & 1 & 159 (53\%) \\
PartNet-Mobility, kitchen categories & 300 & 80 & 47 & 2 & 0 & 171 (57\%) \\
Articraft, all categories & 300 & 33 & 23 & 0 & 0 & 244 (81\%) \\
Articraft, kitchen categories & 300 & 23 & 17 & 0 & 0 & 260 (87\%) \\
ours, generic & 300 & 27 & 3 & 1 & 0 & 269 (90\%) \\
ours, kitchen-targeted (per draw) & 300 & \multicolumn{4}{c}{3 lost over the three draws} & 298 / 299 / 300 \\
\midrule
RoboCasa native (reference) & 252 & 42 & 24 & 0 & 0 & 186 (74\%) \\

\bottomrule
\end{tabular}}
\caption{\textbf{Most library assets that yield no training data have nothing to open or fall open under gravity.} We report the number of drawn assets lost for each reason. Here, \emph{usable} denotes assets that yield training data.}
\label{tab:s:liblosses}
\end{table}

\begin{table}[t]
\centering\footnotesize
\setlength{\tabcolsep}{4pt}
\begin{tabular}{@{}lcc@{}}
\toprule
\rowcolor{headrow} kitchen category & drawn & usable \\
\midrule
\multicolumn{3}{@{}l}{\emph{PartNet-Mobility} (11 categories)} \\
coffee machine & 30 & 10 \\
dishwasher & 30 & 15 \\
faucet & 30 & 16 \\
kettle & 29 & 7 \\
kitchen pot & 25 & 3 \\
microwave & 15 & 15 \\
oven & 30 & 18 \\
refrigerator & 29 & 29 \\
storage furniture & 28 & 27 \\
toaster & 25 & 4 \\
trash can & 29 & 27 \\
\multicolumn{3}{@{}l}{\emph{Articraft} (25 categories)} \\
air fryer with pullout basket & 13 & 13 \\
blender & 13 & 9 \\
bread maker with hinged lid & 13 & 13 \\
centrifugal juicer with articulated components & 13 & 13 \\
chest freezer with hinged lid & 13 & 13 \\
conventional oven with dropdown door & 13 & 9 \\
dishwasher with dropdown door and sliding racks & 13 & 13 \\
display freezer with sliding glass lids & 12 & 12 \\
drawer cabinet with sliding drawers & 12 & 12 \\
electric kettle with hinged lid & 5 & 5 \\
espresso machine with articulated components & 12 & 12 \\
faucet with side handle & 12 & 7 \\
food processor with feed pusher & 12 & 12 \\
grill with hinged lid & 12 & 11 \\
hingeddoor cabinet & 12 & 12 \\
microwave oven & 12 & 11 \\
panini press with clamshell lid & 12 & 12 \\
pedal trash bin with hinged lid & 12 & 12 \\
range hood with articulated controls & 12 & 1 \\
refrigerator with hinged doors & 12 & 12 \\
rice cooker & 12 & 12 \\
stand mixer & 12 & 12 \\
stove top & 12 & 6 \\
toaster oven & 12 & 4 \\
waffle maker & 12 & 12 \\

\bottomrule
\end{tabular}
\caption{\textbf{The kitchen draws of the two libraries, by category.} Category names match those in each library. In PartNet-Mobility, toasters, kettles, and pots rarely yield training data. The same holds for range hoods and toaster ovens in Articraft.}
\label{tab:s:libkcats}
\end{table}

\paragraph{Every training seed.}
We report the success rate of every training run on both tests in \cref{tab:s:libseeds}.
The rows differ in their source of variance.
For each library row, we train three seeds on one fixed draw, so the spread across seeds reflects training alone.
For our kitchen-targeted row, we use a new draw of 300 assets for each seed, so its spread (\sROursSdSeeds points on the kitchen test) also reflects the choice of assets.
On the kitchen test, every seed in this row exceeds every seed from every library draw.
On the general test, our general-test row and Articraft's draw of the same types overlap seed by seed.
We compute the differences in the last column by pairing the two policies task by task and resampling fixtures.

\begin{table}[t]
\centering\footnotesize
\setlength{\tabcolsep}{2.4pt}
\resizebox{\linewidth}{!}{%
\begin{tabular}{@{}lccccc@{}}
\toprule
\rowcolor{headrow} & \multicolumn{3}{c}{training seed} & & ours $-$ source \\
\rowcolor{headrow} training source & 0 & 1 & 2 & mean $\pm$ s.d. & [95\% CI] \\
\midrule
\multicolumn{6}{@{}l}{\emph{kitchen test}; last column: ours, kitchen-targeted, minus the row} \\
PartNet-Mobility, all categories & 25.4 & 29.0 & 29.4 & 28.0\,{\scriptsize$\pm$\,2.2} & +23.7 {\scriptsize[+18.9, +28.5]} \\
\quad kitchen categories & 35.1 & 34.8 & 34.1 & 34.6\,{\scriptsize$\pm$\,0.5} & +17.0 {\scriptsize[+12.9, +21.1]} \\
Articraft, all categories & 40.1 & 41.9 & 40.9 & 41.0\,{\scriptsize$\pm$\,0.9} & +10.6 {\scriptsize[+6.8, +14.3]} \\
\quad kitchen categories & 38.7 & 43.7 & 42.7 & 41.7\,{\scriptsize$\pm$\,2.6} & +9.9 {\scriptsize[+6.1, +13.6]} \\
ours, untargeted & 27.6 & 30.1 & 29.7 & 29.2\,{\scriptsize$\pm$\,1.4} & +22.5 {\scriptsize[+17.3, +27.5]} \\
\rowcolor{oursrow} ours, kitchen-targeted & 50.9 & 49.8 & 54.1 & 51.6\,{\scriptsize$\pm$\,2.2} & -- \\
\quad usable-matched control (\ydArticraftUsable) & 56.6 & 49.1 & 50.5 & 52.1\,{\scriptsize$\pm$\,4.0} & $-$0.5 {\scriptsize[$-$3.3, +2.4]} \\
\midrule
RoboCasa native (reference) & 47.0 & 47.7 & 49.8 & 48.1\,{\scriptsize$\pm$\,1.5} & +3.5 {\scriptsize[$-$0.4, +7.3]} \\
\midrule
\multicolumn{6}{@{}l}{\emph{general test}; last column: ours, general-test types, minus the row} \\
PartNet-Mobility, all categories & 15.8 & 23.3 & 24.2 & 21.1\,{\scriptsize$\pm$\,4.6} & +18.3 {\scriptsize[+9.2, +26.7]} \\
Articraft, all categories & 28.3 & 32.5 & 32.5 & 31.1\,{\scriptsize$\pm$\,2.4} & +8.3 {\scriptsize[+2.1, +14.2]} \\
\quad general-test types & 36.7 & 39.2 & 40.8 & 38.9\,{\scriptsize$\pm$\,2.1} & +0.6 {\scriptsize[$-$4.5, +5.8]} \\
\quad general-test types, all \gArtAllRecords & 45.8 & 40.8 & 42.5 & 43.1\,{\scriptsize$\pm$\,2.5} & $-$3.6 {\scriptsize[$-$9.2, +2.2]} \\
ours, untargeted & 11.7 & 16.7 & 15.0 & 14.4\,{\scriptsize$\pm$\,2.5} & +25.0 {\scriptsize[+16.5, +33.6]} \\
ours, kitchen-targeted & 32.5 & 30.0 & 35.8 & 32.8\,{\scriptsize$\pm$\,2.9} & +6.7 {\scriptsize[+0.9, +12.3]} \\
\rowcolor{oursrow} ours, general-test types & 37.5 & 41.7 & 39.2 & 39.4\,{\scriptsize$\pm$\,2.1} & -- \\

\bottomrule
\end{tabular}}
\caption{\textbf{On the kitchen test, our targeted assets lead every library draw in every seed.} We report success (\%) on the \kTasks kitchen and \gTasks general test tasks. Each policy uses \sLTrainSteps training steps, with 300 drawn assets per source unless noted. The last column shows our targeted row for that test minus each row, paired over tasks, with a 95\% bootstrap interval over fixtures. For the usable-matched control, we train on a random subset of each seed's 300 assets.}
\label{tab:s:libseeds}
\end{table}

\paragraph{The usable-matched control.}
We train one policy per seed on \ydArticraftUsable of our usable assets, matching the number yielded by Articraft's all-category draw.
For each seed, these \ydArticraftUsable assets are a random subset of that seed's draw of 300.

\paragraph{A second policy class.}
ArticuBot~\cite{wang2025articubot} predicts a weighted end-effector displacement at the high level and uses a 3D diffusion policy for low-level actions.
We train both levels using its released code on \sLAbObjects objects per library, with \sLAbDemos demonstrations per object.
ArticuBot's own scripted PyBullet generator produces the demonstrations, attempting each object up to \sLAbTries times.
An object is accepted once it yields \sLAbMinDemos demonstrations.
We draw objects in a fixed random order from the assets on which our grasp test opened a joint.
Our objects come from our kitchen-targeted assets (\sLAbDrawnKitchen drawn to accept \sLAbObjects), while Articraft's come from its all-category draw (\sLAbDrawnArticraft drawn).
For PartNet-Mobility, we use ArticuBot's released demonstrations on \sLAbObjects of its objects.
The test set is a fixed random sample of \sLAbExamSample valid kitchen test tasks (before the oracle filter of \cref{sec:s:policy}) that some grasp opens.
That grasp defines the handle for ArticuBot, whose generator finds expert initial states for \sLAbExamTasks of these tasks.
We run up to two trials per task from those states, as in ArticuBot's own evaluation (\sLAbExamTrials trials, horizon \sLAbHorizon).
A trial succeeds when the joint opens at least half of its range, as in our test.
\cref{tab:s:abot} reports the results.
ArticuBot succeeds in \sLAbSuccKitchen\% of the trials when trained on our assets, compared with \sLAbSuccArticraft\% for Articraft's assets and \sLAbSuccPartnet\% for PartNet-Mobility's.
Articraft and PartNet-Mobility perform on par with each other (\sLAbArtPn points, [\sLAbArtPnLo, \sLAbArtPnHi]).
When we pair results by task and average over each task's trials, our assets lead Articraft by \abDiff points and PartNet-Mobility by \abDiffPn.
These values differ slightly from the differences between the trial rates in \cref{tab:s:abot}.
ArticuBot's released checkpoint, trained on \sLAbReleasedObjects PartNet-Mobility objects, reaches \sLAbSuccReleased\%.

\begin{table}[t]
\centering\footnotesize
\setlength{\tabcolsep}{3pt}
\resizebox{\linewidth}{!}{%
\begin{tabular}{@{}lcccc@{}}
\toprule
\rowcolor{headrow} & objects & success & normalised & grasped the \\
\rowcolor{headrow} training objects & drawn / kept & (\%) & opening & handle (\%) \\
\midrule
PartNet-Mobility (released demonstrations) & -- & 13.7 & 0.139 & 41.7 \\
Articraft, all categories & 78 / 50 & 14.4 & 0.127 & 56.1 \\
ours, kitchen-targeted & 64 / 50 & 24.5 & 0.238 & 65.5 \\
\midrule
released checkpoint & -- & 22.3 & 0.206 & 54.7 \\

\bottomrule
\end{tabular}}
\caption{\textbf{ArticuBot also trains better with our assets.} We run \sLAbExamTrials trials on \sLAbExamTasks held-out tasks from ArticuBot's expert initial states. \emph{Success} means the joint opens at least half of its range. ArticuBot's metric, \emph{normalised opening}, is the opening relative to the expert's, clipped at 1. For PartNet-Mobility, we use ArticuBot's released demonstrations on \sLAbObjects of its objects in place of the all-category draw.}
\label{tab:s:abot}
\end{table}

%% file: supp/realrobot.tex
\subsection{Real-robot experiment}
\label{sec:s:real}
This section describes the policy, hardware, and protocol for the real-robot experiments in \mainref{sec:exp:real}\ofmain.
We also report a separate session in which the 3,000-asset policy alone opened the same microwave, with and without an operator click.
The photographs in \mainref{fig:real}\ofmain were taken in this session, while every success count in \mainref{sec:exp:real}\ofmain comes from the blind test of \cref{sec:s:realblind}.

\paragraph{Policy.}
The policy uses the architecture of \cref{sec:s:policy}, with every hidden layer four times narrower (\wParamsNarrow\,M parameters), and runs on the robot computer's CPU.
We train it for \sLRrTrainSteps steps on 3,000 of the generated kitchen assets, with no real data.
The training cameras span elevations of \sLRrElLo--\sLRrElHi{}$^\circ$ and distances of \sLRrDistLo--\sLRrDistHi half-diagonals of the object.
These ranges cover the real camera and are wider than in the simulated experiments.
Every training point cloud receives simulated depth noise, holes, and a calibration error, and every training camera receives a depth-scale error drawn from $\pm$\sLRrDepthScale\%.

\paragraph{Hardware.}
We used a Franka Panda arm with a standard Franka Hand fitted with two custom 3D-printed fingers.
Each finger was 54~mm long and had a \(20 \times 24\)~mm gripping face (length by width) with a transverse V-groove 1.5~mm deep (\(150^\circ\) included angle).
We set the grasp force to 60~N and used the same tape covering on the gripping faces and the microwave's chrome bar handle across all policies and trials.
A RealSense D435 positioned 0.61~m in front of the door supplied the policy input.
We took the per-pixel median of eight depth frames, cropped the resulting point cloud to the microwave, and sampled 2,048 points.
A second D435 viewed the door from the side and served only to measure its opening angle.
The countertop microwave had a latched, side-hinged door and remained in the same pose throughout the evaluation.

\paragraph{Controller.}
The arm approaches the policy's first reachable grasp in a straight line under Cartesian impedance control and stops when the force along the approach direction exceeds \sLRrContactN\,N.
It then pulls under Cartesian impedance control (\sLRrPullK\,N/m) for at most \sLRrSteps steps.
Each step moves the target \sLRrStepCm\,cm from the measured hand position in \sLRrStepS\,s.
The first step follows the predicted flow at the grasp, and later steps follow the hand's previous motion, as in simulation.
The latch requires more force than the first step provides.
While the hand has moved less than \sLRrRampMoveCm\,cm, each step with less than \sLRrRampStallMm\,mm of motion raises the next step's target lead by \sLRrRampStep\,N, from \sLRrRampLo up to \sLRrRampHi\,N.
A slip is detected when the finger opening falls below \sLRrSlipMm\,mm or below \sLRrSlipPct\% of its width at the hold.

\paragraph{Protocol.}
We fixed the protocol before the first trial.
Each rollout has one attempt, with no second observation and no second grasp.
Unreachable grasps are skipped without moving the arm, and the first grasp the arm moves toward is the only one attempted.
A rollout ends with no hold, a slip, the last pull step, a stall, or a safety stop.
For rollouts with a click, the operator clicks once on the door near the handle.
For rollouts without a click, the policy's prompt channel is all zero.
We ran the \realNClick rollouts with a click first, followed by the \realNNoClick rollouts without one, all in one session.
The door angle is measured from the side camera's depth data.
We take the points in front of the closed door, remove the arm, and fit a line through the hinge in top view.
A rollout succeeds when the door stays at \sLRrSuccDeg{}$^\circ$ or more for at least \sLRrSuccS\,s, and the latch counts as released at \sLRrLatchDeg{}$^\circ$.
We did not measure the full range of this door, so we report angles rather than the half-range criterion used in simulation.

\paragraph{Results.}
The door opens in \realOkClick of \realNClick rollouts with a click (95\% Wilson interval \sLRrClickLo--\sLRrClickHi\%) and in \realOkNoClick of \realNNoClick without a click (\sLRrNoClickLo--\sLRrNoClickHi\%).
Fisher's exact test comparing the two conditions gives $p = \realFisherP$.
The arm executes the policy's top-ranked grasp in \sLRrClickFirst rollouts with a click and \sLRrNoClickFirst without.
Without the click, the policy still grasps the handle: the observed scene contains one appliance with one moving part, so the click carries little information here.
The latch releases in \sLRrClickLatch rollouts with a click and \sLRrNoClickLatch without.
In successful rollouts, the door opens by a median of \realAngleClick{}$^\circ$ (\sLRrClickAngMin--\sLRrClickAngMax{}$^\circ$) with a click and \realAngleNoClick{}$^\circ$ (\sLRrNoClickAngMin--\sLRrNoClickAngMax{}$^\circ$) without.
The grip limits the opening angle.
Every rollout with a click ends when the round handle slides out of the fingers after a median of \sLRrClickSlipS\,s of pulling.
Without a click, \sLRrNoClickSlip rollouts end this way and \sLRrNoClickSteps reach the last pull step.
The two failures both occur without a click.
In one, the fingers slide off the handle before the latch releases, and the door stays at \sLRrFailOneAng{}$^\circ$.
In the other, the latch releases and the door opens to \sLRrFailTwoAng{}$^\circ$ (just under the threshold) before the grip slips.
This test covers one microwave in one pose, and we ran the two conditions in two blocks rather than interleaving them.

%% file: supp/base5.tex
\subsection{Blind comparison of training assets on the robot}
\label{sec:s:realblind}
\Mainref{sec:exp:real}\ofmain reports how often five policies open the microwave from \cref{sec:s:real} in a blind test.
This section details the design, the full results, how trials fail, and the conditions of the run.

\paragraph{Design.}
The five policies differ only in their training assets.
Each uses the network, recipe, and controller from \cref{sec:s:real}: the lighter network (\wParamsNarrow\,M parameters), \sBTrainSteps steps, seed~0, and simulated depth noise.
Two policies are trained on our kitchen-targeted assets: one on 3,000 and one on 300.
The other three are trained on Articraft's 300-asset draws from all categories and from its kitchen categories, and on PartNet-Mobility's 300-asset all-category draw.
The draws are those from \mainref{tab:libraries}\ofmain, and the 3,000-asset policy is the one from \cref{sec:s:real}.
The operator received the five checkpoints under neutral labels with their training metadata removed, and we withheld the label assignment until the results were collected.

Each policy ran \sBN trials (\sBTotal in total), grouped into \sBBlocks blocks of \sBBlockSize with a rotating start.
Every policy thus occupies each position in a block twice, and all five share a mean run-order index of \sBRunIdxLo (in 0--\sBRunIdxMax).
Each trial follows the protocol from \cref{sec:s:real}: one observation from the policy camera, one operator click on the door near the handle, one grasp, and one compliant pull of at most \sBPullSteps steps.
The door counts as opened when the side camera reads \sBOpenDeg{}$^\circ$ or more for \sBOpenS\,s from the hold onward.
The latch counts as released at \sBLatchDeg{}$^\circ$.
We fixed the protocol before the first trial.

\begin{table*}[t]
\centering\footnotesize\setlength{\tabcolsep}{4.2pt}
\begin{tabular}{@{}lrrrrrrrrrr@{}}
\toprule
& & \multicolumn{4}{c}{door} & \multicolumn{4}{c}{how the trial ended} & microwave \\
\cmidrule(lr){3-6}\cmidrule(lr){7-10}\cmidrule(l){11-11}
training assets & assets used & opened & 95\% CI (\%) & latch & angle ($^\circ$) & no hold & slipped & last step & safety stop & offset (mm\,/\,$^\circ$) \\
\midrule
ours, 3,000 & 2,976 & \textbf{9}/10 & 60--98 & 9 & 65 & 1 & 7 & 2 & 0 & 12 / 6.2 \\
ours, 300 & 298 & 6/10 & 31--83 & 9 & 36 & 1 & 9 & 0 & 0 & 14 / 6.9 \\
Articraft, kitchen & 259 & 5/10 & 24--76 & 5 & 48 & 2 & 7 & 0 & 1 & 13 / 7.3 \\
Articraft, all & 243 & 0/10 & 0--28 & 0 & -- & 10 & 0 & 0 & 0 & 12 / 6.3 \\
PartNet-Mobility & 159 & 0/10 & 0--28 & 1 & -- & 6 & 2 & 0 & 2 & 13 / 6.5 \\

\bottomrule
\end{tabular}
\caption{\textbf{In the blind test, the policies trained on our assets open the real microwave most often.}
Each policy ran \sBN interleaved trials.
Assets used: assets in the draw that provide training data for these real-robot policies (depth-camera noise, \cref{sec:s:real}).
CI: Wilson interval.
Latch: trials with a reading of \sBLatchDeg{}$^\circ$ or more after the hold.
Angle: median of the largest reading while held, across openings.
No hold: trials where the fingers close to less than \sBNoHoldMm\,mm, or where the approach stops on contact more than \sBShortMm\,mm short of the grasp and the hand does not close.
Last step: trials where the pull runs for all \sBPullSteps steps.
Offset: mean distance and rotation of the microwave from its reference pose at the start of a trial.}
\label{tab:s:blind}
\end{table*}

\paragraph{Results.}
We report the results in \cref{tab:s:blind}.
The policies trained on our assets open the door most often: \sBOkOursBig of \sBN times with 3,000 assets and \sBOkOursSmall times with 300.
The policy trained on Articraft's kitchen-category draw opens the door \sBOkArtKitchen times.
The policies trained on Articraft's all-category draw and PartNet-Mobility never open it.
At equal size, our policy outperforms both (two-sided Fisher exact test, $p = \sBPOursSmallArt$ for each).
Ten trials per policy separate only large differences: our 300-asset policy and the one trained on Articraft's kitchen-category draw open the door \sBOkOursSmall and \sBOkArtKitchen times, respectively.
At equal size, the comparison with that draw therefore rests on \mainref{tab:libraries}\ofmain (\kDArtKitchen points, [\kDArtKitchenLo, \kDArtKitchenHi], over \kTasks kitchen test tasks).
When we evaluate the same two checkpoints in simulation, our policy ranks first (\cref{tab:s:blindsim}).

For the 3,000-asset policy, the largest reading while held has a median of \sBAngMedOursBig{}$^\circ$ across its openings.
In those openings, the gripper holds the handle for a median of \sBSlipSOursBig\,s before slipping, with its fingers closed to \sBHoldWOursBig\,mm on the bar.
The single latch release recorded for the PartNet-Mobility policy is a reading of the arm above the door.
The video shows that the door remains shut throughout that trial.

\begin{figure*}[t]
\centering
\includegraphics[width=\textwidth]{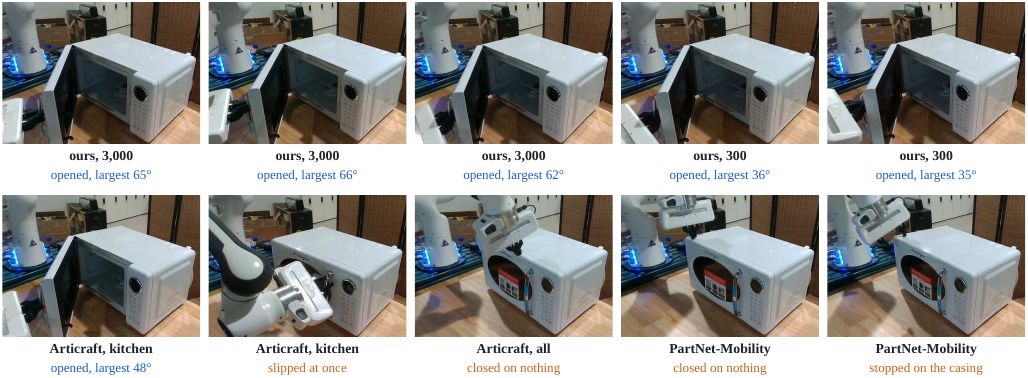}
\caption{\textbf{On the robot, policies trained on our assets grasp the handle and pull the door open, while those trained on Articraft's all-category draw or PartNet-Mobility grasp the microwave from above and hold nothing.}
We show side-camera frames from the blind test, labeled with the training assets and outcome.
Top: openings of our two policies, shown when the reading first reaches \sBShowDeg{}$^\circ$.
For each policy, we select the trial whose largest reading while held is closest to that policy's median.
Bottom: the library policies, showing one opening and one failure for Articraft's kitchen-category draw, followed by failures for Articraft's all-category draw and PartNet-Mobility, which never open the door.
Each failure is the first trial of that policy's most common failure pattern.
Frames are cropped and otherwise unedited, and no person is in view.}
\label{fig:s:blindgrid}
\end{figure*}

\begin{figure*}[t]
\centering
\includegraphics[width=\textwidth]{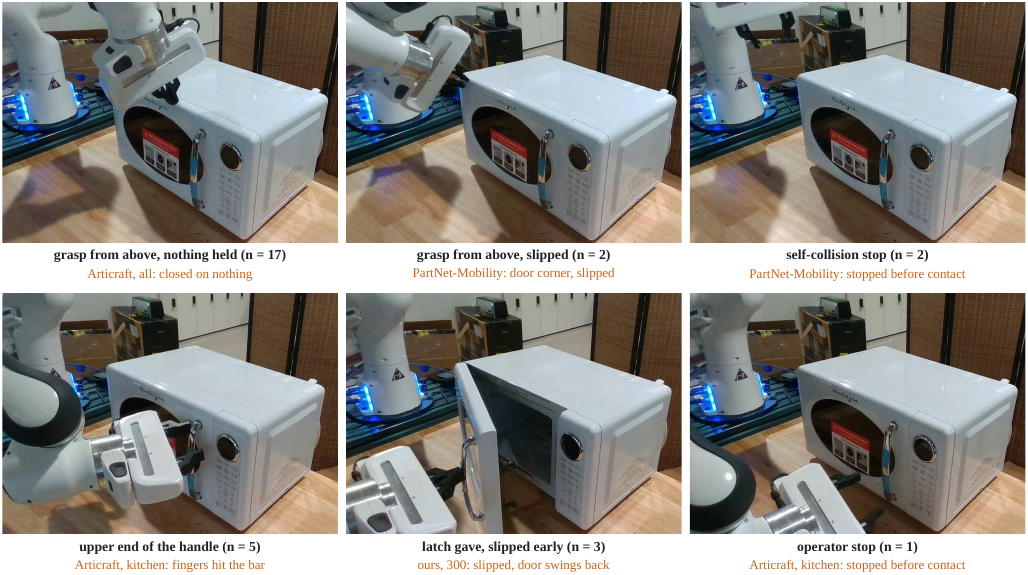}
\caption{\textbf{Most failures come from grasps placed off the handle.}
We show one side-camera frame for each failure pattern in \cref{tab:s:blindfail}, with the number of trials, the training assets of the example, and what happened.
Top row: a grasp from above that holds nothing, one that catches the door corner, and a self-collision stop on the way to such a grasp.
Bottom row: fingers meeting the upper end of the handle, a grasp that released the latch and then slipped (the door swings back), and an operator stop.
For each pattern, we select the first trial in run order not shown in \cref{fig:s:blindgrid}.
Frames are cropped and otherwise unedited, and no person is in view.}
\label{fig:s:blindfail}
\end{figure*}

\paragraph{How the failed trials fail.}
We assign each of the \sBFails failed trials to one failure pattern using simple rules on its executor log, and check each against its side-camera video (\cref{tab:s:blindfail,fig:s:blindgrid,fig:s:blindfail}).
A logged self-collision or operator stop forms its own pattern.
Otherwise, a grasp approached more than \sBTopDownDeg{}$^\circ$ from above counts as a grasp from above.
Every other grasp is on the handle and fails either before or after the latch releases.

The failure patterns follow the training assets.
1)~\emph{Grasp from above.}
The Articraft all-category and PartNet-Mobility policies send the hand down onto the top of the microwave in every trial (\sBTopDownArt and \sBTopDownPn of \sBN).
By contrast, ours 300 does so in \sBTopDownOursSmall trial, while ours 3,000 and Articraft's kitchen draw never do.
None of these \sBTopDownAll trials opens the door.
In \sBPatTopNothing of them, the hand holds nothing.
Specifically, in \sBTopShort cases it lands on the casing more than \sBShortMm\,mm short of the grasp and does not close.
In \sBTopClosed cases, the fingers close on nothing at the rounded top edge.
In \sBPatTopSlip trials, the fingers catch a top corner of the door on the hinge side and slide off at the first pull step.
In \sBPatSelfcoll, the arm stops on its self-collision check on the way to a pre-grasp above the hinge.
2)~\emph{Upper end of the handle.}
Of the grasps on the handle, \sBPatHandleUpper aim \sBGoalUpLo--\sBGoalUpHi\,cm above the table, where the bar bends into its mount.
In every trial that opens the door, the hand instead grasps the bar lower, at \sBGoalOkLo--\sBGoalOkHi\,cm.
These upper-handle trials come from Articraft's kitchen draw (\sBPatHandleUpperArtKitchen) and ours 3,000 (\sBPatHandleUpperOursBig).
In \sBUpperShort of them, the fingers meet the bar short of the grasp and do not close.
In \sBUpperSlip of them, they close on the bend and slip off within \sBUpperSlipSteps pull steps.
3)~\emph{Latch released, early slip.}
In \sBPatHandleFellback trials of ours 300, the latch releases and the door starts to open, but the fingers slip and the door swings back toward closed.
4)~\emph{Operator stop.}
Once, with Articraft's kitchen draw, the operator stopped the arm as it began approaching the lower end of the handle.

The library policies thus fail mostly before they touch the handle, while our policies fail on the handle.
An offline check before the test points in the same direction.
This check uses the \sBOfflN observations with a click from the earlier session of \cref{sec:s:real}.
On these observations, the Articraft all-category and PartNet-Mobility policies place their top-ranked grasp on the handle \sBOfflArt and \sBOfflPn times, respectively.
Ours 300 does so \sBOfflOursSmall times.
On the robot, the arm executed the top-ranked grasp in every trial of the Articraft all-category policy.
It did the same in every trial of PartNet-Mobility except the \sBPatSelfcoll that stopped on the self-collision check before a grasp.
The grasps from above are therefore these policies' own first choice.

\begin{table}[t]
\centering\footnotesize\setlength{\tabcolsep}{3.2pt}
\begin{tabular}{@{}lrrrrrr@{}}
\toprule
& \multicolumn{2}{c}{ours} & \multicolumn{2}{c}{Articraft} & & \\
\cmidrule(lr){2-3}\cmidrule(lr){4-5}
outcome & 3,000 & 300 & kitchen & all & PartNet & total \\
\midrule
door opened & 9 & 6 & 5 & -- & -- & 20 \\
\midrule
from above, nothing held & -- & 1 & -- & 10 & 6 & 17 \\
from above, slipped & -- & -- & -- & -- & 2 & 2 \\
self-collision stop & -- & -- & -- & -- & 2 & 2 \\
upper end of handle & 1 & -- & 4 & -- & -- & 5 \\
latch gave, slipped early & -- & 3 & -- & -- & -- & 3 \\
operator stop & -- & -- & 1 & -- & -- & 1 \\

\bottomrule
\end{tabular}
\caption{\textbf{The library policies fail before reaching the handle, while ours fail on it.}
This table breaks down every trial of the blind test by outcome (\sBN per policy).
From above: grasps approached more than \sBTopDownDeg{}$^\circ$ from above, all on the top of the microwave.
Upper end of handle: grasps where the bar bends into its mount.
Latch gave, slipped early: the door started to open, but the fingers slipped before the opening rule was met.}
\label{tab:s:blindfail}
\end{table}

\paragraph{Run conditions.}
The pulls moved the microwave on the table by up to \sBOffMax\,mm and \sBTurnMax{}$^\circ$ over the session, and we did not reposition it between trials.
We calibrated both cameras in place and refreshed their calibrations against the static background after the first \sBSessOneN trials.
Trials interrupted by a setup disturbance or a computer freeze were repeated under the same trial number, with the operators still blind to the policy.

The interleaved trial order prevents these conditions from favoring any single policy.
Drift in the microwave pose and the cameras grows with the run order, and every block of \sBBlockSize trials includes each policy once.
The mean offsets of the five policies lie within \sBOffMeanLo--\sBOffMeanHi\,mm and \sBTurnMeanLo--\sBTurnMeanHi{}$^\circ$ (\cref{tab:s:blind}), and all five have the same mean position in the run order.

\paragraph{Simulation and robot.}
We evaluated the same five checkpoints in two simulation settings before the blind test (\cref{tab:s:blindsim}).
In each setting, we ran \sBSimTrials trials per checkpoint on the side-hinged doors of the RoboCasa microwave, toaster-oven, and oven fixtures, matching the door type of the robot test.
One setting is a proxy of the robot's camera, finger friction, and contact stop.
The other is the standard simulation of the main text, with its success rule.
Both simulations rank our two policies first, as the robot does.

\begin{table}[t]
\centering\footnotesize\setlength{\tabcolsep}{4pt}
\begin{tabular}{@{}lrrr@{}}
\toprule
& \multicolumn{2}{c}{simulation (\%)} & robot \\
\cmidrule(lr){2-3}
training assets & proxy & standard & opened \\
\midrule
ours, 3,000 & 72.9 & 97.3 & 9/10 \\
ours, 300 & 62.0 & 87.3 & 6/10 \\
Articraft, kitchen & 56.5 & 71.8 & 5/10 \\
Articraft, all & 55.5 & 68.0 & 0/10 \\
PartNet-Mobility & 29.4 & 55.9 & 0/10 \\

\bottomrule
\end{tabular}
\caption{\textbf{Simulation, like the robot, ranks our two policies first.}
Simulation: success over \sBSimTrials door trials per policy, in the proxy of the robot setup and in standard simulation.
Robot: doors opened in the blind test.}
\label{tab:s:blindsim}
\end{table}

\FloatBarrier